\documentclass{amsart}
\usepackage{graphicx} 
\usepackage{caption}
\usepackage{fullpage}
\usepackage{todonotes}
\usepackage[pdfdisplaydoctitle,colorlinks,breaklinks,urlcolor=blue,linkcolor=blue,citecolor=blue]{hyperref}
\usepackage{amsmath,amssymb}
\title{Averaging Principles for Central Flows at the Edge of Stability}
\author[F. Triggiano]{Francesco Triggiano}
\address{ Institute of Mathematics, EPFL, Lausanne, Switzerland}
\email{\href{mailto:francesco.triggiano at epfl.ch}{francesco.triggiano at epfl.ch}}

\newtheorem{thm}{Theorem}[section]

\newtheorem{corollario}{Corollary}

\numberwithin{corollario}{section}

\newtheorem{lemma}{Lemma}

\numberwithin{lemma}{section}

\newtheorem{prop}{Proposition}

\numberwithin{prop}{section}

\theoremstyle{definition}

\newtheorem{oss}{Remark}

\numberwithin{oss}{section}

\newtheorem{ass}{Assumption}

\numberwithin{ass}{section}

\newcommand{\N}{\mathbb N}
\newcommand{\R}{\mathbb R}

\newcommand{\E}{\mathbb{E}}

\newcommand{\F}{\mathcal{F}}

\newcommand{\ox}{\overline{x}}
\newcommand{\oy}{\overline{y}}
\newcommand{\oh}{\overline{h}}
\newcommand{\tx}{\tilde{x}}
\newcommand{\tih}{\tilde{h}}
\newcommand{\hx}{\hat{x}}
\newcommand{\hy}{\hat{y}}
\newcommand{\Sperp}{\nabla_MS}
\newcommand{\Lpar}{\nabla_M L}
\newcommand{\kk}{_{k+1}}

\newenvironment{acknowledgements}{%
  \begin{abstract}
}{The author thanks Professor Andrea Agazzi for suggesting, during a visit to his group in Bern in November 2025, that the author investigate a rigorous derivation of central flow. The author is also grateful to Professors Andrea Agazzi and Marco Romito for their valuable feedback on an early version of the main results. 
Moreover, the author acknowledges the Center for High Performance Computing (CHPC) at Scuola Normale Superiore (SNS) for providing the computational resources used in this work.
  \end{abstract}
}
\newenvironment{AI statement}{%
  \begin{abstract}
}{This work began in November 2025, following a visit to Professor Andrea Agazzi’s research group in Bern. The original mathematical idea of deriving the central flow through averaging theory predates recent advances in the mathematical reasoning capabilities of large language models.

The author used ChatGPT (Astra 6.1) to assist in weakening assumptions on the parameters appearing in \autoref{prop:UpperBound}, \autoref{thm:averaging} and \autoref{lemma:GDEx}. Moreover, LLMs were used for proofreading. 
All AI-assisted mathematical results were reviewed by the author, who assumes full responsibility for the content of this manuscript.

The computational experiments were entirely designed by the author and implemented in full by Codex.
  \end{abstract}
}

\begin{document}

\maketitle

\begin{abstract}
    We use two complementary averaging principles to derive a central flow that governs the macroscopic behavior of gradient descent at the edge of stability. For the stochastic analysis, we introduce a fast–slow system by formally separating gradient flow into stable and unstable components, then adding stochastic forcing to represent the rapid oscillations of the unstable component. Under appropriate geometric conditions on the loss function, we show that sharpness stabilizes asymptotically near its critical threshold and prove a stochastic averaging principle for the stable component. For the deterministic analysis, we prove an averaging principle directly for discrete gradient descent on a structured class of loss functions. The two approaches lead to the same effective differential equation: a correction to classical gradient flow accounts for the accumulated effect of fast oscillations on the slow dynamics through a correction to classical gradient flow that counterbalances progressive sharpening. It follows that the stable components of the stochastic model and discrete gradient descent remain asymptotically close over macroscopic time intervals.
\end{abstract}

\section{Introduction}\label{sec:intro}

One of the striking features of modern machine learning is that the training of highly complex, overparameterized models relies on remarkably simple optimization algorithms. The computational efficiency of first-order methods, such as gradient descent (GD) and stochastic gradient descent (SGD), is instrumental in making the training of large neural networks on massive datasets feasible. Despite their simplicity and the extensive mathematical literature devoted to their analysis, the mechanisms underlying their effectiveness in deep learning remain only partially understood.

Classical optimization theory provides a natural starting point for understanding the behavior of these algorithms. In particular, the descent lemma guarantees that gradient descent with learning rate \(\eta\) decreases the loss whenever its gradient is Lipschitz continuous with constant strictly smaller than \(2/\eta\). This condition establishes a fundamental relationship between the learning rate and the curvature of the loss landscape. In the classical picture, the learning rate must therefore be sufficiently small relative to the curvature encountered along the optimization trajectory to ensure a monotonic decrease of the objective function.

The empirical findings of \cite{cohen2021gradient}, however, challenged the relevance of this classical picture to neural network training. Their experiments revealed that, when neural networks are trained using full-batch gradient descent, the largest eigenvalue of the Hessian of the loss function, commonly referred to as the \textit{sharpness}, often increases throughout the initial stage of training until it reaches the critical value \(2/\eta\). Subsequently, the sharpness fluctuates around this threshold. Remarkably, despite operating in a regime where the classical sufficient condition for descent is violated, gradient descent continues to make progress: the loss exhibits non-monotonic behavior over short timescales while maintaining an overall decreasing trend over longer ones. This phenomenon, known as the \textit{Edge of Stability} (EoS), raises fundamental questions about the mechanisms governing optimization in deep learning and calls for mathematical descriptions that go beyond the classical stability framework.

Understanding this phenomenon requires addressing two distinct, although closely related, questions. The first concerns the mechanisms responsible for \textit{progressive sharpening}, namely the systematic increase in sharpness observed during the initial stages of training. The second concerns the dynamics of gradient descent once the sharpness has reached the critical threshold and classical stability conditions cease to hold.

Progressive sharpening remains the less understood of these two phenomena. Its explanation requires disentangling the interplay between the optimization algorithm and its hyperparameters, the architectural properties of the model, and the geometric and statistical structure of the training data. Although significant progress has been made in analytically tractable settings, particularly in the context of deep linear networks and minimalist neural network models (\cite{zhu2022understanding}, \cite{yoo2025understanding}, \cite{liu2026minimalist}), a quantitative explanation applicable to realistic nonlinear architectures remains elusive. The development of such an explanation has recently been identified as an important open direction toward a scientific theory of deep learning, see \cite[Open Direction 8]{simon2026there}.

The dynamics of gradient descent after reaching the edge of stability, on the other hand, have received considerable attention, leading to important empirical and theoretical advances, see \cite{damian2023self}, \cite{cohenunderstanding}. Two observations emerging from these studies are particularly relevant to the present work.

The first is of a modeling nature. Although gradient flow provides the standard continuous-time approximation of gradient descent, it fails to capture essential features of its dynamics at the edge of stability. This discrepancy is not merely a consequence of the finite learning rate, but reflects the emergence of a fundamentally different dynamical regime. In particular, the interaction between rapidly oscillating components and slowly evolving directions generates an effective contribution to the dynamics that is absent from classical gradient flow. This observation has motivated the introduction of alternative continuous-time models, including the \textit{central flow} \cite{cohenunderstanding}, \textit{edge flow} \cite{marion2026edge} and \textit{rod flow} \cite{regis2026rod, regis2026unifying}. These models have demonstrated a remarkable ability to reproduce the coarse-grained evolution of gradient descent beyond the classical stability threshold.

The second observation concerns the mechanism underlying this discrepancy. At the edge of stability, gradient descent exhibits rapid oscillations along directions associated with Hessian eigenvalues close to or above the critical threshold. These oscillations occur on a much faster timescale than the evolution of the iterates along the remaining, stable directions. Far from being an incidental feature of the optimization trajectory, they play a fundamental role in its macroscopic evolution through a mechanism identified by Damian et al. \cite{damian2023self}, typically referred as \textit{self-stabilization}. When the sharpness exceeds the critical threshold, oscillations along unstable directions are amplified. These oscillations generate an additional contribution to the dynamics along the stable directions, steering the iterates toward regions of lower sharpness. The competition between this curvature-reducing mechanism and the underlying tendency toward progressive sharpening gives rise to the characteristic fluctuations of the sharpness around \(2/\eta\).

These observations suggest that an appropriate continuous-time description of gradient descent at the edge of stability should not necessarily aim to reproduce its individual iterates. Instead, it should capture the macroscopic evolution of the optimization trajectory while retaining the effective influence of the unresolved microscopic oscillations. The central question is therefore how to derive a closed evolution equation for the slowly varying component of gradient descent without explicitly resolving its rapidly oscillating counterpart.

The main objective of this work is to address this question through the mathematical framework of averaging theory. We pursue two complementary approaches, one stochastic and one deterministic, which lead to the same effective description of the stable dynamics in the form of a central flow.

Our first approach consists in constructing a stochastic fast–slow system that reproduces the essential phenomenology of gradient descent at the edge of stability. Starting from the classical gradient flow, in \autoref{sec:TwoScaleSystem} we formally decompose the dynamics into stable and unstable components and introduce a stochastic forcing acting on the latter. The purpose of this forcing is to generate rapid fluctuations without requiring an explicit description of the microscopic oscillations of gradient descent. At this stage, the diffusion coefficient is left unspecified and is subsequently determined by the phenomenological properties that the model is intended to capture.

Although full-batch gradient descent is a deterministic algorithm, the introduction of stochasticity is motivated by a change in the level of description. Rather than attempting to reproduce the exact evolution of the unstable component, we seek to represent its statistical influence on the stable dynamics. Randomness thus serves as a modeling device for unresolved degrees of freedom, rather than as a source of intrinsic stochasticity in the optimization algorithm.

This modeling philosophy has a long tradition in the study of complex dynamical systems, particularly in geophysical fluid dynamics and climate modeling. In these fields, stochastic parameterizations are routinely employed to account for the influence of unresolved, rapidly evolving processes on the dynamics of resolved variables. Pioneering work by Hasselmann \cite{hasselmann1976stochastic}, followed by the systematic stochastic mode reduction framework developed by various authors \cite{majda2001mathematical}, \cite{flandoli2022additive}, \cite{luongo2026averaging}, established the relevance of such descriptions for deriving effective equations in systems exhibiting a separation of timescales. Our approach is inspired by the same principle: although the microscopic dynamics may be deterministic, a stochastic representation of their unresolved components can provide an effective and mathematically tractable description of their macroscopic influence.

A crucial aspect of our construction is the identification of the diffusion coefficient. To this end, we exploit the most distinctive phenomenological feature of the edge of stability, namely the stabilization of the sharpness around the critical value \(2/\eta\). The diffusion coefficient is calibrated so that the statistical contribution of the fast fluctuations counterbalances the progressive sharpening force. This choice is guided by a formal balance argument involving the second moment of the fast component. Establishing that this balance persists in the fully coupled, nonlinear system, however, requires a rigorous mathematical analysis. In \autoref{sec:TwoScaleSystem}, we show that, under suitable assumptions on the geometry of the loss function, the relative deviations of the sharpness from its critical value vanish uniformly in time, in probability, as the learning rate tends to zero. The resulting stochastic system therefore reproduces a defining feature of the EoS regime.

Having established this property,  \autoref{sec:averaging} investigates the effective dynamics of the stable component by means of a stochastic averaging principle. A distinctive feature of our analysis is that the learning rate itself governs the separation of timescales. In the regime under consideration, the initial sharpness scales as \(2/\eta\), so that the relaxation rate of the unstable component diverges as \(\eta\) tends to zero. Consequently, the learning-rate limit gives rise to an increasingly pronounced separation between the fast fluctuations and the stable evolution.

This is a singular small-learning-rate regime, substantially different from the one underlying the classical approximation of gradient descent by gradient flow. Indeed, although the learning rate vanishes, the product of the learning rate and the sharpness remains of order one. The effects associated with the discrete nature of gradient descent therefore cannot, in general, be regarded as negligible perturbations of gradient flow.

The choice of the learning rate as the asymptotic parameter is also motivated by empirical evidence. The EoS phenomenon has been observed across a broad range of learning rates, with smaller learning rates generally associated with a more prolonged progressive sharpening phase and a higher critical sharpness (\cite{cohen2021gradient}, \cite{yoo2025understanding}).

The resulting averaging theorem establishes that the stable component of the stochastic fast–slow system can be uniformly approximated, on macroscopic time intervals, by the solution of a deterministic differential equation. This effective equation is a central flow: the rapidly fluctuating component no longer appears explicitly, but its averaged contribution generates a correction to the classical gradient flow that balances progressive sharpening.

Our derivation is complementary to existing approaches to the construction of continuous-time models at the edge of stability. While the central flow \cite{cohenunderstanding} and edge flow \cite{marion2026edge} have been developed through direct modeling of the oscillatory dynamics of gradient descent, and recent perturbative analyses have investigated the separation of timescales underlying these dynamics \cite{berthier2026multiple}, here the effective equation arises from a rigorous stochastic averaging procedure applied to a system constructed to reproduce the relevant phenomenology. In this sense, our approach provides a mathematically rigorous justification of the central flows as averaged equations associated with unresolved fast fluctuations.

The analysis also identifies a collection of quantitative scaling conditions relating the sharpness to higher-order geometric quantities of the loss landscape. These conditions play a central role in controlling the fast fluctuations, establishing sharpness stabilization, and justifying the averaging procedure. Beyond their mathematical relevance, they suggest a set of experimentally accessible observables through which the applicability of the proposed effective description can be investigated. 

Indeed, in \autoref{sec:exper}, we examine the empirical compatibility of these scaling conditions with the loss landscapes encountered during the training of selected neural network architectures. We also consider settings in which the characteristic EoS behavior does not emerge, thereby investigating the limitations of the proposed modeling framework.

The stochastic approach described above has an intrinsic limitation: the construction of the fast–slow system is motivated by formal and phenomenological arguments rather than by a rigorous approximation theorem starting directly from the discrete gradient descent dynamics. Although the averaging procedure is mathematically justified, its microscopic starting point remains a modeling assumption. This motivates the second main contribution of the present work.

In \autoref{sec:approx}, we establish a deterministic averaging result directly for gradient descent, without introducing any stochastic forcing. To make a rigorous analysis of the discrete dynamics possible, we restrict our attention to a structured class of loss functions for which the unstable direction is fixed along a reference manifold. This class is sufficiently rich to retain the essential interaction between progressive sharpening and self-stabilization, while allowing for explicit control of the nonlinear coupling between the stable and unstable components. 

The key step of the analysis is to establish uniform control of the oscillations of both the sharpness and the unstable component over a macroscopic time interval. To this end, we exploit an energy structure associated with the self-stabilization mechanism and show that its control persists along the discrete dynamics in the small-learning-rate regime. This allows us to estimate the cumulative contribution of the rapidly oscillating component to the evolution of the stable variables and to establish a deterministic averaging principle.

Although the class of loss functions studied here is similar to that in \cite{berthier2026multiple}, our result is more closely connected to the coupling theorem of Damian et al. \cite{damian2023self}. Their theorem rigorously approximates gradient descent by a constrained trajectory and characterizes in detail the oscillatory deviations from that trajectory. Rather than tracking these microscopic oscillations, we study the effective dynamics of the stable component. Under stronger geometric assumptions, this shift in focus yields a uniform approximation over a macroscopic time horizon.

The effective equation obtained through this deterministic analysis coincides with the central flow derived through stochastic averaging. As a consequence, by comparing the two microscopic dynamics with their common effective description, we establish the asymptotic proximity between the stable component of gradient descent and that of the stochastic fast–slow system. This result provides a rigorous, albeit restricted, justification of the stochastic modeling approach introduced in \autoref{sec:TwoScaleSystem}.

Taken together, the stochastic and deterministic averaging results provide two complementary mathematical perspectives on the emergence of central flows at the edge of stability. They suggest that the macroscopic evolution of gradient descent can, under suitable conditions, be characterized without resolving the detailed structure of its microscopic oscillations, provided that their cumulative influence on the stable dynamics is appropriately retained. More broadly, this work contributes to the development of a mathematical description of optimization in deep learning based on effective dynamics, with the aim of identifying tractable evolution equations that preserve the essential mechanisms of otherwise complex training trajectories.

\subsection{Main contributions}
 The contributions of this work can be summarized as follows.
\begin{enumerate}
    \item We introduce a stochastic fast–slow model for gradient descent at the edge of stability, in which the unresolved oscillatory dynamics are represented through a phenomenologically calibrated stochastic forcing.
    \item We establish the asymptotic stabilization of the sharpness around the critical threshold and prove a stochastic averaging principle that identifies a central flow as the effective evolution of the stable component.
    \item For a structured class of loss functions, we establish a deterministic averaging principle directly for discrete gradient descent, providing a uniform approximation of its stable component by the same central flow over macroscopic time intervals.
    \item We investigate empirically the scaling assumptions underlying our theoretical results, providing quantitative geometric observables for assessing the applicability of the proposed effective description to neural network training.
\end{enumerate}

\section{A Stochastic Model for EoS Dynamics}\label{sec:TwoScaleSystem}
In this section, we derive the fast–slow system that will serve as the central object of our analysis in \autoref{sec:averaging}. The derivation is obtained by decomposing the standard gradient flow dynamics into components along the stable and unstable subspaces. We then modify the unstable component by introducing a stochastic forcing. As noted in \cite{cohenunderstanding}, gradient descent dynamics in the unstable direction are strongly oscillatory and difficult to predict; we capture these effects through randomness. We close the section by validating the resulting two-scale system. In particular, we show that along the stable dynamics the model reproduces the same phenomenology observed for gradient descent: sharpness oscillates at order $\eta^{-1}$. This supports both the relevance of the derived two-scale system and the inclusion of the random perturbation, since sharpness oscillations are precisely what reveal gradient flow’s failure to follow gradient descent dynamics.
\subsection{Derivation}
The content of this derivation will be mostly heuristic. Nevertheless, we introduce assumptions on the loss function, $L\in C^{\infty}(\R^d,\R)$, that will play a crucial role in the rigorous results.
 
\begin{ass}[Spectral Gap]\label{Ass:spectral Gap}

There exist $O\subset \R^d$ open set, $S_l\geq1$ and $v\in C^{\infty}(O,\R^d)$ and $S\in C^{\infty}(O,\R)$ such that, for all $x\in O$,
\begin{enumerate}
    \item it holds 
    \begin{equation*}
       |v(x)|=1,\quad  S(x)>S_l,\quad \nabla^2L(x)v(x)=S(x)v(x);
    \end{equation*}
    \item for all $w\in v(x)^{\perp}$, it holds
    \begin{equation*}
        |w\cdot \nabla^2L(x)w|\le \frac{S_l}{2}|w|^2. 
    \end{equation*}
\end{enumerate}
\end{ass}

In the following we will denote $v(x)^{\otimes 2}$ by $N(x)$ and $N(x)y$ by $P(x,y)$. Then, let
\[\ox=x-P(x,x), \quad \tx=P(x,x),\]
be the \textit{stable} and \textit{unstable} components. If $\dot{x_t}=-\nabla L(x_t)$, then the stable and unstable components evolve according to
\begin{equation}
    \begin{cases}
        \dot{\ox}_t&=-\nabla L(x_t)-\nabla P(x_t,x_t)(\nabla L(x_t),\nabla L(x_t))\\
        \dot{\tx}_t&=\nabla P(x_t,x_t)(\nabla L(x_t),\nabla L(x_t)).
    \end{cases}
\end{equation}
We make a heuristic adjustment to this evolution by treating the stable evolution as fully accounting for the spectral information. Specifically, we substitute $N(\ox_t)$ for $N(x_t)$ and assume that $\nabla^2L(\ox_t) \tx_t=S(\ox_t)\tx_t$.

Moreover, we replace $\nabla L(x_t)$ with its Taylor second-order expansion:
\[\nabla L(\ox_t)+\nabla^2L(\ox_t)\tx_t+\frac12\nabla^3L(\ox_t)(\tx_t,\tx_t).\]
These modifications are connected with assumptions on $\nabla^2 S$ that will be introduced in the validation part, namely \autoref{subsec:val}.
Then, the system becomes
\begin{equation*}
    \begin{cases}
        &\begin{aligned}\dot{\ox}_t=
            &-\nabla L(\ox_t)-\nabla^2L(\ox_t)\tx_t-\frac12\nabla^3L(\ox_t)(\tx_t,\tx_t)\\
            &-\nabla P(\ox_t,x_t)\left(\nabla L(\ox_t)+\nabla^2L(\ox_t)\tx_t+\frac12\nabla^3L(\ox_t)(\tx_t,\tx_t),\nabla L(\ox_t)+\nabla^2L(\ox_t)\tx_t+\frac12\nabla^3L(\ox_t)(\tx_t,\tx_t)\right),
        \end{aligned}\\
        &\dot{\tx}_t=\nabla P(\ox_t,x_t)\left(\nabla L(\ox_t)+\nabla^2L(\ox_t)\tx_t+\frac12\nabla^3L(\ox_t)(\tx_t,\tx_t),\nabla L(\ox_t)+\nabla^2L(\ox_t)\tx_t+\frac12\nabla^3L(\ox_t)(\tx_t,\tx_t)\right).
    \end{cases}
\end{equation*}
According to $P(x,y)$'s definition, we have that
\begin{equation}
    \begin{cases}
        &\begin{aligned}\dot{\ox}_t=
            &-(I-N(\ox_t))(\nabla L(\ox_t)+\nabla^2L(\ox_t)\tx_t+\frac12\nabla^3L(\ox_t)(\tx_t,\tx_t))\\
            &+(\nabla N)(\ox_t)\left(\ox_t+\tx_t,\nabla L(\ox_t)+\nabla^2L(\ox_t)\tx_t+\frac12\nabla^3L(\ox_t)(\tx_t,\tx_t)\right),
        \end{aligned}\\
        &\begin{aligned}\dot{\tx}_t=&-N(\ox_t)(\nabla L(\ox_t)+\nabla^2L(\ox_t)\tx_t+\frac12\nabla^3L(\ox_t)(\tx_t,\tx_t))\\
        &-(\nabla N)(\ox_t)\left(\ox_t+\tx_t,\nabla L(\ox_t)+\nabla^2L(\ox_t)\tx_t+\frac12\nabla^3L(\ox_t)(\tx_t,\tx_t)\right).\end{aligned}
    \end{cases}
\end{equation}

As mentioned, we model the oscillatory behaviour on the unstable scale by admitting a possible random forcing:
\begin{equation}\label{eq:FullTwoScaleSystem}
    \begin{cases}
        &\begin{aligned}\partial_t\ox_t=
            &-(I-N(\ox_t))(\nabla L(\ox_t)+S(\ox_t)\tx_t+\frac12\nabla^3L(\ox_t)(\tx_t,\tx_t))\\
            &+(\nabla N)(\ox_t)\left(\ox_t+\tx_t,\nabla L(\ox_t)+S(\ox_t)\tx_t+\frac12\nabla^3L(\ox_t)(\tx_t,\tx_t)\right),
        \end{aligned}\\
        &\begin{aligned}d\tx_t=&-N(\ox_t)(\nabla L(\ox_t)+S(\ox_t)\tx_t+\frac12\nabla^3L(\ox_t)(\tx_t,\tx_t))\\
        &-(\nabla N)(\ox_t)\left(\ox_t+\tx_t,\nabla L(\ox_t)+S(\ox_t)\tx_t+\frac12\nabla^3L(\ox_t)(\tx_t,\tx_t)\right)dt+\psi( \ox_t)v(\ox_t)dW_t,\end{aligned}
    \end{cases}
\end{equation}
where $W_t$ is a $1$- dimensional Brownian motion.

Rather than using the full system in \eqref{eq:FullTwoScaleSystem}, we assume that the terms involving $\nabla N$ can be dropped. For the losses discussed in \autoref{sec:approx}, these terms vanish exactly.

\subsection{Phenomenological validation}\label{subsec:val}
Our goal here is to validate the previously derived two-scale system. Because we are analyzing gradient descent dynamics in a highly unconventional regime, namely it is applied to a loss function whose second derivative is unbounded, we must focus on continuous-time evolutions that remain consistent with the empirical observations. In particular, we need to demonstrate that the two-scale system provides a suitable framework for analysis, as it accurately captures the characteristic behavior observed at the edge of stability.

 Let $M(x)=I-N(x)=I-v^{\otimes2}(x)$. Then, we introduce the crucial assumptions:
\begin{ass}[Polynomial scalings]\label{ass:scaling}
Under the spectral gap assumption on the open set $O\subset \R^d$, \autoref{Ass:spectral Gap}, assume that there exist $D\subset O$ and parameters $\sigma,\, \alpha_1,\, \alpha_2,\, \beta,\, \sigma , \,\gamma\in \R$  such that
    \begin{enumerate}
        \item $N_1:=\frac{M\nabla S}{S^{\alpha_1}}\in C^{}_b(D,\R^d)$ and there are $0<C_2<C_3$ such that
        \begin{equation}\label{alpha1lower}C_2\le |N_1(x)|\le C_3,\, \text{ for all }x\in D;\end{equation}
        \item $N_2:=\frac{v\cdot \nabla S}{S^{\alpha_2}},\, N_3:=\frac{v\cdot \nabla L}{S^\gamma}$, $(M\nabla^2S) S^{-\beta},$ $M\nabla L,\, (M\nabla v)S^{-\sigma}\in C^{}_b(D).$
    \end{enumerate}
\end{ass}

Finally, we must assume that progressive sharpening occurs. This is the central premise that explains why sharpness rises early in training. As mentioned in \autoref{sec:intro}, for real-world models and loss functions, it remains unclear which properties of the data or the network architecture actually lead to progressive sharpening.
\begin{ass}[Progressive sharpening]\label{ass:ProgSharp}
Under the previous assumptions, \autoref{Ass:spectral Gap} and \autoref{ass:scaling}, assume that there exists $C_1>0$ such that
\[S^{\alpha_1}(x)N_4(x):=-\nabla L(x)\cdot M(x)\nabla S(x)\geq C_1 |M(x)\nabla S(x)|>0,\quad \text{for all } x \in  D.\]
\end{ass}

As mentioned at the end of the previous subsection, we focus on \eqref{eq:FullTwoScaleSystem} neglecting $\nabla N$'s terms.

Let $z_t:=v(\ox_t)\cdot \tx_t$ and recall that $\nabla^3L(\ox_t)(v(\ox_t),v(\ox_t))=\nabla S(\ox_t)$ (see \cite[Lemma 2]{damian2023self}). Then, we consider the following two-scale system:
\begin{equation}\label{eq:2ScaleEffective}
\begin{cases}
    \dot{\ox}_t&=-M(\ox_t)\left(\nabla L(\ox_t)+\nabla S(\ox_t)\frac{z_t^2}2\right)\\
    dz_t&=\left[-v(\ox_t)\cdot \left(\nabla L(\ox_t)+\nabla S(\ox_t)\frac{z_t^2}2\right)-S(\ox_t)z_t\right]dt+\psi(\ox_t)dW_t,\\
    z_0&=0,\quad S(\ox_0)=2/\eta.
\end{cases}
\end{equation}

 Notice that we are considering a specific Cauchy problem: we express the fact that we are working at the edge of stability by requiring that the sharpness at the initial condition is of order $\eta^{-1}$.

\begin{prop}\label{prop:UpperBound}
    Let $(\Omega, \mathcal{F}, (\F_t)_{t}, \mathbb{P})$ be a stochastic basis with usual conditions and let $(W_t)_{t\geq 0}$ be a Brownian motion w.r.t. the filtration $(\F_t)_t$. 
    
    Assume that \autoref{Ass:spectral Gap}, \autoref{ass:scaling} and \autoref{ass:ProgSharp} hold on $D\subset O \subset \R^d$ with the following constraints 
    \begin{equation}\label{ParConstraints}
    \begin{aligned}&\alpha_1\in \left[0,\frac32\right),\quad \gamma <\left(\frac{4-3\alpha_1}{2}\right)\wedge\left(\frac{2-\alpha_1}{2}\right), \quad \alpha_2<\left(2-\frac{\alpha_1}{2}\right)\wedge\left(1+\frac{\alpha_1}{2}\right),\quad \beta <2, \quad  \alpha_2+\sigma<2.
    \end{aligned}\end{equation}

    Moreover, assume that there exists a solution $(\ox_t,z_t)$ to \eqref{eq:2ScaleEffective} adapted to $(\F_t)_t$ such that 
    \begin{equation}\label{ass:Domain}\lim_{\eta\to 0}\mathbb{P}(\tau_D<1)=0,\end{equation}
    where $\tau_D:=1\wedge \inf\{t\in [0,1]:\, \ox_t\not\in D\}.$

    If
    \begin{equation}\label{eq:phi}
    \psi(x)=\sqrt{4S(x)\frac{(-M(x)\nabla L(x)\cdot \nabla S(x))}{|M(x)\nabla S(x)|^2}},\end{equation}
    then for $p>1$ and $g(\eta)=(-\log \eta)^p $ there exists $f(\eta,m)$, for all $m\in \N$, such that 
    \begin{align}
        &\label{control}\lim_{\eta\to 0}g(\eta)=\infty, \quad \lim_{\eta\to 0}f(\eta,m)=1;\\
        &\label{UpperBound}\E\left[\sup_{t\in[0,1]}\frac{S^m(\ox_{t\wedge\tau})}{S^m(\ox_0)}\right]\le f(\eta,m),
    \end{align}
    where $\tau:=\inf\left\{t\geq 0:\, \frac{z_t^2|M(\ox_t)\nabla S(\ox_t)|^2}{-M(\ox_t)\nabla S(\ox_t)\cdot \nabla L(\ox_t)}> g(\eta)\right\}\wedge \tau_D$.
    Moreover, it holds that
    \begin{equation}\label{eq:StopTime}
        \lim_{\eta \to 0}\mathbb{P}(\tau<1)=0.
    \end{equation}
\end{prop}

This last result indicates that our two-scale system exhibits a fundamentally different behaviour compared to standard gradient flow. In fact, 
empirical observations show that, along the gradient flow dynamics, the sharpness continues to increase even beyond the critical threshold $S_C$. By contrast, the above result demonstrates that our slow component, on average, obeys the zeroth law of the edge of stability, meaning that the sharpness remains of order $1/\eta$ throughout the dynamics.

\begin{proof}
 We first establish an upper estimate for $\sup_{t\in [0,1]}\E[S^m(\ox_{t\wedge \tau})S^{-m}(\ox_0)]$. Although this step is not strictly required, it improves clarity and makes the constraints on all parameters explicit.  
Next, \eqref{UpperBound} follows by handling the only potentially delicate contribution, namely the martingale term. The remaining drift terms are treated in the same way as in the bound for $\sup_{t\in [0,1]}\E[S^m(\ox_{t\wedge \tau})S^{-m}(\ox_0)]$.

Let $\epsilon^{-1}:=g(\eta)$ and $\Sperp(x):=M(x)\nabla S(x).$ Then,

    \begin{equation}\label{firstEqS}
        \E\left[\frac{S^m(\ox_{t\wedge\tau})}{S^m(\ox_0)}\right]=1-\E\left[\int_0^{t\wedge \tau}m S^{m-1}(\ox_r)\Sperp(\ox_r)\cdot \left(\nabla L(\ox_r)+\nabla S(\ox_r)\frac{z_r^2}2\right)dr\right]S^{-m}(\ox_0).
    \end{equation}
    Therefore, we need to estimate the integral at the RHS. To ease readability, given any function $f$ of the sole $\ox$ component, such as $\nabla S$, we use $f_t$ to denote $f(\ox_t)$. 

    Given $\psi_t=\sqrt{4S_t\frac{-\Sperp_t\cdot \nabla L_t}{|\Sperp_t|^2}}$ and $m\in \N$ large enough, then It\^o formula implies that
    \begin{align}\label{ProperItoAppl}
        d\left(-\frac m2 S_t^{m-2}|\Sperp_t|^2z_t^2\right)=&\notag-\frac{m}{2}S_t^{m-2}|\Sperp_t|^2\left[-2 z_tv_t\cdot \left(\nabla L_t+\nabla S_t \frac{z_t^2}2\right)-2S_t z_t^2+4S_t\frac{-\Sperp_t\cdot \nabla L_t}{|\Sperp_t|^2}\right]dt\\
        &+\frac{mz_t^2S^{m-2}_t}{2}M_t\left(\nabla L_t+\nabla S_t\frac{z_t^2}2\right)\cdot[(m-2)S^{-1}_t\nabla S_t |\Sperp_t|^2+(\nabla |\Sperp|^2)_t]dt\\
        &\notag-m S_t^{m-2}|\Sperp_t|^2 z_t\psi_tdW_t.
    \end{align}
So,
\begin{align*}
    -\E\Big[\int_0^{t\wedge \tau}m S^{m-1}(\ox_r)\Sperp(\ox_r)&\cdot \left(\nabla L(\ox_r)+\nabla S(\ox_r)\frac{z_r^2}2\right)dr\Big]=\E\left[\frac{m}{2}S_{t\wedge \tau}^{m-2}|\Sperp_{t\wedge \tau}|^2z_{t\wedge \tau}^2\right]\\
    &+\E\left[\int_0^{t\wedge \tau}m z_rv_r\cdot \left(\nabla L_r+\nabla S_r\frac{z_r^2}2\right)S^{m-2}_r|\Sperp_r|^2dr\right]\\
    &+\E\left[\int_0^{t\wedge \tau} \frac {m z_r^2}2 M_r\left(\nabla L _r+\nabla S_r \frac{z_r^2}2\right)\cdot \nabla S_r(m-2)S^{m-3}_r|\Sperp_r|^2dr\right]\\
    &+\E\left[\int_0^{t\wedge \tau}\frac{m S_r^{m-2}z_r^2}{2}M_r\left(\nabla L _r+\nabla S_r \frac{z_r^2}2\right)\cdot\Big(M_r\nabla |M_r\nabla S_r|^2\Big)dr\right]
\end{align*}
 Now, we estimate each term separately:
\begin{align}
    &\label{est1}\begin{aligned}
        \E\left[\frac{m}{2}S_{t\wedge \tau}^{m-2}|\Sperp_{t\wedge \tau}|^2z_{t\wedge \tau}^2\right]\le \frac{\epsilon^{-1} m}2\E[S^{m-2}_{t\wedge \tau}(-\nabla L_{t\wedge \tau}\cdot \Sperp_{t\wedge \tau})]\lesssim m\epsilon^{-1}\E\left[S^{m-2+\alpha_1}_{t\wedge \tau}\right]
    \end{aligned}\\
    &\label{est2}\begin{aligned}
        \E\left[\int_0^{t\wedge \tau}m z_rv_r\cdot (\nabla L_r+\nabla S_rz_r^2)S^{m-2}_r|\Sperp_r|^2dr\right]
        &\lesssim m \epsilon^{-1/2}\int_0^t\E\left[S^{m-2+\frac{3}{2}\alpha_1+\gamma}_{r\wedge \tau}\right]dr\\
        &+m\epsilon^{-3/2}\int_0^t\E\left[S_{r\wedge \tau}^{m-2+\frac{\alpha_1}{2}+\alpha_2}\right]dr
    \end{aligned}\\
    &\label{est3}\begin{aligned}
        \E\left[\int_0^{t\wedge \tau} \frac {m z_r^2}2 M_r(\nabla L _r+\nabla S_r z_r^2)\cdot \nabla S_r(m-2)S^{m-3}_r|\Sperp_r|^2dr\right]\lesssim m(m-2)\epsilon^{-2}\int_0^t\E\left[S_{r\wedge \tau}^{m-3+2\alpha_1}\right]dr
    \end{aligned}\\
&\label{est4}\begin{aligned}\E\Bigg[\int_0^{t\wedge \tau}\frac{m S_r^{m-2}z_r^2}{2}M_r(\nabla L _r+\nabla S_r z_r^2)&\cdot\Big(M_r\nabla |M_r\nabla S_r|^2\Big)dr\Bigg]\lesssim\\
    & m\epsilon^{-2}\int_0^t\E\left[S^{m-2}_{r\wedge \tau}\left(S^\beta_{r\wedge \tau}+S^{\alpha_2+\sigma}_{r\wedge \tau}\right)\right]dr,
    \end{aligned}
\end{align}
where we have used that 
\[\frac12M(x)\nabla |M(x)\nabla S(x)|^2=(M\nabla^2S)(M\nabla S)(x)-(v\cdot \nabla S)(M\nabla v)(M\nabla S).\]
Since $\delta:=\max\left(\gamma -2+3\alpha_1/2,\alpha_2-2+\alpha_1/2,\,2\alpha_1-3,\beta-2,\alpha_2+\sigma-2\right)<0$, then

\begin{equation}\label{eq1}
    \begin{aligned}
        \E\left[\frac{S^m(\ox_{t\wedge\tau})}{S^m(\ox_0)}\right]&\le 1+ Cm\E\left[\frac{S^{m-1/2}(\ox_{t\wedge \tau})}{\epsilon S^m(\ox_0)}\right]+Cm^2\epsilon^{-2}\int_0^t\E\left[\frac{S^{m+\delta}(\ox_{r\wedge \tau})}{S^m(\ox_0)}\right]dr\\
        &\le 1+ \E\left[\frac{S^m(\ox_{t\wedge \tau})}{S^m(\ox_0)}\right]|\log\eta|^{-\frac{2m}{2m-1}}+\frac{|\log \eta|^{2m}(Cm)^{2m}}{S^m(\ox_0)\epsilon^{2m}}\\
        &+Cm^2\epsilon^{-2}S^{\delta}(\ox_0)\int_0^t\E\left[\frac{S^{m}(\ox_{r\wedge \tau})}{S^{m}(\ox_0)}\right]^{\frac{m+\delta}m}dr.
    \end{aligned}
\end{equation}
So,
\begin{equation}\label{eq2}
    \begin{aligned}
        \E\left[\frac{S^m(\ox_{t\wedge\tau})}{S^m(\ox_0)}\right]&\le \left[\left(1+\frac{|\log \eta|^{2m}(Cm)^{2m}}{S^m(x_0)\epsilon^{2m}}\right)+Cm^2\epsilon^{-2}S^{\delta}(\ox_0)\int_0^t\E\left[\frac{S^{m}(x_{r\wedge \tau})}{S^{m}(\ox_0)}\right]^{\frac{m+\delta}m}dr\right]\\
        &\qquad\times\left(1-|\log\eta|^{-\frac{2m}{2m-1}}\right)^{-1}.
    \end{aligned}
\end{equation}
Now, a standard comparison argument implies that
\begin{equation}\label{eq3}
\begin{aligned}
    \E\left[\frac{S^m(\ox_{t\wedge\tau})}{S^m(\ox_0)}\right]&\le\Bigg(\left(1+\frac{|\log \eta|^{2m}(Cm)^{2m}}{S^m(x_0)\epsilon^{2m}}\right)^{-\frac{\delta}{m}}\left(1-|\log\eta|^{-\frac{2m}{2m-1}}\right)^{\frac{\delta}{m}}\\
    &-\frac{\delta t}{m}\epsilon^{-2}Cm ^2 S^{\delta}(\ox_0)\left(1-|\log\eta|^{-\frac{2m}{2m-1}}\right)\Bigg)^{-\frac{m}{\delta}}.
    \end{aligned}
\end{equation}
Given that $\epsilon^{-1}=g(\eta)=(-\log \eta)^a$, we have that
\[ \E\left[\frac{S^m(\ox_{t\wedge\tau})}{S^m(\ox_0)}\right]\le f(\eta,m)\]
with $\lim_{\eta\to 0}f(\eta,m)=1.$

Now, we focus on proving the stronger claim, \eqref{UpperBound}.
By combining \eqref{firstEqS} and the computations performed on \eqref{ProperItoAppl}, we end up having

\begin{equation}
    \begin{aligned}
        \E\left[\sup_{t\in [0,\overline{t}]}\frac{S^m(\ox_{t\wedge\tau})}{S^m(\ox_0)}\right]&\le 1+ Cm\E\left[\sup_{t\in [0,\overline{t}]}\frac{S^{m-1/2}(\ox_{t\wedge \tau})}{\epsilon S^m(\ox_0)}\right]+Cm^2\epsilon^{-2}\int_0^{\overline{t}}\E\left[\sup_{u\in [0,r]}\frac{S^{m+\delta}(x_{u\wedge \tau})}{S^m(\ox_0)}\right]dr\\
        &+\E\left[S^{-m}(\ox_0)\sup_{t\in [0,\overline{t}]}\left|\int_0^{t\wedge \tau}S^{m-2}_r|\Sperp_r|^2z_r\psi_rdW_r\right|\right].
    \end{aligned}
\end{equation}

BDG inequality implies that 
\begin{equation*}
\begin{aligned}
    \E\left[\sup_{t\in [0,\overline{t}]}\left|\int_0^{t\wedge \tau}S^{m-2}_r|\Sperp_r|^2z_r\psi_rdW_r\right|\right]\Bigg]&\le\E\left[\left(\int_0^{\overline{t}}S^{2m-4}_{r\wedge \tau}|\Sperp_{r\wedge \tau}|^4z_{r\wedge \tau}^2\psi_{r\wedge \tau}^2d_r\right)^{1/2}\right]\\
    &\le \epsilon^{-1/2}\E\left[\left(\int_0^{\overline{t}}S^{2m-3+2\alpha_1}_{r\wedge \tau}d_r\right)^{1/2}\right]\\&\le \epsilon^{-1/2}\E\left[\sup_{t\in[0,\overline{t}]}S^{m-\frac32+\alpha_1}_{t\wedge \tau}\right]
\end{aligned}
\end{equation*}
So, we obtain \eqref{UpperBound} by replicating the estimates at \eqref{eq1}, \eqref{eq2} and \eqref{eq3}.

At last, we focus on the stopping time. Namely, we want to show \eqref{eq:StopTime}.

Let us consider $\rho:=\inf\left\{t\in[0,1]: S(\ox_t)\notin \left(\frac1\eta,\frac4\eta\right)\right\}\wedge 1.$ Since
\begin{equation}
    \mathbb{P}(\tau<1)\le \mathbb{P}(\rho<\tau, \rho<1)+\mathbb{P}<(\tau\le \rho, \tau<1)=:\mathbb{P}(A_1)+\mathbb{P}(A_2),
\end{equation}
we start by estimating $P(A_1)$. For $\theta:=\tau\wedge \rho$, \eqref{firstEqS} and \eqref{ProperItoAppl} imply that
\begin{equation}
    \begin{aligned}
        \sup_{t\in [0,1]}\left|\frac{S(\ox_{t\wedge \theta})}{S(\ox_0)}-1\right| \lesssim \eta^{-\delta} g(\eta)^{2}+\sup_{t\in[0,1]}\left|\int_0^{t\wedge\theta}S^{-1}_r|\Sperp_r|^2z_r\psi_rdW_r\right|S(\ox_0)^{-1}.
    \end{aligned}
\end{equation}
Then, on $A_1$, we have that, for $\eta$ small enough, it holds
\[\sup_{t\in[0,1]}\left|\int_0^{t\wedge\theta}S^{-1}_r|\Sperp_r|^2z_r\psi_rdW_r\right|S(\ox_0)^{-1}\geq 1/3.\]
Therefore, 
\begin{equation}\label{est:PA1}
\begin{aligned}
    \mathbb{P}(A_1)\le \mathbb{P}\left(\sup_{t\in[0,1]}\left|\int_0^{t\wedge\theta}S^{-1}_r|\Sperp_r|^2z_r\psi_rdW_r\right|S(\ox_0)^{-1}>\frac{1}{3}\right)&\lesssim \frac{\mathbb{E}\left[\int_0^1\mathbf{1}_{s\le \theta}S^{-2}_r|\Sperp_r|^4z_r^2\psi_r^2dr\right]}{S(\ox_0)^2}\\&\lesssim g(\eta) S(\ox_0)^{2\alpha_1-3}.
    \end{aligned}
\end{equation}
Now, we focus on $\mathbb{P}(A_2).$ In particular, thanks to \autoref{ass:scaling} and to the localization assumption, namely \eqref{ass:Domain}, we can focus on 
\[\mathbb{P}(\xi\le \rho, \xi<1),\]
where $\xi:=\inf\{t\in [0,1]:\, S_t^{\alpha_1}z_t^2>hg(\eta)\}$, for $h$ small enough. Let $y_t=S_t^{\alpha_1/2}z_t$ and $V(y)=\exp{(\nu y^2)}$, then 
\begin{equation}
\begin{aligned}
    dV(y_t)&=2\nu y_tV(y_t)\left[-S_ty_t-\frac{\alpha_1}{2}\frac{\Sperp_t\cdot (\nabla L_t+\nabla S_tz_t^2)}{S_t}y_t-v_t\cdot(\nabla L_t+\nabla S_tz_t^2)S^{\frac{\alpha_1}{2}}_t\right]dt\\
    &+2\nu V(y_t)(1+2\nu y_t^2)S^{\alpha_1+1}_t\frac{-\Sperp_t\cdot \nabla L_t}{|\Sperp_t|^2}dt+2\nu y_tV(y_t)S^{\frac{\alpha_1}{2}}_t\psi_tdW_t.
\end{aligned}
\end{equation}
Let us estimate the drift up to $\xi\wedge\rho$. Indeed, 
\begin{align}
        \frac{\alpha_1}{2}\frac{\nabla_MS_t\cdot \nabla L_t}{S_t}y_t^2&\lesssim S_ty_t^2S_t^{\alpha_1-2}\lesssim \eta^{2-\alpha_1}S_ty_t^2,\\
        |y_t||v_t\cdot \nabla L_t|S_t^{\alpha_1/2}&\label{Young}\lesssim S_t^{\alpha_1/2+\gamma}\lambda+S_ty_t^2\lambda^{-1}\lesssim S_t\lambda+S_ty_t^2\lambda^{-1},\\
        |v_t\cdot \nabla S_t||y_t|^3S_t^{-\alpha_1/2}&\lesssim S_{t}^{\alpha_2-\alpha_1/2}g(\eta)y_t^2\lesssim g(\eta)\eta^{1+\alpha_1/2-\alpha_2}S_ty_t^2,\\
        2\nu y_t^2 \frac{-\nabla_MS_t\cdot \nabla L_t}{|\nabla_MS_t|^2}S_t^{\alpha_1+1}&\lesssim 2\nu S_ty_t^2,
    \end{align}
    where we have exploited \autoref{ass:scaling}, Young's inequality on \eqref{Young}, and the stopping time bound. Moreover, we have that
\begin{align}
    -\frac{\alpha_1}{2}|\nabla_MS_t|^2y_t^2z_t^2S_t^{-1}\le 0,\quad S_t^{\alpha_1+1}\frac{-\nabla_MS_t\cdot \nabla L_t}{|\nabla_MS_t|^2}\lesssim S_t.
\end{align}
Therefore, picking $\nu$, $\eta$ and $\lambda^{-1}$ small enough, allows us to estimate the drift by $S_t\left(\overline{C}-\frac12y_t^2\right)2\nu V(y_t)$. So,
\[\mathbb{E}\left[V(y_{\xi\wedge \rho})\right]\lesssim 1 +\mathbb{E}\left[\int_0^{\xi\wedge\rho}2\nu V(y_s)\eta^{-1}\left(\overline{C}-\frac12 y_s^2\right)ds\right]\le 1+\eta^{-1},\]
where the last inequality is due to $\exp{(2\nu y^2})\left(\overline{C}-\frac12 y^2\right)$ being bound from above.

Now, 
\begin{equation}\label{PA2}
    \mathbb{P}(A_2)\le \mathbb{P}(\xi\le \rho, \xi <1)\le \mathbb{P}\left(V(y_{\xi \wedge \rho})>\frac12\exp(2\nu h g(\eta))\right)\lesssim\eta^{-1}\exp(-2\nu h g(\eta)).
\end{equation}
Therefore, \eqref{est:PA1} and \eqref{PA2} conclude the proof.
\end{proof}
\begin{oss}
    \begin{enumerate}
        \item There is a close link between the formula for $\psi$ and the self-stabilization mechanism first introduced in \cite{damian2023self}. In that work, the authors relate the evolution of sharpness, $Y_t:=S(\ox_t)-\frac{2}{\eta}$, to GD’s magnitude along the unstable direction, $X_t:=|z_t|$, via the following two-dimensional ODE:
\begin{equation}\label{selfstab_eq}
    \begin{cases}
        \dot{X}_t=X_tY_t,\\
        \dot{Y}_t=\alpha-\frac{\beta}{2}X_t^2,
    \end{cases}
\end{equation}
where $\alpha$ and $\beta$ represent, respectively, the progressive sharpening term $-\nabla L\cdot M\nabla S$ and the quantity $|M\nabla S|^2$. Their analysis relies on treating $\alpha$ and $\beta$ as approximately constant on the timescale of $(X_t,Y_t)$. They then prove that $(\sqrt{2\alpha/\beta},0)$ is the unique equilibrium of the system and, essentially, that $X_t$ remains bounded by $\sqrt{2\alpha/\beta}$. Observe that, if we model our fast dynamics with an Ornstein–Uhlenbeck approximation, our selection of $\phi$ ensures the fast scale has characteristic size $\frac{\sqrt{-M\nabla L\cdot \nabla S}}{|M\nabla S|}$, matching exactly the value obtained in their simplified framework.
\item The key assumptions, such as \autoref{ass:scaling}, must be stated in a localized form. No loss function can satisfy these requirements on the entire space $\R^d.$ Indeed, for instance, when $\alpha_1>1$ we have
\[\partial_tS(\phi_t)=-M(\phi_t)\nabla L(\phi_t)\cdot \nabla S(\phi_t)\geq cS^{\alpha_1}(\phi_t),\]
where $\phi_t$ solves $\dot{\phi}_t=-M(\phi_t)\nabla L(\phi_t).$ Consequently, $S(\phi_t)$ blows up in finite time, which contradicts the assumptions.
    \end{enumerate}
\end{oss}
Now we can state a corollary, which essentially provides a lower bound control for $S(\ox_t)S^{-1}(\ox_0).$
\begin{corollario}\label{lowerBound}
    Under the same assumption of the previous proposition, consider $g(\eta)=(-\log\eta)^p$ for $p>1$. Then, it holds that
        \begin{equation}
        \lim_{\eta\to 0}\E\left[\sup_{t\in[0,1]}\left|\frac{S(\ox_{t\wedge \tau})}{S(\ox_0)}-1\right|\right]=0.
    \end{equation}
\end{corollario}
\begin{proof}
   Since 
   \[S(\ox_{t\wedge \tau})=S(\ox_0)-\int_0^{t\wedge \tau}\Sperp(\ox_r)\cdot \left(\nabla L(\ox_r)+\nabla S(\ox_r)\frac{z_r^2}2\right)dr,\]
   then \eqref{ProperItoAppl} implies that
   \begin{equation}
       \begin{aligned}
           \sup_{t\in [0,1]}\left|\frac{S(\ox_{t\wedge \tau})}{S(\ox_0)}-1\right|&\le g(\eta) \frac{S^{1/2}(\ox_{t\wedge \tau})}{S(\ox_0)}+g(\eta)^2\sup_{t\in [0,1]}\left|\int_0^{t\wedge \tau}\frac{S^{1+\delta}(\ox_r)}{S(\ox_0)}dr\right|\\
           &+S^{-1}(\ox_0)\sup_{t\in [0,1]}\left|\int_0^{t\wedge \tau}S^{-1}(\ox_r)|\Sperp(\ox_r)|^2z_r\psi(\ox_r)dW_r\right|.
       \end{aligned}
   \end{equation}
   Then, BDG's inequality and estimates similar to \eqref{est1}, \eqref{est2}, \eqref{est3} and \eqref{est4} imply that
   \begin{equation}
       \begin{aligned}
           \E\left[\sup_{t\in [0,1]}\left|\frac{S(\ox_{t\wedge \tau})}{S(\ox_0)}-1\right|\right]&\lesssim g(\eta) \eta^{1/2}\E\left[\frac{S^{1/2}(\ox_{t\wedge \tau})}{S^{1/2}(\ox_0)}\right]+g(\eta)^2 \eta^{-\delta}\E\left[\sup_{t\in [0,1]}\frac{S^{1+\delta}(\ox_{t\wedge \tau})}{S^{1+\delta}(\ox_0)}\right]\\
           &+\sqrt{g(\eta)}\E\left[\left(\int_0^1S^{2\alpha_1-1}(\ox_{t\wedge \tau})dr\right)^{1/2}\right]S^{-1}(\ox_0)
       \end{aligned}
   \end{equation}
   for some $\delta <0$.
   Then, \eqref{UpperBound} allows to conclude.
\end{proof}

\section{A Stochastic Averaging Principle}\label{sec:averaging}
Based on the claim of the previous section, we can reformulate \eqref{eq:2ScaleEffective} as follows:
\begin{equation}\label{eq:Rescaled2scale}
\begin{cases}
    \dot{\ox}_t&=-M(\ox_t) \nabla L(\ox_t)-\frac{N_1(\ox_t)S^{\alpha_1}(\ox_t)}{S^{\alpha_1}(\ox_0)}\frac{2^{\alpha_1}z_t^2}{
    \eta^{\alpha_1}}\\
    dz_t&=-\frac{N_3(\ox_t) S^{\gamma}(\ox_t)}{S^{\gamma}(\ox_0)}(\frac{2}{\eta})^\gamma-\frac{N_2(\ox_t)S^{\alpha_2}(\ox_t)}{S^{\alpha_2}(\ox_0)}\frac{2^{\alpha_2}z_t^2}{\eta^{\alpha_2}}-\frac{S(\ox_t)}{S(\ox_0)}\frac{2 z_t}\eta dt+\frac{2^{1-\frac{\alpha_1}{2}}}{\eta^{(1-\alpha_1)/2}}\left(\frac{S(\ox_t)}{S(\ox_0)}\right)^{\frac{1-\alpha_1}{2}}\frac{\sqrt{N_4(\ox_t)}}{|N_1(\ox_t)|}dW_t.\\
\end{cases}
\end{equation}
In the following, for the sake of readability, we will use the following notations:
\[\nabla_ML(x):=M(x)\nabla L(x),\quad s(\ox_t):=\frac{S(\ox_t)}{S(\ox_0)}, \quad \sigma(x)=\frac{\sqrt{N_4(x)}}{|N_1(x)|}.\]
As in the previous section, given any function $f$ of the sole $\ox$ component, such as $\nabla S$, we use $f_t$ to denote $f(\ox_t)$. Then, we work on the following two-scale system:
\begin{equation}\label{eq:Rescaled2scale}
\begin{cases}
    \dot{\ox}_t&=-\Lpar_t-(N_1s^{\alpha_1})_t\frac{2^{\alpha_1}z_t^2}{
    \eta^{\alpha_1}}\\
    dz_t&=-(N_3s^\gamma)_t(\frac{2}{\eta})^\gamma-(N_2s^{\alpha_2})_t\frac{2^{\alpha_2}z_t^2}{\eta^{\alpha_2}}-s_t\frac{2 z_t}\eta dt+\frac{2^{1-\frac{\alpha_1}{2}}}{\eta^{(1-\alpha_1)/2}}\left(s^{(1-\alpha_1)/2}\sigma\right)_tdW_t.\\
\end{cases}
\end{equation}
Let us emphasize that we have identified a two-scale system that reproduces the experimentally observed phenomenology and clearly exhibits a fast-scale evolution controlled by the learning rate parameter.

Now, we can present the stochastic averaging result.
\begin{thm}\label{thm:averaging}
    Assume \autoref{prop:UpperBound}'s hypotheses, that \[\gamma+\sigma<1, \quad \beta<1+\alpha_1, \quad \alpha_2+\sigma<1+\alpha_1, \quad \sigma<1\]
    and that $b(x):=-\nabla_M L(x)+\frac{(\nabla_ML(x)\cdot\nabla S(x))M(x)\nabla S(x)}{|M(x)\nabla S(x)|^2}$ satisfies
    \begin{equation}\label{bIncrement}
        (x-y)\cdot (b(x)-b(y))\lesssim|x-y|^2, \text{ for all }x,y\in D.
    \end{equation}
    For any $\eta>0$, consider $\ox_0^\eta$ such that $S(\ox_0^\eta)=2/\eta$ and consider $(x^\eta_t)_{t\in[0,1]}\subset D$  solution to 

    \begin{equation}\label{eq:averaged}
        \begin{cases}
            \dot{x}^\eta_t=b(x_t^\eta),\\
            x^\eta_0=\ox_0^\eta
        \end{cases}
    \end{equation}
    and $(\ox^\eta_t,z_t^\eta)$ solving 
    \begin{equation}\label{eq:twoscale}
    \begin{cases}
    \dot{\ox}^\eta_t&=-\Lpar(\ox^\eta_t)-(N_1s^{\alpha_1})(\ox^\eta_t)\frac{2^{\alpha_1}(z_t^\eta)^2}{
    \eta^{\alpha_1}},\\
    dz_t^\eta&=-(N_3s^\gamma)(\ox^\eta_t)(\frac{2}{\eta})^\gamma-(N_2s^{\alpha_2})(\ox^\eta_t)\frac{2^{\alpha_2}(z_t^\eta)^2}{\eta^{\alpha_2}}-s(\ox^\eta_t)\frac{2 z_t^\eta}\eta dt+\frac{2^{1-\frac{\alpha_1}{2}}}{\eta^{(1-\alpha_1)/2}}\left(s^{(1-\alpha_1)/2}\sigma\right)(\ox^\eta_t)dW_t,\, \\
    \ox_0^\eta&=x^\eta_0,\quad z_0^\eta=0.
\end{cases}
\end{equation}
Then for any $\delta>0$, it holds that
\begin{equation}\label{AveragingClaim}
    \lim_{\eta\to 0}\mathbb{P}\left(\sup_{t\in[0,1]}|x^\eta_t-\ox_t^\eta|>\delta\right)=0.
\end{equation}
\end{thm}
\begin{proof}
For the sake of readability we will denote $x^\eta_t$ by $x_t$ and $(\ox^\eta_t,z^\eta_t)$ by $(\ox_t,z_t)$.
Moreover, given any function $f$ of the sole $\ox$ component, such as $\nabla S$, we use $f_t$ to denote $f(\ox_t)$.

Thanks to \eqref{eq:StopTime} and \autoref{ass:ProgSharp}, there is $c>0$ such that \[\hat{\tau}:=\inf\left\{t\geq 0: S^{\alpha_1}(\ox_t)z_t^2>c g(\eta)\right\}\wedge \tau_D,\] satisfies
\[\lim_{\eta\to 0}\mathbb{P}(\overline{\tau}=1)=1.\]
Moreover, we have that the same holds for $\overline{\tau}:=\hat{\tau}\wedge \inf\left\{t\geq 0: S(\ox_{t\wedge \tau})\notin \left(\frac1\eta,\frac4\eta\right)\right\}$ thanks to \eqref{lowerBound}.
Therefore, we can work assuming that $S^{\alpha_1}(\ox_t)z_t^2\le cg(\eta)$, $\ox_t\in D$ and $S(\ox_t)\in \left(\frac1\eta,\frac4\eta\right).$

Consider $h_t=S^{\alpha_1/2}_tz_t$, then we deal with
\begin{equation}
    \begin{cases}
        \dot{\ox_t}=-\nabla_ML_t-(N_1)_th^2_t\\
        \begin{aligned}
            dh_t&=\Bigg[-(N_3s^{\frac{2\gamma+\alpha_1}2})_t \left(\frac2\eta\right)^{\frac{2\gamma+\alpha_1}2}-(N_2 s^{\frac{2\alpha_2-\alpha_1}2})_t\left(\frac{2}{\eta}\right)^{\frac{2\alpha_2-\alpha_1}2}h_t^2-s_t\frac{2h_t}{\eta}\\
            &+\frac{\alpha_1}{2}(N_4s^{\alpha_1-1})_t\left(\frac{2}{\eta}\right)^{\alpha_1-1}h_t-\frac{\alpha_1}{2}(|N_1|^2s^{\alpha_1-1})_t\left(\frac{2}{\eta}\right)^{\alpha_1-1}h_t^3\Bigg]+\frac{2}{\sqrt{\eta}}s_t^{\frac12}\sigma_t dW_t\\
            &=:\left(-\frac{2s_th_t}{\eta}+d(\ox_t,h_t,h_t^2,h_t^3)\right)dt+\frac{2}{\sqrt{\eta}}s_t^{\frac12}\sigma_t dW_t,
        \end{aligned}
        \\
    \ox_0=x^\eta_0,\quad h_0=0.
    \end{cases}
\end{equation}
Now, we aim to prove the claim by generalizing the approach used in \cite[Theorem 9.1]{freidlin1998random} to handle the nonlinear terms appearing in the drift of the fast-scale evolution.

Consider $P=\{t_0=0,\dots, t_k=k\Delta,\dots,t_N=1 \}$ for $\Delta=\eta(-\log\eta)^b$, where $b>5p$. Then for any $k<N$, we define two stochastic processes on $[t_k,t_{k+1})$:
\begin{align}
    &\oh_t=h_{k}+\int_{t_k}^t\left(-\frac{2s_k\oh_r}{\eta}+d(\ox_k,\oh_r,\oh_rh_r,\oh_rh_r^2)\right)dt+\int_{t_k}^t\frac{2}{\sqrt{\eta}}s_k^{\frac12}\sigma_kdW_t,\\
    &\tih_t=\text{sgn}(\oh_{t_k})(|\oh_{t_k}|\wedge 1)+\int_{t_k}^t\left(-\frac{2s_k\tih_r}{\eta}+d(\ox_k,\tih_r,\tih_rh_r,\tih_rh_r^2)\right)dt+\int_{t_k}^t\frac{2}{\sqrt{\eta}}s_k^{\frac12}\sigma_kdW_t,
\end{align}
where $h_k:=h_{t_k}$ and any function $f(\ox_t)$ in the drift and the diffusion, such as $s(\ox_t)$, has been replaced by its value at $t_k$ and denoted by $f_k$.

Let us start by looking for preliminary estimates on the distance between $h_t$, $\oh_t$ and $\tih_t$.

Let $w_t:=\oh_t-\tih_t$, for $t\in [t_k,t_{k+1}).$ It solves
\begin{equation}
\begin{aligned}
    w_t^2=(\oh_{t_k}-\tih_{t_k})^2&+\int_{t_k}^t2w_r^2\Bigg(-\frac{2s_k}{\eta}+\frac{\alpha_1}{2}(N_4s^{\alpha_1-1})_k\left(\frac2\eta\right)^{\alpha_1-1}\\
    &-(N_2s^{\frac{2\alpha_2-\alpha_1}{2}})_k\left(\frac2\eta\right)^{\frac{2\alpha_2-\alpha_1}{2}}h_r-\frac{\alpha_1}2(|N_1|^2s^{\alpha_1-1})_k\left(\frac2\eta\right)^{\alpha_1-1}h_r^2\Bigg)dr.
\end{aligned}
\end{equation}
Since $g(\eta)=(-\log \eta)^p$, $\alpha_1<2$ and $\frac{2\alpha_2-\alpha_1}{2}<1$, then, for $\eta$ small enough, it holds 
\begin{equation}
\begin{aligned}
    w_t^2\le(\oh_{t_k}-\tih_{t_k})^2\exp\Bigg(-\frac{s_k(t-t_{k})}{\eta}\Bigg)\lesssim g(\eta)\exp\Bigg(-\frac{s_k(t-t_{k})}{\eta}\Bigg).
    \end{aligned}
\end{equation}
So, 
\begin{equation}\label{stima1}
    \int_0^1w_t^2dt\lesssim g(\eta)\sum_{k=0}^{N-1}\int_{t_k}^{t_{k+1}}\exp\Bigg(-\frac{s_k(t-t_{k})}{\eta}\Bigg)dt\lesssim g(\eta)\Delta^{-1}\eta.
\end{equation}
Now, $v_t=h_t-\oh_t$ solves
\begin{equation}
    \begin{aligned}
        v_t^2=&\int_{t_k}^t\Bigg[\left(\frac{2}{\eta}\right)^{\frac{2\gamma+\alpha_1}{2}}\left((N_3s^{\frac{2\gamma+\alpha_1}{2}})_k-(N_3s^{\frac{2\gamma+\alpha_1}{2}})_r\right)\\
        &+\left(\frac2\eta\right)^{\frac{2\alpha_2-\alpha_1}{2}}h_r\left(\oh_r(N_2s^{\frac{2\alpha_2-\alpha_1}{2}})_k-h_r(N_2s^{\frac{2\alpha_2-\alpha_1}{2}})_r\right)\\
        &+\frac{\alpha_1}{2}\left(\frac2\eta\right)^{\alpha_1-1}\left((N_4s^{\alpha_1-1})_rh_r-(N_4s^{\alpha_1-1})_k\oh_r\right)-\frac{2}{\eta}\left((s_r-s_k)h_r+s_kv_r\right)
        \\&-\frac{\alpha_1}{2}\left(\frac2\eta\right)^{\alpha_1-1}h_r^2\left((|N_1|^2s^{\alpha_1-1})_rh_r-(|N_1|^2s^{\alpha_1-1})_k\oh_r\right)\Bigg]2v_rdr\\
        +&\int_{t_k}^t\frac{4}{\eta}(s_r^{\frac12}\sigma_r-s_k^{\frac12}\sigma_k)^2dr+\int_{t_k}^t\frac{4v_r}{\sqrt{\eta}}(s_r^{\frac12}\sigma_r-s_k^{\frac12}\sigma_k)dW_r.
    \end{aligned}
\end{equation}
Then,
\begin{equation}\label{stima2}
    \begin{aligned}
        \int_{t_k}^t2s_kv_r^2dt\le&\int_{t_k}^t\Bigg[\left(\frac{2}{\eta}\right)^{\frac{2\gamma+\alpha_1-2}{2}}\left((N_3s^{\frac{2\gamma+\alpha_1}{2}})_k-(N_3s^{\frac{2\gamma+\alpha_1}{2}})_r\right)\\
        &+\left(\frac2\eta\right)^{\frac{2\alpha_2-\alpha_1-2}{2}}h_r\left(\oh_r(N_2s^{\frac{2\alpha_2-\alpha_1}{2}})_k-h_r(N_2s^{\frac{2\alpha_2-\alpha_1}{2}})_r\right)\\
        &+\frac{\alpha_1}{2}\left(\frac2\eta\right)^{\alpha_1-2}\left((N_4s^{\alpha_1-1})_rh_r-(N_4s^{\alpha_1-1})_k\oh_r\right)-\left((s_r-s_k)h_r\right)
        \\&-\frac{\alpha_1}{2}\left(\frac2\eta\right)^{\alpha_1-2}h_r^2\left((|N_1|^2s^{\alpha_1-1})_rh_r-(|N_1|^2s^{\alpha_1-1})_k\oh_r\right)\Bigg]2v_rdr\\
        +&\int_{t_k}^t2(s_r^{\frac12}\sigma_r-s_k^{\frac12}\sigma_k)^2dr+\int_{t_k}^t2\sqrt{\eta}v_r(s_r^{\frac12}\sigma_r-s_k^{\frac12}\sigma_k)dW_r\\
        &=:D_1+D_2+D_3+D_4+D_5+D_6+\int_{t_k}^t2\sqrt{\eta}v_r(s_r^{\frac12}\sigma_r-s_k^{\frac12}\sigma_k)dW_r.
    \end{aligned}
\end{equation}
We must bound every term on the right-hand side except for the martingale component. 

We treat $D_1,\, D_2,\,D_3$ and $D_5$ differently from $D_4$ e $D_6$. Indeed, $D_2,\, D_3,\,D_5$ can be decomposed as 
\[D_i=D_i^1+D_i^2,\, \text{for }i=2,3,5;\]
where $D^2_i$ have the structure 
\[ \int_{t_k}^t \eta^{\epsilon_1} g(\eta)^{\epsilon_2}f_kv_r^2dr,\]
with $\epsilon_1>0,\,f\in C_b(D).$ Therefore, they can be absorbed into \eqref{stima2}'s LHS for $\eta$ small enough.

Instead, $D_1,\, D_2^1,\,D_3^1$ and $D_5^1$ can be reformulated as 
\[I_1=\int_{t_k}^t \eta^{\epsilon_1}g(\eta)^{\epsilon_2} (f_r-f_k)v_rdr,\]
where $\epsilon_1>0$, $\epsilon_2\geq0$ and $f\in C_b(D).$
Therefore, Young's inequality implies that
\begin{equation}\label{I1}
    \E\left[ I_1\right]\le  \eta^{\epsilon_1} g(\eta)^{\epsilon_2}\E\left[\int_{t_k}^tv_r^2dr\right]+ \eta^{\epsilon_1}g(\eta)^{\epsilon_2}\Delta,
\end{equation}
where the first term at the RHS can be absorbed into \eqref{stima2}'s LHS for $\eta$ small enough.

Now, we focus on $D_4$ and $D_6$. Regarding $D_4$, we have that
\begin{equation}\label{D4}
    \begin{aligned}
        \E[D_4]&\lesssim\E\left[\int_{t_k}^t|v_r|g(\eta)^{1/2}\eta|S_r-S_k|dr\right]\lesssim\E\left[\int_{t_k}^t|v_r|g(\eta)^{1/2}\eta  \left|\int_{t_k}^r\nabla S_v\cdot(-\nabla_ML_v-(N_1)_vh^2_v)dv\right|dr\right]\\
&\lesssim\E\left[\int_{t_k}^t|v_r|g(\eta)^{3/2}\eta |r-t_k|dr\sup_{r\in [t_k,t]}S_r^{\alpha_1}\right]\lesssim\E\left[\int_{t_k}^t|v_r| g(\eta)^{3/2}\eta^{1-\alpha_1}|r-t_k|dr\sup_{r\in [t_k,t]}s_r^{\alpha_1}\right]\\
&\lesssim \E\left[c\int_{t_k}^tv_r^2dr\right]+c^{-1}\E\left[\sup_{r\in [t_k,t]}s_r^{2\alpha_1}\right]\Delta^{3}g(\eta)^3\eta^{2-2\alpha_1}\lesssim \E\left[c\int_{t_k}^tv_r^2dr\right]+\Delta^2g(\eta)^3,
    \end{aligned}
\end{equation}
where the second-last inequality is due to Young's inequality, while the last one is due to $\alpha_1<3/2$. Notice that by picking $c$ small enough we can absorb $ \E\left[c\int_{t_k}^tv_r^2dr\right]$ through \eqref{stima2}. 

At last, we consider $D_6$. Given $\nu=\max(0,\gamma+\sigma, \beta-\alpha_1,\alpha_2+\sigma-\alpha_1,\alpha_1-1)$, we have that 
\begin{equation}
\begin{aligned}
    \left|\sigma_rs_r^{1/2}-\sigma_ks_k^{1/2}\right|&\lesssim|\eta^{1/2}(\sigma_rS_r^{1/2}-\sigma_kS^{1/2}_k)|\\
    &=\Bigg|\eta^{1/2}\int_{t_k}^rS^{1/2}_u(M\nabla \sigma)_u\cdot(-\nabla_ML_u-(N_1)_uh_u^2)du\\
    &+\eta^{1/2}\int_{t_k}^r\frac{\sigma_u}2S^{-1/2}_u(M\nabla S)_u\cdot(-\nabla_ML_u-(N_1)_uh_u^2)du\Bigg|\\
    &\lesssim |r-t_k|g(\eta)\left[\left(\sup_{u\in [t_k,r]}s_u^{\alpha_1-1/2}\right)\eta^{1-\alpha_1} +\left(\sup_{u\in [t_k,r]}s_u^{1/2+\nu}\right)\eta^{-\nu}\right],
\end{aligned}
\end{equation}
where we have used that for all $u \in v^{\perp}$
\begin{align}
    u\cdot\nabla \sigma&=\frac{u\cdot\nabla N_4}{2|N_1|\sqrt{N_4}}-\frac{\sqrt{N_4}}{2|N_1|^3}u\cdot\nabla |N_1|^2,\\
    u\cdot \nabla N_4&=-(M\nabla^2Lu)\cdot N_1+(v\cdot \nabla L)[((u\cdot \nabla) v)\cdot N_1]-(M\nabla L)\cdot ((u\cdot \nabla)N_1),\\
    u\cdot \nabla |N_1|^2&=2N_1\cdot ((u\cdot \nabla)N_1),\\
    M(u\cdot \nabla )N_1&\label{nablaN1}=\frac{M\nabla^2S u}{S^{\alpha_1}}-\frac{v\cdot \nabla S}{S^{\alpha_1}}(u\cdot \nabla)v-\alpha_1\frac{u\cdot M\nabla S}{S}N_1.
\end{align}

So, we have that
\begin{equation}\label{D6}
    \E\left[D_6\right]\lesssim \Delta^2 g(\eta)\eta^{-\nu}.
\end{equation}

Therefore, \eqref{I1}, \eqref{D4} and \eqref{D6} imply that there exist $\epsilon_1>0$ and $\epsilon_2\geq 0$ such that
\begin{equation}\label{stima2Finale}
    \E\left[\int_0^1(h_t-\overline{h}_t)^2dt\right]\lesssim \eta^{\epsilon_1}g(\eta)^{\epsilon_2}+\Delta g(\eta)^3+\Delta g(\eta)\eta^{-\nu},
\end{equation}
and the RHS vanishes as $\eta \to 0$ because of $\nu<1$.

Now, we can introduce 
\begin{equation}
    \hat{x}_t=x_0^\eta-\int_0^t\left(\nabla_ML(\ox_{\lfloor\frac{s}{\Delta}\rfloor\Delta})+(N_1)(\ox_{\lfloor\frac{s}{\Delta}\rfloor\Delta})\tih_s^2\right)ds.
\end{equation}
Notice that $|\ox_t-\ox_s|\lesssim g(\eta)|t-s|.$ Then,
\begin{equation}
\begin{aligned}
    |\hat{x}_t-\ox_t|&\lesssim \int_0^t\left|\int^s_{\lfloor\frac{s}{\Delta}\rfloor\Delta} \left[(-\nabla_ML_r-(N_1)_rh^2_r)\cdot \nabla\right](M\nabla L)_rdr\right|ds+\int_0^t|\tih_s^2-h_s^2|ds\\
    &+ \int_0^tg(\eta)\left|\int^s_{\lfloor\frac{s}{\Delta}\rfloor\Delta}\left[(-\nabla_ML_r-(N_1)_rh^2_r)\cdot \nabla\right](N_1)_rdr\right|ds\\
    &\lesssim \int_0^t(\tih_s-h_s)^2ds+\int_0^tg(\eta)|h_s-\tih_s|ds\\
    &+\int_0^t\Delta g(\eta)^2 \eta^{-\max(\nu,\sigma)}\left(\sup_{r\in [0,t]}s_r^{\max(\nu,\sigma)}\right)dr,
\end{aligned}
\end{equation}
where we have used \eqref{nablaN1} and that for all $u\in v^\perp$
\[\begin{aligned}(u\cdot \nabla)(M\nabla L)&= M\nabla^2Lu-(v\cdot \nabla L)(u\cdot\nabla)v-v[(u\cdot\nabla v)\cdot M\nabla L],\\
(u\cdot \nabla )N_1&=\frac{M\nabla^2Su}{S^{\alpha_1}}-\frac{v\cdot \nabla S}{S^{\alpha_1}}(u\cdot \nabla)v-\alpha_1\frac{u\cdot M\nabla S}{S}N_1-[(u\cdot \nabla )v\cdot N_1]v.
\end{aligned}\]
Since $\nu,\sigma<1$, we have that
\begin{equation}\label{stima3}
    \begin{aligned}
        \mathbb{P}\left(\sup_{t\in[0,1]}|\ox_t-\hat{x}_t|>\delta\right)&\lesssim \delta^{-1}\mathbb{E}\left[\int_0^1|\tih_s-h_s|^2ds\right]+\mathbb{E}\left[g(\eta)^2\int_0^1|\tih_s-h_s|^2ds\right]\delta^{-2}\\
        &\lesssim \delta^{-2}g(\eta)^3\Delta^{-1}\eta\lesssim g(\eta)^3(-\log \eta)^{-b},
    \end{aligned}
\end{equation}
where the second inequality follows from \eqref{stima1} and \eqref{stima2Finale}. Now, since $b>3p$, the claim will follow from showing that
\begin{equation}
    \lim_{\eta\to 0}\mathbb{P}\left(\sup_{t\in[0,1]}|x_t-\hat{x}_t|>\delta\right)=0.
\end{equation}
So, 
\begin{equation}\label{stima30}
    \begin{aligned}
        |\hat{x}_t-x_t|^2&=2 \int_0^t\left[\nabla_ML(x_s)-\nabla_ML(\ox_{\lfloor\frac{s}{\Delta}\rfloor\Delta})-N_1(\ox_{\lfloor\frac{s}{\Delta}\rfloor\Delta})\tih_s^2+N_1(x_s)\sigma^2(x_s)\right]\cdot(\hat{x}_s-x_s)ds\\
        &=2\int_0^t\left[\left(b(\ox_{\lfloor\frac{s}{\Delta}\rfloor\Delta})-b(x_s)\right)+N_1(\ox_{\lfloor\frac{s}{\Delta}\rfloor\Delta})(\sigma^{2}(\ox_{\lfloor\frac{s}{\Delta}\rfloor\Delta})-\tih_s^2)\right]\cdot (\hat{x}_s-x_s)ds=:I_1+I_2.
    \end{aligned}
\end{equation}
Let us start with $I_1$, \eqref{bIncrement} implies that
\begin{equation}\label{stima31}
    \begin{aligned}
        |I_1|&\le \left|\int_0^t\left(b(\ox_{\lfloor\frac{s}{\Delta}\rfloor\Delta})-b(x_s)\right)\cdot \left[(\hat{x}_s-\ox_s)+(\ox_s-\ox_{\lfloor\frac{s}{\Delta}\rfloor\Delta})+(\ox_{\lfloor\frac{s}{\Delta}\rfloor\Delta}-x_s)\right]ds\right|\\
        &\lesssim \Delta g(\eta)+\int_0^t|\hat{x}_s-\ox_s|+|\ox_{\lfloor\frac{s}{\Delta}\rfloor\Delta}-x_s|^2ds\\
        &\lesssim\Delta g(\eta)+\sup_{s\in[0,1]}|\hat{x}_s-\ox_s|+\int_{0}^t|\hat{x}_s-x_s|^2ds+\sup_{s\in[0,1]}|\hat{x}_s-\ox_s|^2.
    \end{aligned}
\end{equation}
Regarding $I_2$, we have that
\begin{equation}\label{stima32}
\begin{aligned}
    |I_2|&\le \left|\sum_{k=0}^{\lfloor1/\eta\rfloor}
    N_1(\ox_k)\cdot (\hat{x}_k-x_k)\int_{t_k\wedge t}^{t\kk\wedge t}\sigma^2(\ox_k)-\tih^2_sds\right|\\
    &+\left|\int_0^t N_1(\ox_{\lfloor\frac{s}{\Delta}\rfloor\Delta})\cdot\left[\right(\hat{x}_s-\hat{x}_{\lfloor\frac{s}{\Delta}\rfloor\Delta})+(x_{\lfloor\frac{s}{\Delta}\rfloor\Delta}-x_s)]\left(\sigma^2(\ox_{\lfloor\frac{s}{\Delta}\rfloor\Delta})-\tih^2_s\right)ds \right|\\
    &\lesssim \left[2\sup_{s\in[0,1]}|\hat{x}_s-\ox_s|+\Delta g(\eta)\right]\left(1+\int_0^t\tih_s^2ds\right)\\
    &+\sup_{k:\, t_k<t}|\hat{x}_k-x_k|\sum_{k=0}^{\lfloor1/\eta\rfloor}\left|\int_{t_k\wedge t}^{t\kk\wedge t}\sigma^2(\ox_k)-\tih^2_sds\right|\\
    &\lesssim c\sup_{k:\, t_k<t}|\hx_k-x_k|^2+c^{-1}\left(\sum_{k=0}^{N-1}\left|\int_{t_k\wedge t}^{t\kk\wedge t}\sigma^2(\ox_k)-\tih^2_sds\right|+\sup_{r\in[0,1]}\left|\int_{t_{\lfloor\frac{r}{\Delta}\rfloor}}^r \tih_s^2-\sigma^2(\ox_{\lfloor\frac{r}{\Delta}\rfloor})ds\right|\right)^2\\
    &+\left[2\sup_{s\in[0,1]}|\hat{x}_s-\ox_s|+\Delta g(\eta)\right]\left(1+\int_0^1\tih_s^2ds\right),
\end{aligned}
\end{equation}
where the last inequality is due to Young's one.
Then, \eqref{stima30}, \eqref{stima31} and \eqref{stima32} imply that
\begin{equation}
\begin{aligned}
    \sup_{t\in[0,\overline{t}]}|\hx_t-x_t|^2&\lesssim \Delta g(\eta)+\sup_{s\in[0,1]}|\hat{x}_s-\ox_s|+\int_{0}^{\overline{t}}\sup_{s\in [0,t]}|\hat{x}_s-x_s|^2dt+\sup_{s\in[0,1]}|\hat{x}_s-\ox_s|^2\\
    &+c^{-1}\left(\sum_{k=0}^{N-1}\left|\int_{t_k\wedge t}^{t\kk\wedge t}\sigma^2(\ox_k)-\tih^2_sds\right|+\sup_{r\in[0,1]}\left|\int_{t_{\lfloor\frac{r}{\Delta}\rfloor}}^r \tih_s^2-\sigma^2(\ox_{\lfloor\frac{r}{\Delta}\rfloor})ds\right|\right)^2\\
    &+\left[2\sup_{s\in[0,1]}|\hat{x}_s-\ox_s|+\Delta g(\eta)\right]\left(g(\eta)+\int_0^1(\tih_s-h_s)^2ds\right)+c\sup_{k:\, t_k<\overline{t}}|\hx_k-x_k|^2.
\end{aligned}
\end{equation}
By taking $c$ sufficiently small, we can absorb the final term on the RHS into the LHS. Then, by the Gronwall lemma, \eqref{stima1}, \eqref{stima2Finale} and \eqref{stima3}; the desired result follows provided we can show that the following terms vanish as $\eta \to 0$:
\begin{equation}\label{I2}
\begin{aligned}
     \mathbb{P}\left(\sum_{k=0}^{N-1}\left|\int_{t_k}^{t_{k+1}}\tih_s^2-\sigma^2_kdr\right|>\delta\right),\quad \mathbb{P}\left(\sup_{r\in[0,1]}\left|\int_{t_{\lfloor\frac{r}{\Delta}\rfloor}}^r \tih_s^2-\sigma^2_{\lfloor\frac{r}{\Delta}\rfloor}ds\right|>\delta\right).
\end{aligned}
\end{equation}
Given $k\in \{0,\dots, N-1\}$, let $y^k_t:=\tih_{t_k+\eta t}$ for $t\in [0, \eta^{-1}(t_{k+1}-t_k))$. Then, $y^k_t$ solves
\[y^k_t=\tih_{t_k}+\int_0^t \eta d(\ox_k,y^k_r,y^k_rh_{\eta r+t_k}, y^k_r h_{\eta r+t_k}^2)-2s_ky^k_rdr+\int_0^t2s_k^{\frac12}\sigma_kdB_t.\]
Since
\begin{equation}
    \int_{t_k}^r\tih_s^2-\sigma_k^2ds=\eta \int_0^{(r-t_k)\eta^{-1}} (y^k_v)^2-\sigma_k^2dv,
\end{equation}
we look for an estimate on $\int_0^v (y^k_r)^2-\sigma_kdr$. By It\^o's formula, we have that
\begin{equation}\label{stima4}
    \begin{aligned}
       \E\Biggr[\sup_{v\in[0,\eta^{-1}(t_{k+1}-t_k)]} \Bigg|\int_0^v(y^k_r)^2&-\sigma_k^2dr\Bigg|\Biggr]\lesssim\E\left[\int_{0}^{\eta^{-1}(t_{k+1}-t_k)}\frac{\eta}{2s_k} |y^k_rd(\ox_k,y^k_r,y^k_rh_{\eta r+t_k}, y^k_r h_{\eta r+t_k}^2)|dr\right]\\
       &+\E\left[\sup_{v\in[0,\eta^{-1}(t_{k+1}-t_k)]} \left|\int_0^vy^k_r\sigma_kdB_r\right|\right]+\E\left[\frac{\tih_{t_k}^2}{4s_k}\right]\\
       &\lesssim1+ \E\left[\left(\int_0^{\eta^{-1}\Delta}(y_r^k)^2dr\right)^{1/2}\right]+\E\left[\int_{0}^{\eta^{-1}\Delta}|y^k_r|+|y^k_r|^2dr\right]\eta^e\\
       &\lesssim1+(\eta^{-1}\Delta)^{1/2}\E\left[\sup_{r\in[0,\eta^{-1}\Delta]}|y^k_r|\right]+\eta^{e}(\eta^{-1}\Delta)\sup_{r\in[0,\eta^{-1}\Delta]}\E\left[|y^k_r|^2\right],
    \end{aligned}
\end{equation}
where $e>0$ comes from the constraints on $\gamma, \alpha_1$ and $\alpha_2.$

Therefore, we need to estimate $A_1=\E\left[\sup_{r\in[0,\eta^{-1}\Delta]}|y^k_r|\right]$ and $A_2=\sup_{r\in[0,\eta^{-1}\Delta]}\E\left[|y^k_r|^2\right]$.
 By standard computations, it follows that $A_2\lesssim 1$. So, let us focus on $A_1$. Consider \[m_t^k:=y^k_0-\int_0^t2s_km^k_rdr+\int_0^t 2s_k^{1/2}\sigma_kdB_t, \,n_t^k:=m_{ts_k^{-1}\sigma_k^{-2}}^k,\, (a_j)_{j\in \N}=\begin{cases}
    1/2,\quad j=0,\\
    n^{4}, \quad j\in\N\setminus\{0\}.
\end{cases}\] Then,
\begin{equation}\label{A1}
    \begin{aligned}
        \E\left[\sup_{[0,\eta^{-1}\Delta]}|y_t^k|\right]\le \E\left[\sup_{[0,\eta^{-1}\Delta]}|m_t^k|\right] +\E\left[\sup_{[0,\eta^{-1}\Delta]}|y_t^k-m_t^k|\right]=:A^1_1+A^2_1.
    \end{aligned}
\end{equation}
Now, 
\begin{equation}\label{A11}
    \begin{aligned}
        A^1_1\le\E\left[\sup_{[0,\eta^{-1}\Delta s_k]}|n_t^k|\right]&\le \sum_{j=0}^{\infty}\E\left[\sup_{[0,\eta^{-1}\Delta a_{j+1}]}|n_t^k|\mathbf{1}_{s_k\in(a_j,a_{j+1}]}\right]\\&\le \sum_{j=0}^\infty\E\left[\sup_{[0,\eta^{-1}\Delta a_{j+1}]}|n_t^k|^2\right]^{1/2}\frac{E[s_k]^{1/2}}{a_{j}^{1/2}}\\
        &\lesssim \sum_{j=0}^{\infty}\log^{1/2}\left(1+\eta^{-1}\Delta a_{j+1}\right)a_{j}^{-1/2}\lesssim \log(\eta^{-1}\Delta),
    \end{aligned}
\end{equation}
where the third inequality is due to standard estimates on OU (see cf. \cite[Theorem 2.2]{jia2020moderate}, \cite[Lemma 3.1]{luongo2026averaging}) and to \eqref{UpperBound}.

Instead, $v_t=y_t^k-m^k_t$ is given by 
\[\begin{aligned}
|v_t|&=\left|\int_0^t\exp(-2s_k(t-r))\eta d(\ox_k,y^k_r,y^k_rh_{\eta r+t_k},y^k_rh^2_{\eta r+t_k})dr\right|\\
&\le \int_0^t\exp(-2s_k(t-r))\eta^e[s_k^{m}+s_k^m|y^k_r|]dr\le \left(1+\sup_{r\in[0,\eta^{-1}\Delta]}|y^k_r|\right)\eta^{e}s_k^{m-1},
\end{aligned}\]
where $m\le 1.$ Then, the last inequality, \eqref{A1} and \eqref{A11} imply that
$A^1\lesssim \log(\eta^{-1}\Delta).$
Therefore, the estimates on $A_1$ and $A_2$  combined with $\eqref{stima4}$ imply that
\begin{equation}
     \E\left[\sup_{v\in[0,\eta^{-1}(t_{k+1}-t_k)]} \left|\int_0^v(y^k_r)^2-\sigma_k^2dr\right|\right]\lesssim(\eta^{-1}\Delta)^{1/2}\log(\eta^{-1}\Delta).
\end{equation}
Finally, we can conclude the proof:
\begin{equation}
    \begin{aligned}
    \mathbb{P}\left(\sup_{r\in[0,1]}\left|\int_{t_{\lfloor\frac{r}{\Delta}\rfloor}}^r \tih_s^2-\sigma^2_{\lfloor\frac{r}{\Delta}\rfloor}ds\right|>\frac\delta{2C}\right)&\lesssim\sum_{k=0}^{N-1}\E\left[\sup_{r\in[t_k,t_{k+1}]}\left|\int_{t_k}^r \tih_s^2-\sigma^2_{k}ds\right|\right]\\
    &\lesssim\sum_{k=0}^{N-1}\eta \E\left[\sup_{v\in [0,\eta^{-1}\Delta]}\left|\int_0^v(y^k_u)^2-\sigma_k^2du\right|\right]\\&\lesssim(\eta\Delta^{-1})^{1/2}\log(\eta^{-1}\Delta)\lesssim(-\log\eta)^{-b/2}\log(-\log\eta).
    \end{aligned}
\end{equation}
Then, the claim follows by similar computations applied to
\[\mathbb{P}\left(\sum_{k=0}^{N-1}\left|\int_{t_k}^{t_{k+1}}\tih_s^2-\sigma^2_kdr\right|>\frac\delta{2C}\right).\]
\end{proof}

\section{A Deterministic Averaging Principle}\label{sec:approx}
In the preceding sections, we have obtained the central flow by modifying gradient-flow dynamics. More precisely, we have introduced a noise term into the unstable part of the evolution to capture oscillatory behavior in gradient descent. Then, the central flow has appeared through a stochastic averaging principle.

Instead, here, the goal is to show that there is a family of loss functions for which gradient descent evolves stably in a way that remains close to the central-flow dynamics. As a consequence, the stable GD trajectory will also stay close to the stable evolution of the associated two-scale system.  

Concretely, we focus on structured loss functions whose unstable direction remains fixed over the course of training. This hypothesis considerably streamlines the analysis, since it avoids having to track changing spectral directions. Losses of this type have been studied widely in prior work; see \cite{berthier2026multiple}, \cite{liu2026minimalist}.

We begin by presenting the loss functions under consideration. 

\begin{lemma}\label{lem:Losses}
    Let $l,s, c\in C^\infty(\R^m,\R)$ and, for $x=(y,w)\in \R^{m+1}$, consider the loss function
    \begin{equation}\label{eq:lossEx}
        L(x)=l(y)+\frac{s(y)}{2}w^2+\frac{c(y)}{6}w^3.
    \end{equation}
If $x\in e_{m+1}^{\perp}= \{v\in \R^{m+1}: v=(y,0)\}$ and $\nabla^2 l(y)< s(y) I_m,$ then
    \[v(x)=e_{m+1},\quad S(x)=s(y), \quad \nabla S(x)=(\nabla s(y),c(y)),\]
    and 
    \[
        \nabla^2S(x)= \left[\begin{array}{ c | c }
    \nabla^2s(y) & \nabla c(y)^T \\
    \hline
    \nabla c(y) & 2\nabla s(y)\left(s(y)I_m-\nabla^2l(y)\right)^{-1}\nabla s(y)
  \end{array}\right]
    .\]
\end{lemma}
\begin{proof}
     Note that $v(x)$, $S(x)$, and $\nabla S(x)$ follow directly from 
     \begin{equation}\label{eq:nablaS}
     \nabla S(x)=\nabla^3 L(x)\bigl(v(x),v(x)\bigr)\end{equation} and
\[
\nabla^2L(x)= \left[\begin{array}{ c | c }
\nabla^2l(y)+\frac{1}{2}\nabla^2s(y)\,w^2+\frac{1}{6}\nabla^2c(y)\,w^3 & g(x)^T \\
\hline
g(x) & s(y)+c(y)w
\end{array}\right],
\]
where $g(x)=\nabla s(y)\,w+\frac{1}{2}\nabla c(y)\,w^2.$ It remains to present the computation of $\nabla^2 S(x)$.

It follows from trivial computations that $\nabla_y(\nabla S)(y,0)=\left[\begin{array}{c|c}
     \nabla^2 s(y)  & \nabla c(y)^T
\end{array}\right]$. Instead, by differentiating \eqref{eq:nablaS} and by using that $v(x)=e_{m+1}$, we have that 
\[\partial_w \nabla S(x)=(\nabla \partial_w^3L)(x)+2(\nabla^2(\partial_wL)\partial_wv)(x). \]
Therefore, the claim will easily follows as soon as we compute $\partial_wv$. Since $\nabla^2L(x)v(x)=S(x)v(x)$, we have that
\[\begin{aligned}
    \left(S(x)I-\nabla^2L(x)\right)\partial_wv(x)&=(\partial_w\nabla^2L(x)-\partial_wS(x)I)v(x)\\
    &=(\partial_w\nabla^2L(x)-c(y)I)e_{m+1}=(\nabla s(y),0)^T.
\end{aligned}\]
So, we have that $(\partial_wv)(y,0)=\left(\left(s(y)I-\nabla^2l(y)\right)^{-1}\nabla s(y),0\right).$
\end{proof}

Before presenting the main result, we require a lemma that bounds the difference between the drift term of GD and that of the central flow. This is the key step to average out GD oscillations due to the unstable component.
 \begin{lemma}\label{lemma:GDEx}
    Given $L\in C^\infty(\R^{m+1},\R)$, defined by \eqref{eq:lossEx}, assume $\nabla^2l(y)<s(y)I_m$ and $s(y)\geq 1$ for all $y \in U$, with $U$ convex subset of $\R^m$. 
    Consider the GD evolution $(x_k)=(y_k,w_k)$ defined by
    \begin{equation}\label{eq:GdEvol}
        \begin{cases}
            y\kk-y_k=-\eta\left[\nabla l(y_k)+\nabla s(y_k)\left(r_k+\frac{\lambda_kw_k^3}{6}\right)\right]-\eta \frac{w_k^3}{6}\nabla c^\perp(y_k),\\
            w\kk-w_k=-\eta \left(s(y_k)w_k+c(y_k)r_k\right),\\
           \frac{w_0^2}{2}\frac{|\nabla s(y_0)|^2}{-\nabla s\cdot \nabla l(y_0)}\in (c_1,c_2), \, s(y_0)=2/\eta,\\
            
        \end{cases}
    \end{equation}
    where \[c_2,c_1 >0, \quad r_k=\frac{w_k^2}{2},\quad \lambda_k=\frac{\nabla s(y_k)\cdot \nabla c(y_k)}{|\nabla s(y_k)|^2}, \quad \nabla c^\perp(y_k)=\left(I_m-|\nabla s(y_k)|^{-2}\nabla s^{\otimes 2}(y_k)\right)\nabla c(y_k).\]
If $(y_k)_{k\le \lfloor1/\eta\rfloor}\subset U $ and there exist $C_1,C_2,C_3>0$ and \[\alpha_1\in (0,1),\, \beta _1<1+\alpha_1,\, \kappa<\min(3\alpha_1/2,3\alpha_1-\beta_1),\,\delta \in (0,\alpha_1),\, \alpha_2< \frac{1+\alpha_1}{2}, \] 
such that
\[\begin{aligned}
&(\nabla s)s^{-\alpha_1}(y)\in (C_2,C_3),\,  -\nabla l(y)\cdot \nabla s(y)\geq C_1|\nabla s(y)| \text{ for all }y \in U\\
&\nabla l\in C^1_b(U),\, \nabla (\nabla s\cdot \nabla l)s^{\delta-\alpha_1},\, s^{\delta-2\alpha_1}\nabla |\nabla s|^2,\, s^{-\beta_1}\nabla^2s\in C_b(U)\\
&\nabla c^\perp s^{-\kappa},\, c s^{-\alpha_2},\, s^{1-\alpha_2}(\nabla c\cdot \nabla s)|\nabla s|^{-2}\in C_b(U).
\end{aligned}\]
then the following inequalities hold for $\eta$ sufficiently small
\begin{equation}\label{eq:1} 
\max_{j=0,\dots, \lfloor 1/\eta \rfloor}\left|\eta\sum_{k=0}^jD_k\right|\le f(\eta),
\end{equation}
\begin{equation}\label{eq:2}
     \max_{k=0,\dots, \lfloor 1/\eta\rfloor}|D_k|\lesssim1,
\end{equation}
where $D_k=\nabla s(y_k)\left(\frac{\nabla l(y_k)\cdot \nabla s(y_k)}{|\nabla s(y_k)|^2}+r_k+\frac{\lambda_kw_k^3}{6}\right)+\frac{w_k^3}{6}\nabla c^\perp(y_k)$ and $\lim_{\eta \to 0}f(\eta)=0$
\end{lemma}

To prove \autoref{lemma:GDEx}, we must follow how the sharpness changes over a single step of the GD dynamics.
\begin{lemma}\label{lemma:sharpnessEvol}
    Let $k\in \N$ and $C>0$. Assume that \autoref{lemma:GDEx}'s hypothesis hold and that
    \[\frac{s(y_k)}{s(y_0)}\in (1/4,4),\quad |r_k|+\left|r_k+\frac{\lambda_kw_k^3}{6}\right|\le C(-\nabla l(y_k)\cdot \nabla s(y_k))|\nabla s(y_k)|^{-2}.\]
    Then, 
    \begin{align}
       s(y\kk)-s(y_k)&=-\eta\left[\nabla s(y_k)\cdot \nabla l(y_k)+|\nabla s(y_k)|^2\left(r_k+\frac{\lambda_kw_k^3}{6}\right)\right]+e_k,\\
       |e_k|+\eta |\nabla s(y\kk)-\nabla s(y_k)|&\lesssim \eta^{2-\alpha_1}+\eta^{2+3\alpha_1/2-\kappa-\beta_1}.
    \end{align}
\end{lemma}
\begin{proof}
    Let $z_t:=y_k+t(y\kk-y_k)$, then 

    \begin{equation}
    \begin{aligned}
        s(y\kk)-s(y_k)&=\int_0^1\nabla s(z_t)(y\kk-y_k)dt\\
        &=\nabla s(y_k)(y\kk-y_k)+\int_0^1(\nabla s(z_t)-\nabla s(y_k))(y\kk-y_k)dt\\
        &=-\eta\nabla s(y_k)\left[\nabla l(y_k)+\nabla s(y_k)\left(r_k+\frac{\lambda_kw_k^3}{6}\right)\right]
        +\int_0^1V(t)(y\kk-y_k)dt\\
        &=:-\eta\nabla s(y_k)\left[\nabla l(y_k)+\nabla s(y_k)\left(r_k+\frac{\lambda_kw_k^3}{6}\right)\right]+e_k,
    \end{aligned}
    \end{equation}
    where $V(t)=\nabla s(z_t)-\nabla s(y_k).$ Therefore, we need to estimate $e_k$ to conclude the proof. 
    
    Notice that $l\in C^1_b$ and the bound on $\left(r_k+\frac{\lambda_kw_k^3}{6}\right)$ imply that
    \begin{equation}\label{eq:e_k1}
        \begin{aligned}
            |e_k|&\lesssim \int_0^1|V(t)|\left[\eta+\eta|r_k|^{3/2}|\nabla c^\perp(y_k)|\right]dt\lesssim \int_0^1|V(t)|[\eta+\eta s(y_k)^{\kappa-3\alpha_1/2}]dt.
        \end{aligned}
    \end{equation}
Now, notice that   
    \[\begin{aligned}
    \partial_t(\nabla s(z_t))&=\nabla^2s(z_t)(y\kk-y_k)=-\eta \nabla^2s(z_t)\left[\nabla l(z_t)+\nabla s(z_t)\left(r_k+\frac{\lambda_kw_k^3}{6}\right)\right]\\
    &+\eta \nabla^2s (z_t)\left[\nabla l(z_t)-\nabla l(y_k)+\left(r_k+\frac{\lambda_kw_k^3}{6}\right)\left(\nabla s(z_t)-\nabla s(y_k)\right)-\nabla c^{\perp}(y_k)\frac{w_k^3}{6}\right].
    \end{aligned}\]
    Therefore, 
     \begin{equation}
         \begin{aligned}
             |V(t)|&\lesssim \int_0^t\eta|\nabla (\nabla s(z_r)\cdot \nabla l(z_r))-\nabla^2l(z_r)\nabla s(z_r)|+ \frac\eta2\left|\nabla |\nabla s|^2(z_r)\right|s(y_k)^{-\alpha_1 }dr\\
             &+\int_0^t\eta |\nabla^2s(z_r)||z_t-y_k|+\eta|\nabla^2s(z_r)|s^{-\alpha_1}(y_k)|V(r)|+\eta|\nabla^2s(z_r)|s^{\kappa-3\alpha_1/2}(y_k)dr\\
             &\lesssim\int_0^t\eta s^{\alpha_1}(z_r)+\eta s^{2\alpha_1-\delta}(z_r)s^{-\alpha_1}(y_k)dr\\
             &+\int_0^t\eta s^{\beta_1}(z_r)|y\kk-y_k|+\eta s^{\beta_1}(z_r)s^{-\alpha_1}(y_k)|V(r)|+\eta s^{\beta_1}(z_r)s^{\kappa-3\alpha_1/2}(y_k)dr.
         \end{aligned}
     \end{equation}
To apply standard Gronwall's lemma, we need the following standard estimates
\begin{align}\label{estOntheLine}
    &|y\kk-y_k|\lesssim \eta+ \eta s^{\kappa-3\alpha_1/2}(y_k)\lesssim \eta ,\\
    &s(z_t)/s(y_k)\le 1+\int_0^t \eta \left[s^\alpha_1(z_r)/s(y_k)\right] dr\implies s(z_t)\lesssim s(y_k),\\
    &s(z_t)/s(y_k)-1\gtrsim -\eta^{1-\alpha_1}\int_{0}^t\left(s(z_r)/s(y_k)\right)^{\alpha_1}dr\gtrsim -\eta^{1-\alpha_1}.
\end{align}
Therefore, we can conclude the proof by combining \eqref{eq:e_k1} and
\begin{equation}
\begin{aligned}
    |V(t)|\lesssim \int_0^t|V(r)| \eta^{1+\alpha_1-\beta_1}dr+\eta^{1-\alpha_1}+\eta^{1+3\alpha_1/2-\kappa-\beta_1}\implies |V(t)|\lesssim \eta^{1-\alpha_1}+\eta^{1+3\alpha_1/2-\kappa-\beta_1}.
\end{aligned}
\end{equation}

\end{proof}
We now turn to the proof of \autoref{lemma:GDEx}. The key step is to establish that the following observable remains bounded along the GD trajectory:
\[
E(y)=\frac{(s(y_k)-s(y_0))^2}{-\nabla l(y_k)\cdot\nabla s(y_k)}+ R(y)-\log R(y,w), \quad \text{where } R(y,w)\approx \frac{w_k^2|\nabla s(y_k)|^2}{-2\nabla l(y_k)\cdot \nabla s(y_k)}.
\]
Observe that an analogous statement fits well with the framework studied in \autoref{sec:TwoScaleSystem} and \autoref{sec:averaging}. In both settings, the sharpness fluctuates around $s(y_0)$, and $w_k^2$ captures the magnitude of $|\nabla s|^{-2}(-\nabla l\cdot \nabla s)$. Furthermore, as noted in \cite[Lemma 3]{damian2023self}, $E$ is a conserved quantity for the toy model \eqref{selfstab_eq}.
\begin{proof}[Proof of \autoref{lemma:GDEx}]
    Recall that 
    \[r_k=\frac{w_k^2}{2},\quad D_k=\nabla s(y_k)\left(\frac{\nabla l(y_k)\cdot \nabla s(y_k)}{|\nabla s(y_k)|^2}+r_k+\frac{\lambda_kw_k^3}{6}\right)+\frac{w_k^3}{6}\nabla c^\perp(y_k).\]
In particular, \autoref{lemma:sharpnessEvol} implies that
\begin{equation}
    D_k=\frac{w_k^3}{6}\nabla c^\perp(y_k)+\frac{\nabla s(y_k)e_k}{\eta |\nabla s(y_k)|^2}+\frac{\nabla s(y_k)(s(y_k)-s(y\kk))}{\eta |\nabla s(y_k)|^2}=:D^1_k+D^2_k+D^3_k.
\end{equation}

\textit{Step 1: Dealing with $D^1$ and $D^2$.}

First, let us focus on the first term $D^1_k$. Indeed, 

\begin{equation}\label{eq:D1kfirst}
  \frac{s(y_k)}{s(y_0)}\in \left(\frac14,4\right),\, |w_k|^2\lesssim s^{-\alpha_1}(y_k) \implies |D^1_k|\lesssim s^{\kappa-3\alpha_1/2}(y_k)\lesssim\eta^{3\alpha_1/2-\kappa}\lesssim1.
\end{equation}
In particular, we will also have 
\begin{equation}\label{eq:D1ksecond}
   \frac{s(y_k)}{s(y_0)}\in \left(\frac14,4\right),\, |w_k|^2\lesssim s^{-\alpha_1}(y_k)\text{ for all }k\le \left\lfloor\frac1\eta\right\rfloor\implies\eta \sum_{k=0}^{\lfloor1/\eta\rfloor}|D_k^1|\lesssim \eta^{3\alpha_1/2-\kappa}. 
\end{equation}
Therefore $D^1$ satisfies \eqref{eq:1} and \eqref{eq:2} as long as we can control sharpness and unstable component evolution, namely as long as 
\begin{equation}\label{constraint1proof}\frac{s(y_k)}{s(y_0)}\in \left(\frac14,4\right),\, |w_k|^2\lesssim s^{-\alpha_1}(y_k)\text{ for all }k\le \left\lfloor\frac1\eta\right\rfloor.\end{equation}
Instead, we want to estimate $D^2$ thanks to \autoref{lemma:sharpnessEvol}. In particular, if 
\begin{equation}\label{constraint2proof}
    \left|r_k+\frac{\lambda_kw_k^3}{6}\right|\lesssim s^{-\alpha_1}(y_k) \text{ for all }k\le \left\lfloor\frac1\eta\right\rfloor
\end{equation}
and \eqref{constraint1proof} hold, then we have that
\begin{align}
    &|D^2_k|\lesssim \eta (1+ s(y_0)^{\beta_1+\kappa-5\alpha_1/2})\lesssim \eta +\eta^{3\alpha_1/2-\kappa},\quad \eta\sum_{k=0}^{\lfloor1/\eta\rfloor}|D_k^2|\lesssim \eta^{3\alpha_1/2-\kappa}+\eta.
\end{align}
Thus, to finish the proof, it remains to bound $D^3_k$ and to establish \eqref{constraint1proof} and \eqref{constraint2proof}. We will achieve this using an inductive approach. 

\textit{Step 2: $D^3$ estimates through the induction}

In the following, for the sake of readability, we will denote $f(y_k,w_k)$ by $f_k$ for any function depending only on $w_k$ and/or $y_k$. Let us introduce the crucial quantities that we need to track, clearly they will be strongly related to $D^3$, \eqref{constraint1proof} and \eqref{constraint2proof}. In particular, consider
\begin{equation}\label{def:pRd}
\begin{aligned}
    p_k&:=\frac{s_k-s_0}{\sqrt{-\nabla l_k\cdot \nabla s_k}},\quad d_k:= \frac{\eta c_k w_k}{2},\quad
    R_k:=\frac{r_k|\nabla s_k|^2}{(-\nabla l_k\cdot \nabla s_k)}\left(1+d_k\right).
\end{aligned}
\end{equation}
We want to show that there exist $\overline{C}>0$ such that for all $k\le \lfloor1/\eta\rfloor$,
\begin{equation}\label{Induction}
    |d_k|\le \frac12,\quad \frac{s_k}{s_0}\in \left(\frac14,4\right),\quad E_k:=p_k^2+R_k-\log R_k\le \overline{C}\left(1-\frac{1}{\log(4+k)}\right).
\end{equation}
Before establishing this claim, let us first explain why it will suffice to finish the argument. Indeed, 
\begin{align}
    &E_k\le \overline{C},\, |d_k|\le \frac12\implies r_k\lesssim \frac{-\nabla l_k\cdot \nabla s_k}{|\nabla s_k|^2}\lesssim s^{-\alpha_1}_k,\\
    & \left|r_k+\frac{\lambda_kw_k^3}6\right|\le |r_k|(1+|\lambda_k||w_k|)\lesssim s_k^{-\alpha_1}(1+s^{\alpha_2-1-\alpha_1/2}_k)\lesssim s_k^{-\alpha_1},
\end{align}
so \eqref{constraint1proof} and \eqref{constraint2proof} hold. Let us shift to $D_k^3$. Since $s_k-s\kk=-\int_0^1 \nabla s((1-\lambda)y_k+\lambda y\kk)(y\kk-y_k)d\lambda$, it easily follows that $\sup_k|D^3_k|\lesssim1$. Therefore, we need to show that $D^3$ satisfies \eqref{eq:1}. Indeed,
\begin{equation}\label{est10}
    \begin{aligned}
        \left|\sum_{k=0}^j\frac{\nabla s_k(s_k-s\kk)}{|\nabla s_k|^2}\right|&=\left|\sum_{k=0}^j\frac{\nabla s_k((s_k-s_0)-(s\kk-s_0))}{|\nabla s_k|^2}\right|\\
        &\le\left|\frac{\nabla s_j(s_0-s_{j+1})}{|\nabla s_j|^2}\right|+\left|\sum_{k=0}^{j-1}\left(\frac{\nabla s\kk}{|\nabla s\kk|^2}-\frac{\nabla s_k}{|\nabla s_k|^2}\right)(s\kk-s_0)\right|\\
        &\lesssim s_j^{-\alpha_1}|p_{j+1}|\sqrt{-\nabla l_{j+1}\cdot \nabla s_{j+1}}\\
        &+\sum_{k=0}^{j-1}\left|\frac{\nabla s\kk}{|\nabla s\kk|^2}-\frac{\nabla s_k}{|\nabla s_k|^2}\right||p\kk|\sqrt{-\nabla l\kk\cdot \nabla s\kk}.
    \end{aligned}
\end{equation}
Now, \autoref{lemma:sharpnessEvol} implies that
\begin{equation}\label{est11}
\begin{aligned}
    \Big|\frac{\nabla s\kk}{|\nabla s\kk|^2}&-\frac{\nabla s_k}{|\nabla s_k|^2}\Big|\le\left|\frac{\nabla s\kk-\nabla s_k}{|\nabla s\kk|^2}\right|+\left|\nabla s_k\right|\left||\nabla s\kk|^{-2}-|\nabla s_k|^{-2}\right|\\
    &\lesssim \eta^{1+\alpha_1}+\eta^{1+7\alpha_1/2-\kappa-\beta_1}+\frac{\eta}{|\nabla s\kk|^2|\nabla s_k|} \int_0^1|\nabla|\nabla s|^{2}((1-\lambda) y_k+\lambda y\kk)|d\lambda\\
    &\lesssim \eta^{1+7\alpha_1/2-\kappa-\beta_1}+\eta^{1+3\alpha_1}\int_0^1\left|\nabla |\nabla s|^2((1-\lambda) y_k+\lambda y\kk)\right|d\lambda+\eta^{1+\alpha_1}\\
    &\lesssim \eta^{1+7\alpha_1/2-\kappa-\beta_1}+\eta^{1+\alpha_1},
    \end{aligned}
\end{equation}
where we have estimated $|\nabla s\kk|^{-1}$ and $|\nabla s_k|^{-1}$ by $s_k^{-\alpha_1}$ thanks to the fact that $E_k\le \overline{C}$ implies that $R_k>\overline{c}>0$; instead, the last inequality is essentially due to \eqref{estOntheLine}. Therefore, \eqref{est10}, \eqref{est11} and $E_k\le \overline{C}$ imply that
\begin{equation}
    \begin{aligned}
        \left|\sum_{k=0}^j\frac{\nabla s_k(s_k-s\kk)}{|\nabla s_k|^2}\right|&\lesssim s_j^{-\alpha_1/2}+\sum_{k=0}^{j-1}\left(\eta^{1+7\alpha_1/2-\kappa-\beta_1}+\eta^{1+\alpha_1}\right)s_{j}^{\alpha_1/2}\\
        &\lesssim\eta^{\alpha_1/2}+\eta^{3\alpha_1-\kappa-\beta_1},
    \end{aligned}
\end{equation}
namely $D^3$ satisfies \eqref{eq:1}.

\textit{Step 3: Proving the induction}

The assumption on $w_0$'s magnitude implies that the first step of the induction holds. 

Given $k< \lfloor1/\eta\rfloor$, suppose that \eqref{Induction} is valid for every $j\le k$. Our goal is to prove that \eqref{Induction} also holds at the $(k+1)$-st step. First, we focus on $E\kk$. By triangle inequality, it is enough to show that
\begin{equation}
    E\kk-E_k\le \overline{C}\left(\frac{1}{\log(4+k)}-\frac{1}{\log(5+k)}\right).
\end{equation}
Since we are considering $k+1\le \lfloor1/\eta\rfloor$, the previous estimate will be satisfied as long as we show that 
\begin{equation}\label{Goal}|E\kk-E_k|\lesssim\eta^{1+\mu}
\end{equation}
for some $\mu>0$.

If $R\kk>0$, then
\begin{equation}\label{eq:Eincrement}
\begin{aligned}
    E\kk-E_k&=p\kk^2-p_k^2+R\kk-R_k+\log(R_k/R\kk)\\
    &=2p_k\Delta_kp+(\Delta_kp)^2+\Delta_kR-\frac{\Delta_kR}{R_k}+\frac{(\Delta_kR)^2}{2R_t^2},
\end{aligned}
\end{equation}
where $R_t\in [R_k,R\kk]\cup [R\kk,R_k]$. Therefore, we need to deal with $\Delta_kp=p\kk-p_k,$ and $ \Delta_kR=R\kk-R_k.$ First of all, notice that  
\begin{align}\label{stime}
& |d_k|\lesssim \eta^{1+\alpha_1/2-\alpha_2}, \\
    &|a_1|:=|\eta s_k-2|=|\eta(s_k-s_0)|=|\eta p_k\sqrt{-\nabla l_k \cdot \nabla s_k}|\lesssim \eta^{1-\alpha_1/2}\\
    &\begin{aligned}|a_2|:=\eta |w_k||c\kk-c_k|&\lesssim\eta^{2+\alpha_1/2}\int_0^1|\nabla c((1-\lambda)y_k+\lambda y\kk)|d\lambda\\&\lesssim\eta^{2+\alpha_1/2}(s_k^{\kappa}+s_k^{\alpha_1+\alpha_2-1})\lesssim\eta ^{2-\alpha_1}+\eta^{3-\alpha_2-\alpha_1/2}
    \end{aligned}\\
    & \begin{aligned}|a_3|&:=\left|\frac{|\nabla s_k|^2}{\nabla l_k\cdot \nabla s_k}-\frac{|\nabla s\kk|^2}{\nabla s\kk\cdot \nabla l\kk}\right|\\&\lesssim \eta \int_0^1\frac{|\nabla |\nabla s|^2||\nabla l \cdot \nabla s|+|\nabla s|^2|\nabla (\nabla l\cdot \nabla s)|}{s^{2\alpha_1}}((1-\lambda)y_k+\lambda y\kk)d\lambda\\
    &\lesssim\eta \int_0^1 s^{\alpha_1-\delta}((1-\lambda)y_k+\lambda y\kk)d\lambda\lesssim\eta ^{1-\alpha_1+\delta},
    \end{aligned}
\end{align}
where we have used the control on $E_k$, \eqref{estOntheLine} and the various assumptions on $\nabla c$ and $-\nabla l\cdot \nabla s.$
Therefore, 
\begin{equation}\label{eq:RIncrement}
    \begin{aligned}
        R\kk&=\frac{r\kk|\nabla s\kk|^2}{-\nabla l\kk\cdot \nabla s\kk}\left(1-d_k(a_1+1+d_k)+\frac{a_2(a_1+1+d_k)}{2}\right)\\
        &=\frac{r_k(a_1+1+d_k)^2|\nabla s\kk|^2}{-\nabla l\kk\cdot \nabla s\kk}\left(1-d_k(a_1+1+d_k)+\frac{a_2(a_1+1+d_k)}{2}\right)\\
        &=\frac{r_k\left[(a_1+1)^2+d_k^2+2d_k(a_1+1)\right]|\nabla s\kk|^2}{-\nabla l\kk\cdot \nabla s\kk}\left(1+d_k-d_k(a_1+2+d_k)\right)\\
        &+\frac{r_k|\nabla s\kk|^2(a_1+1+d_k)^3}{-\nabla l\kk\cdot\nabla s\kk}\frac{a_2}{2},
    \end{aligned}
\end{equation}
where we have used that
\begin{align}\label{eq:dIncrement}
    &\begin{aligned}
        d\kk&=-\frac{\eta c\kk w_k(a_1+1+d_k)}{2}\\
        &=-d_k(a_1+1+d_k)+\frac {a_2(a_1+1+d_k)}{2},
    \end{aligned}\\
    &\begin{aligned}
        r\kk&=r_k(a_1+1+d_k)^2.
    \end{aligned}
\end{align}
So,
\begin{equation*}
    \begin{aligned}
        R\kk-R_k(a_1+1)^2&=\frac{r_k\left(d_k^2+2d_k(a_1+1)\right)|\nabla s\kk|^2}{-\nabla l\kk\cdot\nabla s\kk}\left(1+d_k-d_k(a_1+2+d_k)\right)\\        
        &+\frac{r_k|\nabla s\kk|^2(a_1+1+d_k)^3}{-\nabla l\kk\cdot\nabla s\kk}\frac{a_2}{2}\\
        &+\frac{r_k(a_1+1)^2|\nabla s_{k+1}|^2}{-\nabla l\kk\cdot \nabla s\kk}(1+d_k-d_k(a_1+2+d_k))-\frac{r_k(a_1+1)^2|\nabla s_k|^2}{-\nabla l_k\cdot \nabla s_k}(1+d_k)\\
        &=\frac{r_k|\nabla s\kk|^2(a_1+1+d_k)^3}{-\nabla l\kk\cdot\nabla s\kk}\frac{a_2}{2}\\
        &+\frac{r_k|\nabla s_k|^2}{-\nabla l_k\cdot \nabla s_k}\left[(d_k^2+2d_k(a_1+1))(1-d_k(a_1+1+d_k))-(a_1+1)^2d_k(a_1+2+d_k) \right]\\
        &+r_k(a_1+1+d_k)^2(1-d_k(a_1+1+d_k))a_3\\
        &=:R^1+R^2+R^3.
    \end{aligned}
\end{equation*}
Since we have vanishing-in-$\eta$ control over $d_k,\,a_1,\, a_2,\,a_3$, then
\begin{align}\label{R13}
    &\begin{aligned}
        |R^1|\le |a_1+1+d_k|^3(|R_ka_2|+|r_ka_3a_2|)\lesssim \eta^{2-\alpha_1},
    \end{aligned}\quad 
    |R^3|\lesssim |r_k a_3|\lesssim\eta^{1+\delta}.
\end{align}
Regarding $R_2$, we have that
\begin{equation}\label{R2}
    \begin{aligned}
        |R_2|&\lesssim |d_k(2a_1+2-(a_1+1)^2(a_1+2))|+|d_k^2(1-3(a_1+1)^2)|+|d_k^3(a_1+1)|+d_k^4\\
        &\lesssim |d_ka_1|+|d_k|^2\lesssim \eta^{2-\alpha_2}+\eta^{2+\alpha_1-2\alpha_2}.
    \end{aligned}
\end{equation}
Therefore, we have that 
\begin{equation}\label{controlR}
    |\Delta_kR|=|R\kk-R_k(a_1+1)^2+R_ka_1(2+a_1)|\lesssim \eta ^{2-\alpha_1}+\eta^{1+\delta}+\eta^{2-\alpha_2}+\eta^{2+\alpha_1-2\alpha_2}+\eta^{1-\alpha_1/2}.
\end{equation}
Observe that this bound will not suffice to achieve \eqref{Goal}; we must find an extra cancellation capable of eliminating $R_ka_1(a_1+2)$. To that end, let us focus on $\Delta_kp.$

Indeed, \autoref{lemma:sharpnessEvol} implies that
\begin{equation}\label{eq:pIncrement}
\begin{aligned}
    p\kk&=\frac{s\kk-s_k}{\sqrt{-\nabla l\kk\cdot \nabla s\kk}}+p_k\sqrt{\frac{\nabla l_k\cdot \nabla s_k}{\nabla l\kk\cdot \nabla s\kk}}\\
    &=\frac{-\eta\left[\nabla s_k\cdot \nabla l_k+|\nabla s_k|^2\left(r_k+\frac{\lambda_kw_k^3}{6}\right)\right]+e_k}{\sqrt{-\nabla l\kk\cdot \nabla s\kk}}+p_k\sqrt{\frac{\nabla l_k\cdot \nabla s_k}{\nabla l\kk\cdot \nabla s\kk}}\\
    &=\sqrt{\frac{\nabla l_k\cdot \nabla s_k}{\nabla l\kk\cdot \nabla s\kk}}\left(p_k+\eta\sqrt{-\nabla l_k\cdot \nabla s_k}+ \frac{e_k-\eta|\nabla s_k|^2\left(r_k+\frac{\lambda_kw_k^3}{6}\right)}{\sqrt{-\nabla l_k\cdot \nabla s_k}}\right).
\end{aligned}
\end{equation}
Therefore,
\begin{equation}
    \begin{aligned}
        \Delta_kp&=\left(p_k+\eta\sqrt{-\nabla l_k\cdot \nabla s_k}+ \frac{e_k-\eta|\nabla s_k|^2\left(r_k+\frac{\lambda_kw_k^3}{6}\right)}{\sqrt{-\nabla l_k\cdot \nabla s_k}}\right)\left(\sqrt{\frac{\nabla l_k\cdot \nabla s_k}{\nabla l\kk\cdot \nabla s\kk}}-1\right)\\
        &+\eta \sqrt{-\nabla l_k\cdot \nabla s_k}+\frac{e_k-\eta|\nabla s_k|^2\left(r_k+\frac{\lambda_kw_k^3}{6}\right)}{\sqrt{-\nabla l_k\cdot \nabla s_k}}=:P^1a_4+P^2,
    \end{aligned}
\end{equation}
where, \eqref{estOntheLine} implies that 
\begin{equation}
    \begin{aligned}
        |a_4|&:=\left|\sqrt{\frac{\nabla l_k\cdot \nabla s_k}{\nabla l\kk\cdot \nabla s\kk}}-1\right|\lesssim \eta \sqrt{-\nabla l_k\cdot \nabla s_k}\int_0^1\frac{|\nabla (\nabla l\cdot \nabla s)|}{(-\nabla l\cdot \nabla s)^{3/2}}((1-\lambda)y_k+\lambda y\kk)d\lambda\\
        &\lesssim \eta^{1-\alpha_1/2}\int_0^1 s^{-\alpha_1/2-\delta}((1-\lambda)y_k+\lambda y\kk)d\lambda\le \eta^{1+\delta}.
    \end{aligned}
\end{equation}
So, \autoref{lemma:sharpnessEvol} implies that
\begin{align}\label{P12}
    &|P^2|\lesssim \eta^{1-\alpha_1/2}+\eta^{2-\alpha_1/2}+\eta^{2+2\alpha_1-\kappa -\beta}\lesssim \eta^{1-\alpha_1/2},\quad |P^1a_4|\lesssim(|p_k|+|P^2|)|a_4|\lesssim\eta^{1+\delta}.
\end{align}
Therefore, we can estimate $(\Delta_kp)^2$, appearing at \eqref{eq:Eincrement}, by $\eta^{1+\mu}$ for some $\mu>0.$

Now we take care of $2a_1R_k$ as follows. We can assume $p_k\neq 0$, otherwise $a_1=0$. Then,
\begin{equation}
    \begin{aligned}
        \Delta_kp+\frac{2R_k^2a_1-2R_ka_1}{2R_kp_k}-P^1a_4&=\eta \sqrt{-\nabla l_k\cdot \nabla s_k}+\frac{e_k-\eta|\nabla s_k|^2\left(r_k+\frac{\lambda_kw_k^3}{6}\right)}{\sqrt{-\nabla l_k\cdot \nabla s_k}}\\
        &-\eta\sqrt{-\nabla l_k\cdot \nabla s_k}+\frac{R_ka_1}{p_k}\\
        &=\frac{e_k-\eta|\nabla s_k|^2\left(r_k+\frac{\lambda_kw_k^3}{6}\right)}{\sqrt{-\nabla l_k\cdot \nabla s_k}}+\frac{\eta |\nabla s_k|^2r_k (1+d_k)}{\sqrt{-\nabla l_k\cdot \nabla  s_k}}\\
        &=\frac{6e_k-\eta |\nabla s_k|^2\lambda_kw_k^3}{6\sqrt{-\nabla l_k\cdot \nabla s_k}}+\frac{\eta r_k|\nabla s_k|^2d_k}{\sqrt{-\nabla l_k\cdot \nabla s_k}}=:P^3,
    \end{aligned}
\end{equation}
where 
\begin{equation}\label{P3}
    |P^3|\lesssim \eta^{2-\alpha_1/2}+\eta^{2-\alpha_1}+\eta^{2-\alpha_2}.
\end{equation}
So, we can go back to $E\kk-E_k.$ Indeed, \eqref{controlR} implies that $R\kk>0$. Therefore, there exists $\mu>0$ such that
\begin{equation}
    \begin{aligned}
        |E\kk-E_k|&\le|2p_kP^3|+|2p_ka_4P^1|+\left|2R_ka_1-2a_1+ \Delta_kR\left(\frac{R_k-1}{R_k}\right)\right|+\frac{(\Delta_kR)^2}{R_t^2}+(\Delta_kp)^2\\
        &\lesssim |P^3|+|a_4P^1|+|a_4P^1|^2+|P^2|^2+(\Delta_kR)^2\\
        &+\left|2a_1-2R_ka_1+2R_ka_1\left(\frac{R_k-1}{R_k}\right)\right|+\left|R\kk-R_k(a_1+1)^2+R_ka_1^2\right|\lesssim \eta^{1+\mu},
    \end{aligned}
\end{equation}
where we have used \eqref{R13}, \eqref{R2}, \eqref{P12}, \eqref{P3}.

At last, we conclude the proof of \eqref{Induction} by estimating $|d\kk|$ and $s\kk/s_0$. Indeed, \eqref{eq:dIncrement} and \eqref{stime} imply that
\begin{equation}
    |d\kk|\lesssim \eta^{1+\alpha_1/2-\alpha_2}+\eta^{2-\alpha_1}+\eta^{3-\alpha_2-\alpha_1/2},
\end{equation}
that is smaller than $1/2$ as long as $\eta$ is small enough.
Instead, from
\begin{equation}
    p\kk^2\le \overline{C}\implies (s\kk-s_0)^2\lesssim s\kk^{2\alpha_1}
\end{equation}
we can derive the bound on $s\kk/s_0$ thanks to $\alpha_1<1$.
\end{proof}

Now, we can state the main result. 
\begin{thm}\label{thm:lossEx}
Consider the loss function $L$ defined by \eqref{eq:lossEx}. Assume that \autoref{lemma:GDEx}'s hypotheses on $l,\,c,\,s$ hold and that $b\in C^1_b(U), $
where 
\[b(y)=-\nabla l(y)+\frac{\nabla l(y)\cdot \nabla s(y)}{|\nabla s(y)|^2}\nabla s(y).\]
Let $c_2,c_1,\eta >0$ and $x_0^\eta=(y_0^\eta,w_0^\eta)$ such that $\frac{(w_0^\eta)^2}{2}\frac{|\nabla s(y^\eta_0)|^2}{-\nabla s\cdot \nabla l(y^\eta_0)}\in (c_1,c_2)$ and $s(y_0^\eta)=2/\eta$.

Then, consider the GD evolution $(x_k^\eta)_{k\le \lfloor1/\eta\rfloor}=(y^\eta_k,w^\eta_k)_{k\le \lfloor1/\eta\rfloor}$ with learning rate $\eta$ and initial point $x_0^\eta$; and denote by $\hy^\eta_t$ the piecewise-linear interpolation of $(y_k^\eta)_k$ with mesh $\eta$, namely for $t\in [k\eta, (k+1)\eta]$ 
\[\hy_t^\eta=y_k^\eta+\frac{(t-k\eta)}{\eta}(y\kk^\eta-y_k^\eta).\] 
Moreover, assume that exists $\epsilon,\eta_0>0$ such that
\begin{equation}\label{eq:localization}
    \inf_{\eta <\eta_0}\inf_{t\in [0,1]}d(\oy_t^\eta,U^c)>\epsilon,
\end{equation}
where $(\ox_t^\eta)_{t\in[0,1]}=((\oy^\eta_t,0))_{t\in[0,1]}$  solves \eqref{eq:averaged} with $\ox_0^\eta=(y_0^\eta,0)$, it holds for $\eta$ small enough that
    \begin{equation}
        \sup_{t\in[0,1]}|(\hy_t^\eta,0)-\ox^\eta_t|\lesssim (\eta +f(\eta))^{1/2},
    \end{equation}
where $f(\eta)$ is given by \autoref{lemma:GDEx}.
\end{thm}

\begin{proof}
For the sake of readability, we drop the $\eta$ subscript. 

    Since $\ox_0=(y_0,0)$ and $\nabla^2l(y)<s(y)I_m$ for all $y\in U$, \autoref{lem:Losses} implies that $M(\ox_t)=I_{m+1}-e_{m+1}^{\otimes 2}$ and that
    \begin{equation}
        \dot{\ox}_t=\left(b(\oy_t),0\right),
    \end{equation}
    where $\oy_t$ denotes $\ox_t$'s $m$ components. Therefore, we need to estimate $|\hy_t-\oy_t|$ and prove that the localization hold, namely $(\hy_t)_{t\in [0,1]}\subset U$ for $\eta $ small enough.

\textit{First step: Distance estimate.}

Let us firstly assume that $(\hy_t)_{t\in[0,1]}\subset U$.
Then, \eqref{eq:GdEvol} implies that 
\begin{equation}
\begin{aligned}
    y_{k+1}-y_k&=\eta\,b(y_k)-\eta\nabla s(y_k)\left(\frac{\nabla l(y_k)\cdot \nabla s(y_k)}{|\nabla s(y_k)|^2}+r_k+\frac{\lambda_kw_k^3}{6}\right)-\eta\frac{w_k^3}{6}\nabla c^\perp(y_k)\\
    &=:\eta b(y_k)-\eta D_k.
\end{aligned}
\end{equation}
Therefore for $t\in [k\eta, (k+1)\eta]$, it holds
\begin{equation}
\begin{aligned}
    \oy_t-\hy_t&=\oy_{k\eta}-\hy_{k\eta}+\int_{k\eta}^tb(\oy_s)-b(\oy_{k\eta})ds\\
    &+(t-k\eta)(b(\oy_{k\eta})-b(\hy_{k\eta}))+(t-k\eta)D_k,
    \end{aligned}
\end{equation}
which implies that 
\begin{equation}\label{eq:approx1}
\begin{aligned}
    \oy_t-\hy_t&=\int_0^tb\left(\oy_s\right)-b\left(\oy_{\lfloor s/\eta\rfloor\eta}\right)ds+\int_0^tb\left(\oy_{\lfloor s/\eta\rfloor\eta}\right)-b\left(\hy_{\lfloor s/\eta\rfloor\eta}\right)ds\\
    &+\eta\sum_{k=0}^{\lfloor t/\eta\rfloor-1}D_k+(t-\lfloor t/\eta\rfloor \eta)D_{\lfloor t/\eta\rfloor}.
\end{aligned}
\end{equation}
Now, we can control the first two terms appearing at \eqref{eq:approx1} as follows
\begin{equation}\label{eq:approx2}
\begin{aligned}
    \left|\int_0^tb(\oy_s)-b\left(\oy_{\lfloor s/\eta\rfloor\eta}\right)ds\right|&\le \int_0^t\int_{\lfloor s/\eta\rfloor\eta}^s|\nabla b(\oy_r)b(\oy_r)|dr\lesssim \eta,\\
    \left|\int_0^tb\left(\oy_{\lfloor s/\eta\rfloor\eta}\right)-b\left(\hy_{\lfloor s/\eta\rfloor\eta}\right)ds\right|&\le\int_0^t\left|\int_0^1\nabla b((1-\lambda)\hy_{\lfloor s/\eta\rfloor\eta}+\lambda \oy_{\lfloor s/\eta\rfloor\eta})(\oy_{\lfloor s/\eta\rfloor\eta}-\hy_{\lfloor s/\eta\rfloor\eta})d\lambda\right|ds\\
    &\notag\lesssim\max_{k}|\hy_{k\eta}-\oy_{k\eta}|,
\end{aligned}
\end{equation}
where we have used that $\nabla b$ and $b$ are bounded functions. 
Then, \eqref{eq:approx1}, \eqref{eq:approx2} and \autoref{lemma:GDEx} imply that
\begin{equation}
    \sup_{t\in [0,1]}|\hy_t-\oy_t|\le \eta+ f(\eta)+\sup_{k}|\hy_{k\eta}-\oy_{k\eta}|.
\end{equation}
To conclude the proof we need to focus on $\sup_{k}|\hy_{k\eta}-\oy_{k\eta}|.$

Given $d_k:=\hy_{k\eta}-\oy_{k\eta}$ and $\Delta_kd=d\kk-d_k$, we have that
\begin{equation}
    \begin{aligned}
        |d\kk|^2-|d_k|^2=2d_k\cdot\Delta_kd+|\Delta_kd|^2.
    \end{aligned}
\end{equation}
Now, 
\begin{align}
&\begin{aligned}
|\Delta_kd|&\le |\hy_{(k+1)\eta}-\hy_{k\eta}|+|\oy_{(k+1)\eta}-\oy_{k\eta}|\le |y\kk-y_k|+\left|\int_{k\eta}^{(k+1)\eta}b(\oy_s)ds\right|\lesssim\eta,
\end{aligned}\\
&\begin{aligned}d_k\cdot\Delta_kd&=d_k\cdot\left(\int_{k\eta}^{(k+1)\eta}b(\oy_s)-b(\oy_{k\eta})ds+\eta (b(\oy_{k\eta})-b(\hy_{k\eta}))+\eta D_k\right)\\
&=:d_k\cdot a_k+d_k\cdot b_k+\eta d_k\cdot D_k,
\end{aligned}
\end{align}
where $|a_k|\lesssim \eta^2$ and $|d_k\cdot b_k|\le \eta |d_k|^2.$
So,
\begin{equation}
    \begin{aligned}
        |d_k|^2&=\sum_{j=0}^{k-1}|d_{j+1}|^2-|d_j|^2\\
        &=\sum_{j=0}^{k-1}|\Delta_jd|^2+2\sum_{j=0}^{k-1}d_j\cdot (a_j+b_j)+2\left(d_{k-1}\cdot\eta\sum_{j=0}^{k-1}D_j-\sum_{j=0}^{k-1} \Delta_jd\cdot\eta \sum_{h=0}^jD_h\right)\\
        &\lesssim \eta+ \sum_{j=0}^{k-1}\eta^2|d_j|+\sum_{j=0}^{k-1}\eta |d_j|^2+\left(|d_{k-1}|+\sum_{j=0}^{\lfloor 1/\eta\rfloor}|\Delta_jd|\right)\max_{h}\left|\eta\sum_{n=0}^hD_n\right|\\
        &\lesssim\eta +f(\eta)+\sum_{j=0}^{k-1}\eta |d_j|^2,
    \end{aligned}
\end{equation}
where we have used that $\max_{k=0,\dots,\lfloor 1/\eta\rfloor}|d_k|\lesssim1$, $|\Delta_kd|\lesssim\eta$ and \autoref{lemma:GDEx}. At last, the claim follows from standard computations.

\textit{Second step: Localization.}

Since $U$ is convex, it is enough to show that $(\hy_{k\eta})_k\subset U$.
By induction, we assume that $\hy_{k\eta}\in U$ for $k\le \overline{k}$.

We have that
\begin{equation}
\begin{aligned}
    d(\hy_{(k+1)\eta},U^c)&\geq \epsilon-|\hy_{(k+1)\eta}-\hat{y}_{k\eta}|-|\hy_{k\eta}-\oy_{k\eta}|\\
    &\geq \epsilon-C\eta- \sqrt{C(\eta+f(\eta))}, 
\end{aligned}
\end{equation}
where the second inequality is due to the first step applied on the time interval $[0,k\eta]$ and to $|\hy_{(k+1)\eta}-\hy_{k\eta}|\lesssim \eta$, shown at \eqref{estOntheLine}. Therefore, the proof follows by choosing $\eta$ small enough.
\end{proof}
\begin{oss}
   As in \autoref{prop:UpperBound}, the localization is required even in this setting. Indeed if $U=\R^m$, then there is no $s\in C(\R^m,\R)$ and $ l\in C_b(\R^m,\R)$ satisfying \autoref{lemma:GDEx}. Indeed along $\dot{y}_t=-\frac{\nabla s(y_t)}{|\nabla s(y_t)|}$, it holds that
   \[\partial_ts(y_t)=-|\nabla s(y_t)|\lesssim-1,\]
   which produces a contradiction with $s>1.$
\end{oss}
At last, we report the distance between the stable GD evolution and the stable two-scale system component. Essentially, we need to show that the losses under consideration satisfy \autoref{thm:averaging}'s assumptions.
\begin{corollario}
    Let $x_0^\eta=(y_0^\eta, w_0^\eta)_{\eta\in (0,1)}$ such that $s(y_0^{\eta})=2/\eta$ and $\frac{(w_0^\eta)^2|\nabla s(y_0^\eta)|^2}{-\nabla s(y_0^\eta)\cdot \nabla l(y_0^\eta)}\in (c_1,c_2)$ for all $\eta$, where $0<c_1<c_2$ are constants independent from $\eta.$ 

    Given the GD evolution $(x^\eta)_{k\in \N}$ with learning rate $\eta$, denote by $\hy_t^{\eta}$ the piecewise linear interpolation of $(y^k)_k$ with mesh $\eta.$ Moreover, consider $(\ox_t^\eta,z_t^\eta)_t$ solution to \eqref{eq:twoscale} with initial condition $\ox_0^\eta=((y_0^\eta,0),0)$. 

    If \autoref{thm:lossEx}'s assumptions hold, there exists  $O\subset \R^{m+1}$ open set such that $D=U\times \{0\}\subset O$ and \autoref{Ass:spectral Gap} hold on $O$, and \eqref{ass:Domain} hold; then 
    \begin{equation}
        \lim_{\eta \to 0}\mathbb{P}\left(\sup_{t\in [0,1]}|\ox_t^{\eta}-(\hy^\eta_t,0)|>\epsilon\right)=0,
    \end{equation}
    for all $\epsilon>0.$
\end{corollario}
\begin{proof}
 The proof is clearly a direct consequence of \autoref{thm:averaging} and \autoref{thm:lossEx}. In particular, we just need to show that \autoref{thm:averaging}'s assumptions hold. Let us focus on the parameters' constraints.

 We have that $\gamma=\sigma=0$. Indeed, 
\[v(y,0)\cdot \nabla L(y,0)=0,\, \nabla _yv(y,0)=0,\, |(\partial_wv)(y,0)|=\left|\left(\left(s(y)I-\nabla^2l(y)\right)^{-1}\nabla s(y),0\right)\right|\lesssim s^{\alpha_1-1}. \]

 Instead, \autoref{lem:Losses} implies $M\nabla S=\nabla s$ and $v\cdot \nabla S=c(y)$. Therefore, \autoref{thm:lossEx} implies that
 \[\alpha_1<1,\quad \alpha_2< 1+\alpha_1/2=\min \left(\frac{4-\alpha_1}{2},\frac{2+\alpha_1}{2}\right).\]

 At last, we have that 
 \[(M\nabla ^2S)(y,0)= \left[\begin{array}{ c | c }
    \nabla^2s(y) & \nabla c(y)^T \\
    \hline
    0 & 0
  \end{array}\right].\]

  Therefore, $\beta=\max (\beta_1, \kappa,\alpha_2+\alpha_1-1)<1+\alpha_1<2.$
\end{proof}
\begin{oss}
    We report at least one example of a loss function satisfying the previous corollary's assumptions. Indeed, consider
    \[\begin{aligned}&U:=\{(x,y)\in \R^2: x>1, \, |y|\le 1\},\quad D=U\times \{0\},\\
    \, &l(x,y)=-x+\frac{y^2}{2},\quad s(x,y)=x^6,\quad c(x,y)=x+y.
    \end{aligned}\]
Therefore, we have that
\[\begin{aligned}&\nabla l=(-1,y),\, (\nabla ^2l)_{i,j=1}^2=\delta_{i=j=2},\,\nabla S=(6x^5,0,x+y), \nabla s\cdot \nabla l=-6x^5,\\
& \nabla^2s=\partial^2_xs \delta_{i=j=1},\, \nabla c^\perp=(0,1), \, \nabla c=(1,1),\, b(x,y)=(0,-y).
\end{aligned}\]
Then, \autoref{thm:lossEx}'s assumptions on $l,s,c$ and $b$ hold with 
\[\alpha_1=\frac56,\,\alpha_2=\delta=\frac16,\,\kappa=0, \beta_1=\frac{2}{3}. \]
Moreover, we have that GD evolution is given by 
\begin{equation}
    \begin{cases}
        &x\kk=x_k+\eta \left(1-\frac{w_k^2}{2}\left(6x_k^5+\frac{w_k}{3}\right)\right),\\
        &y\kk=(1-\eta)y_k,\\
        &w\kk=w_k-\eta \left(x_k^6w_k+(x_k+y_k)\frac{w_k^2}{2}\right).
    \end{cases}
\end{equation}
Instead, the two-scale system \eqref{eq:2ScaleEffective} is given by
\begin{equation}
    \begin{cases}
        \dot{x}_t=1-3x_t^5z_t^2,\\
        \dot{y}_t=-y_t,\\
        \dot{w_t}=0, w_0=0,\\
        dz_t=-(x_t+y_t)\frac{z_t^2}{2}-x_t^6z_tdt+\sqrt{\frac{2x_t}{3}}dW_t.
    \end{cases}
\end{equation}
For sufficiently small $\eta$, the localization properties \eqref{eq:localization} and \eqref{ass:Domain} hold. Indeed, \eqref{eq:localization} is trivially true as long as $|y_0|<1$. Instead, \eqref{ass:Domain} can be shown by working with the stopping time 
\[\tau:=\inf\{t\geq 0: x_t\le \frac{x_0}{2}, \, \text{or} \, |z_t|\geq x_t\}\wedge 1.\]
\end{oss}
\section{Experimental results}\label{sec:exper}

This section reports empirical findings that test the constraint conditions on the various parameters introduced in \autoref{sec:TwoScaleSystem} and \autoref{sec:averaging}. Specifically, we present results on a balanced CIFAR-10 subset and study two architectures, CNN and ResNet, with Mean-squared error (MSE) and cross-entropy (CE) as evaluation metrics. Further architectural details are provided in the Appendix.

For each of the four models, we tracked the observables listed in \autoref{ass:scaling} along the GD trajectory while maintaining a persistent spectral gap, i.e., under the conditions of \autoref{Ass:spectral Gap}. Because our theory concerns the limit $\eta\to0$, we ran GD using several different learning rates.

In addition, our assumptions impose a scaling with respect to $S$ that must hold on an open subset of weight space. To probe different regions of this space, we initialized the model weights with multiple random seeds. The resulting figures therefore aggregate results across these different initializations.

Since multiple constraints need to be evaluated, we postpone the ResNet and CNN CE plots to the Appendix. We anticipate that, unlike ResNet MSE and ResNet CE, CNN CE will not display an EoS regime over macroscopic training times or across all the learning rates.

\begin{figure}[h]
    \centering
    \includegraphics[width=0.5\linewidth]{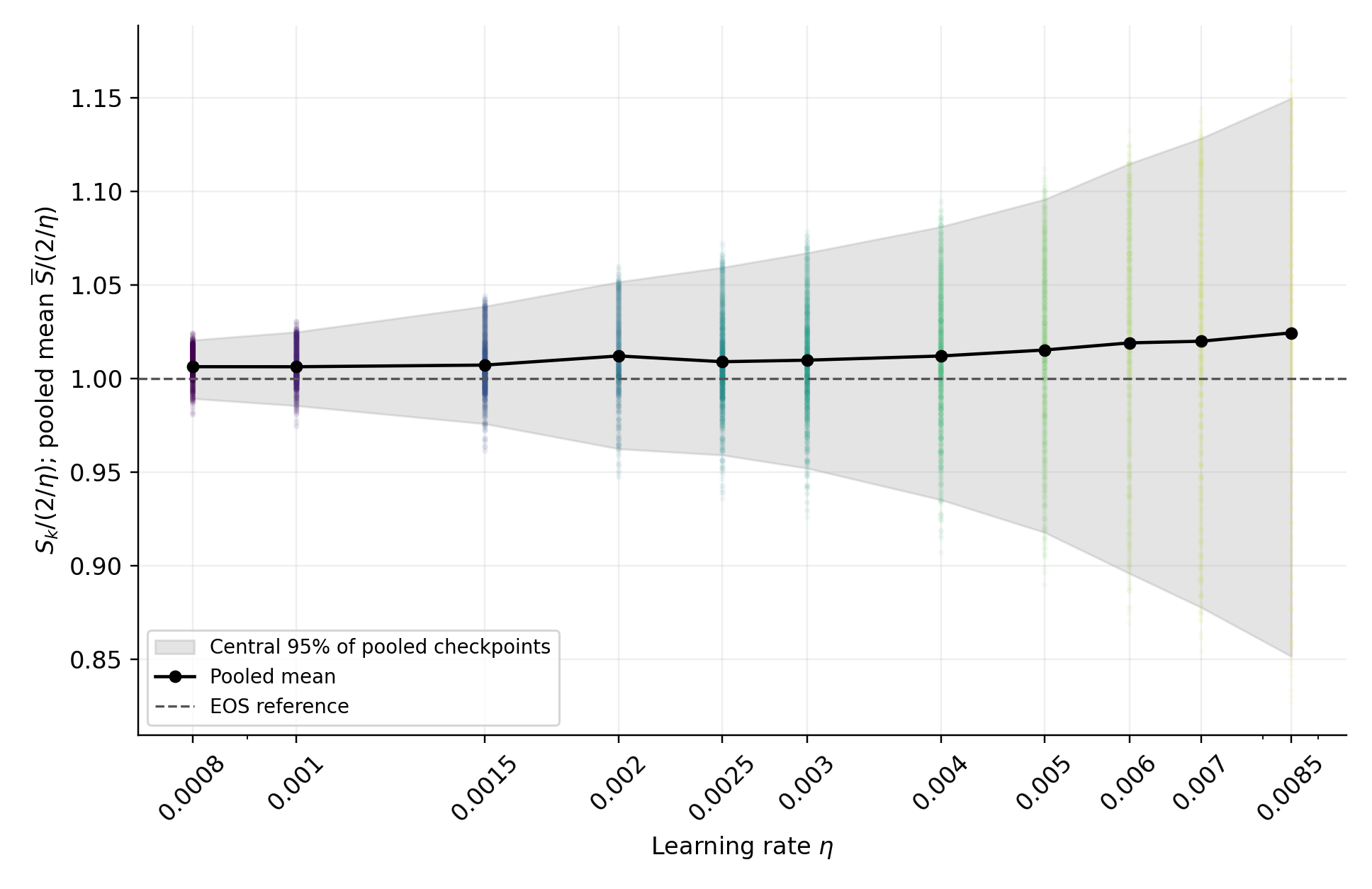}
    \caption{}
    \label{fig:sharpCNNmse}
\end{figure}

Firstly, \autoref{fig:sharpCNNmse} shows that the sharpness stabilization around the critical value $2/\eta$ occurs. 
Second, we assess whether the assumptions needed to establish that the sharpness fluctuates around $2/\eta$ in our two-scale system, namely the conditions listed in \autoref{prop:UpperBound}, are observed in practice for the loss produced by our CNN MSE architecture. In the log–log figures below, sharpness is shown on the $x$-axis, while the quantities corresponding to each condition are plotted on the $y$-axis. For instance, to examine the requirement $\alpha_2+\sigma<2$, we plot $|v\cdot \nabla S||\nabla v|S^{-2}$ on the vertical axis. Broadly, a constraint is empirically called into question if the curve displays monotonically increasing behaviour, whereas a decreasing trend provides strong evidence in favour of the constraint. 

\begin{figure}[h]
  \begin{minipage}{0.24\textwidth}
    \centering
    \includegraphics[width=\linewidth]{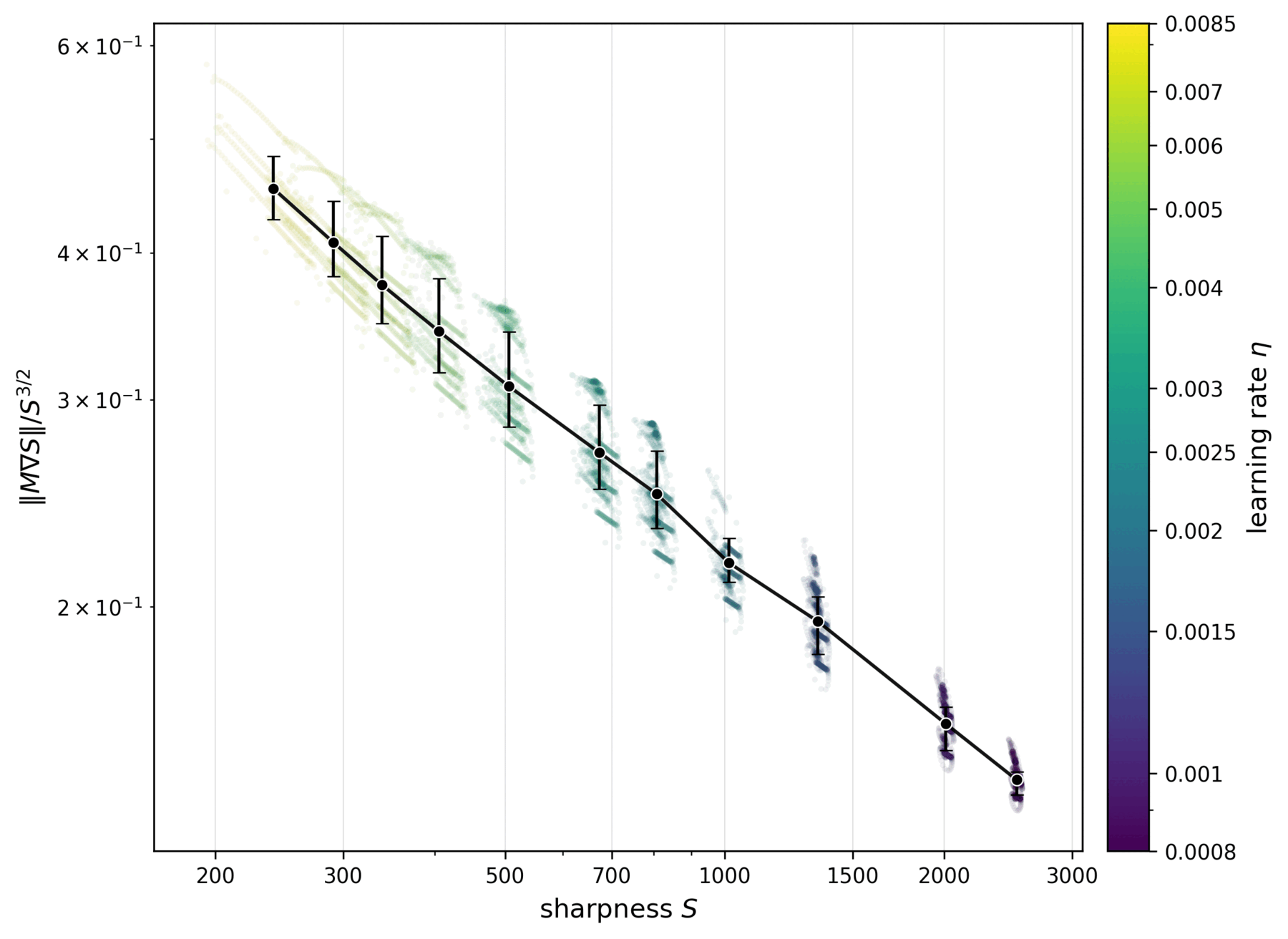}
    \caption*{\tiny{$\alpha_1<3/2$}}
    \label{fig:img1}
  \end{minipage}
  \hfill 
  \begin{minipage}{0.24\textwidth}
    \centering
    \includegraphics[width=\linewidth]{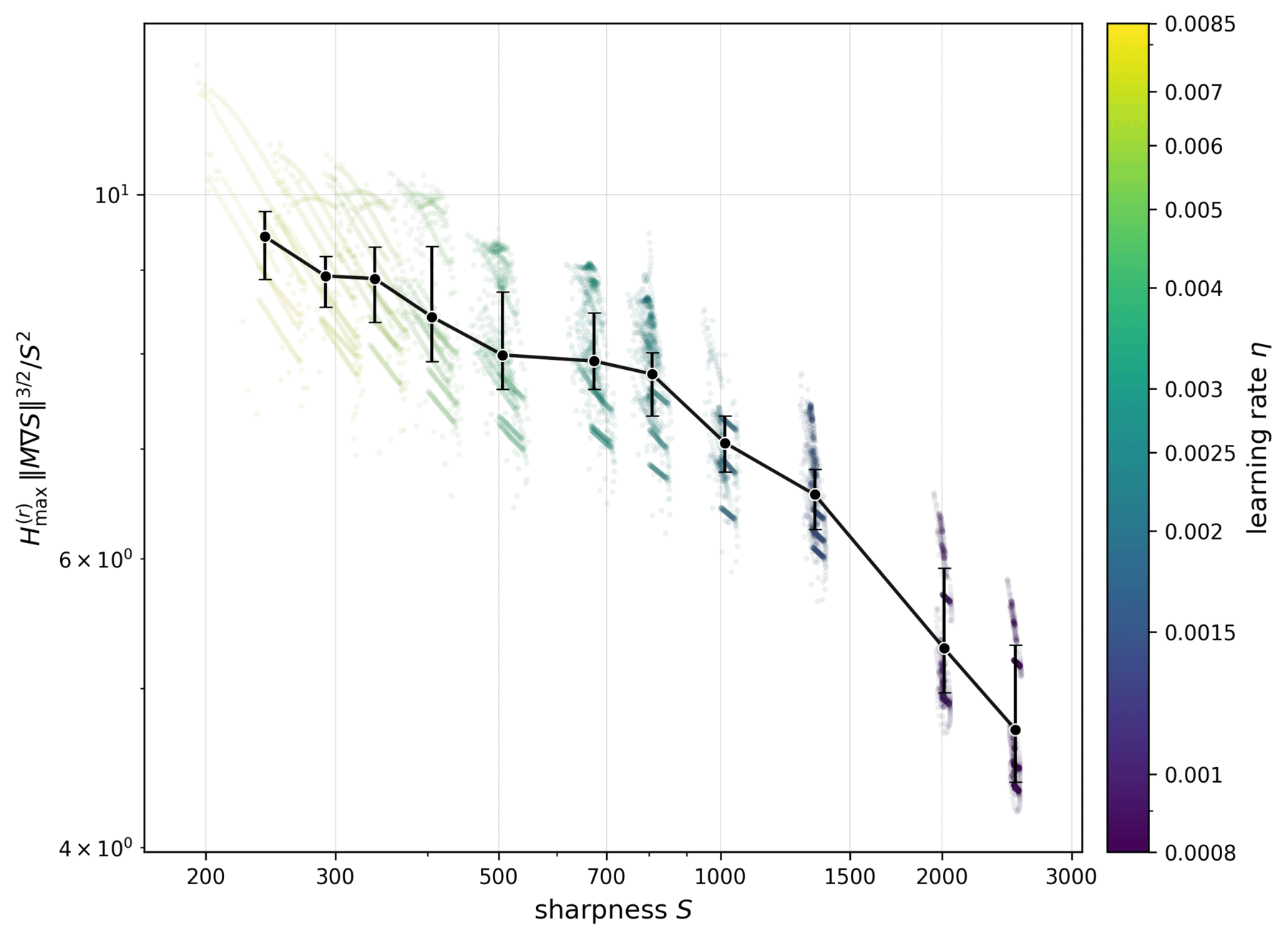}
    \caption*{\tiny{$\gamma<\frac{4-3\alpha_1}{2}$}}
    \label{fig:img2}
  \end{minipage}
  \hfill 
  \begin{minipage}{0.24\textwidth}
    \centering
    \includegraphics[width=\linewidth]{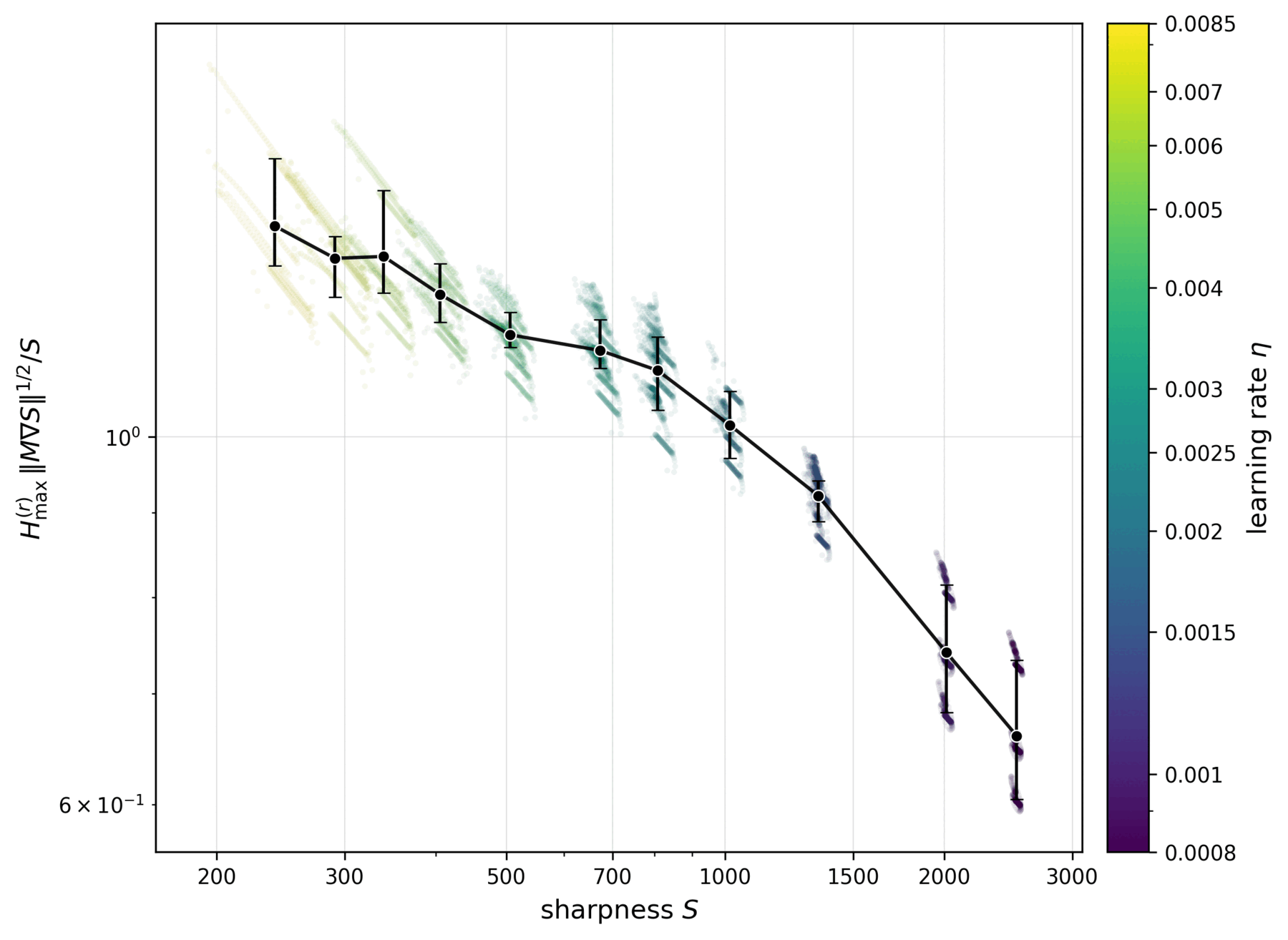}
    \caption*{\tiny{$\gamma<\frac{2-\alpha_1}{2}$}}
    \label{fig:img2}
  \end{minipage}
  \hfill 
  \begin{minipage}{0.24\textwidth}
    \centering
    \includegraphics[width=\linewidth]{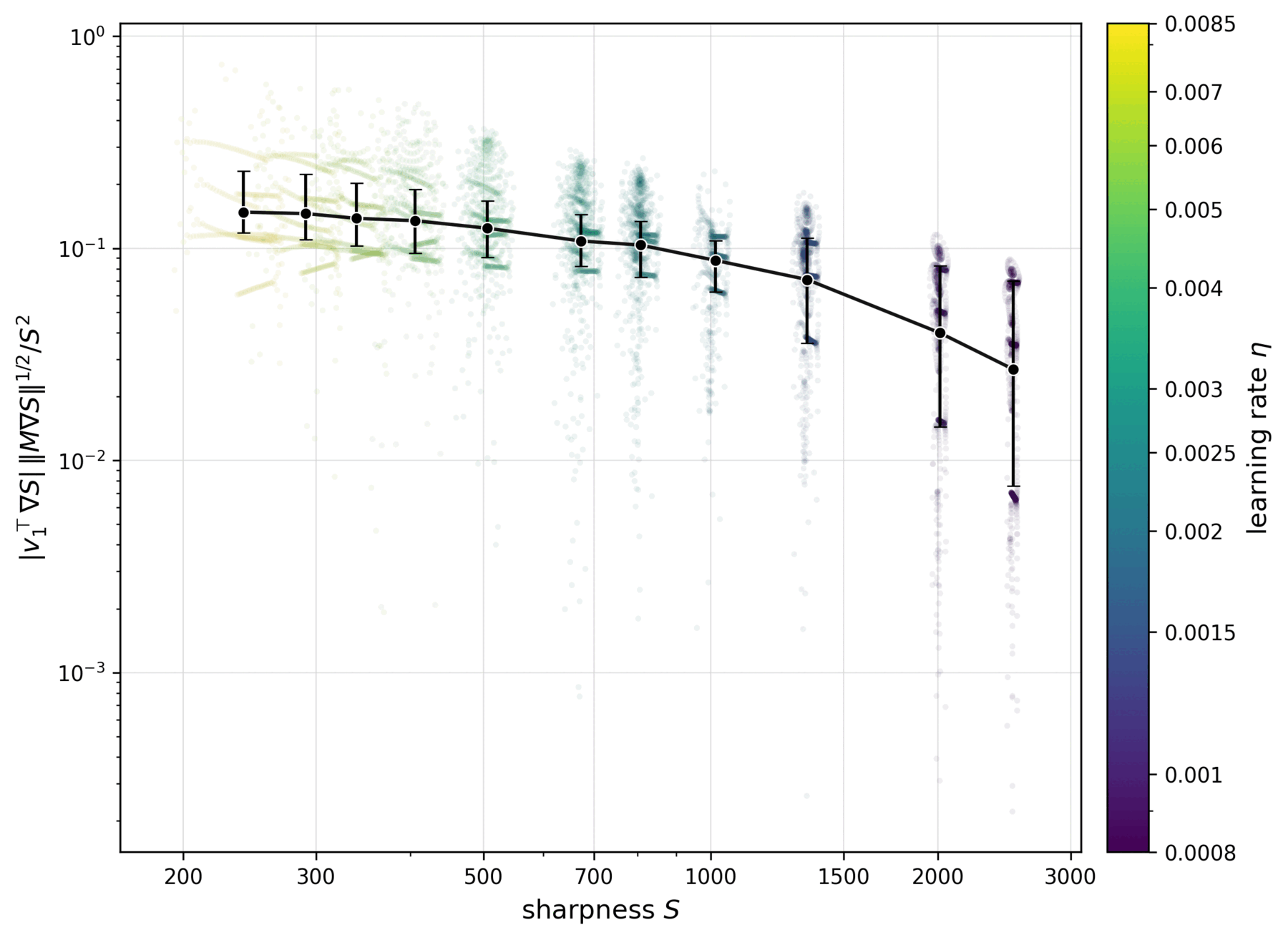}
    \caption*{\tiny{$\alpha_2< \frac{4-\alpha_1}{2}$}}
    \label{fig:img2}
  \end{minipage}
\end{figure}

\begin{figure}[h]
  \begin{minipage}{0.24\textwidth}
    \centering
    \includegraphics[width=\linewidth]{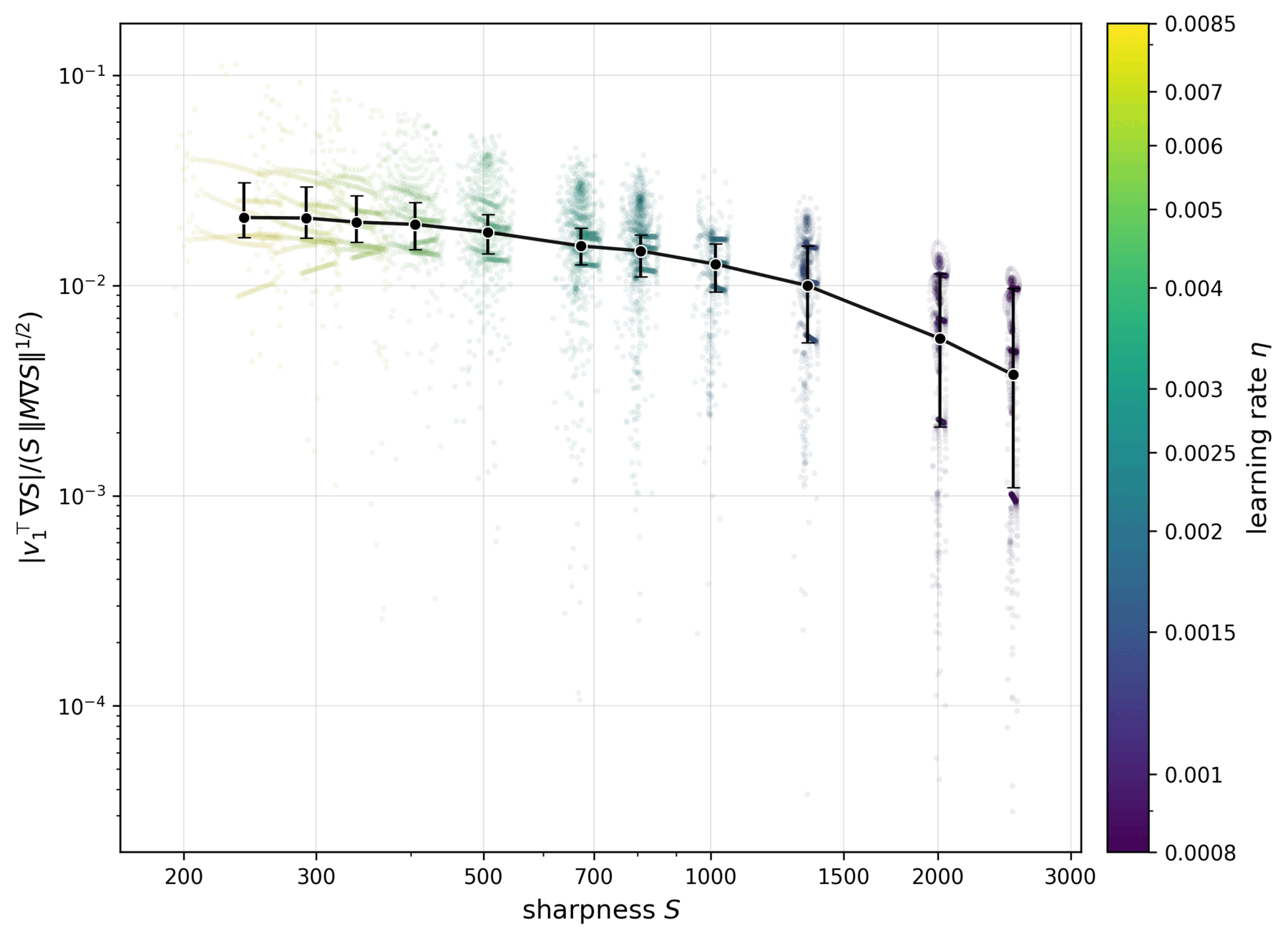}
    \caption*{\tiny{$\alpha_2<\frac{2+\alpha_1}{2}$}}
    \label{fig:img1}
  \end{minipage}
  \hfill 
  \begin{minipage}{0.24\textwidth}
    \centering
    \includegraphics[width=\linewidth]{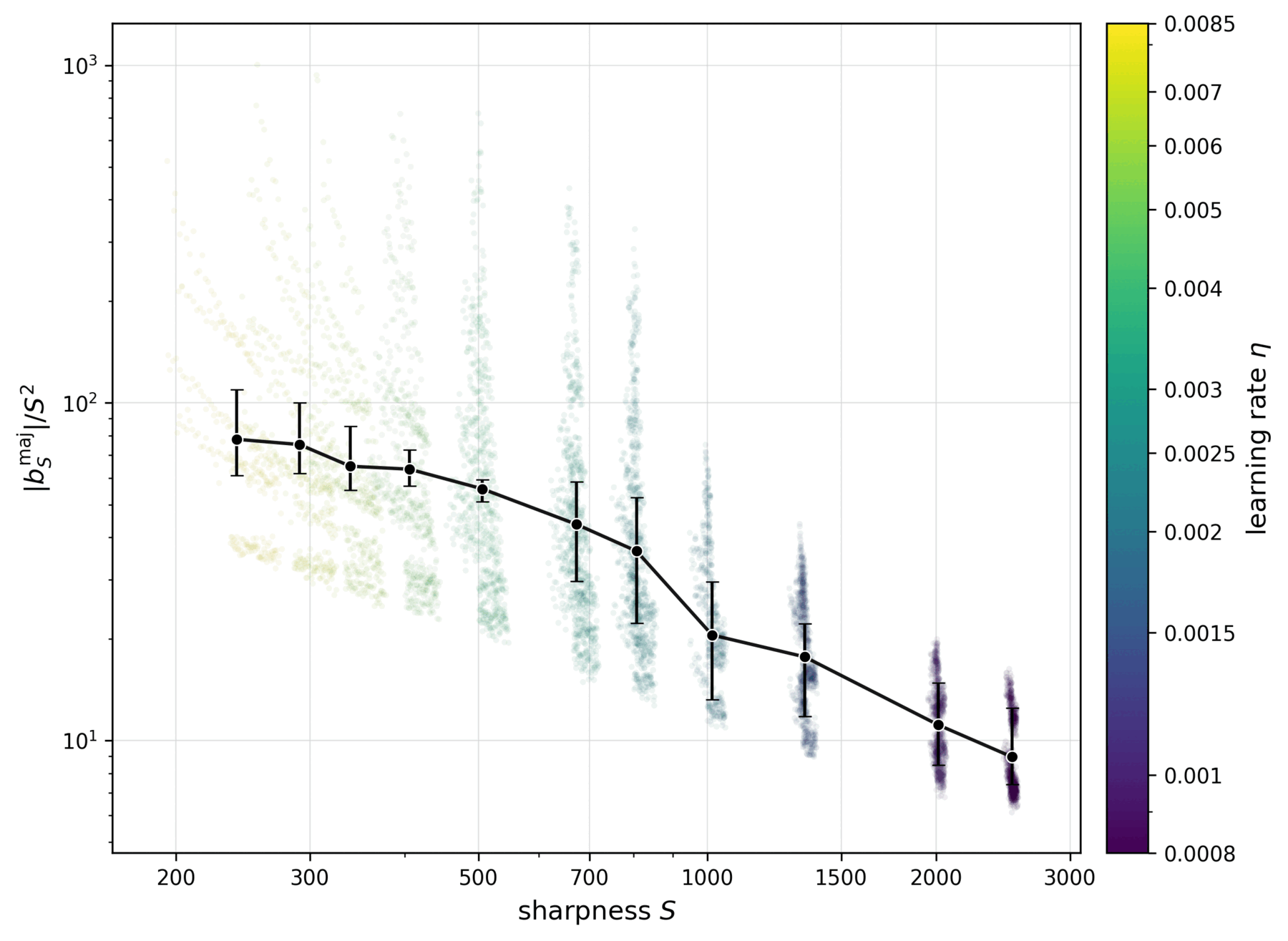}
    \caption*{\tiny{$\beta<2$}}
    \label{fig:img2}
  \end{minipage}
  \hfill 
  \begin{minipage}{0.24\textwidth}
    \centering
    \includegraphics[width=\linewidth]{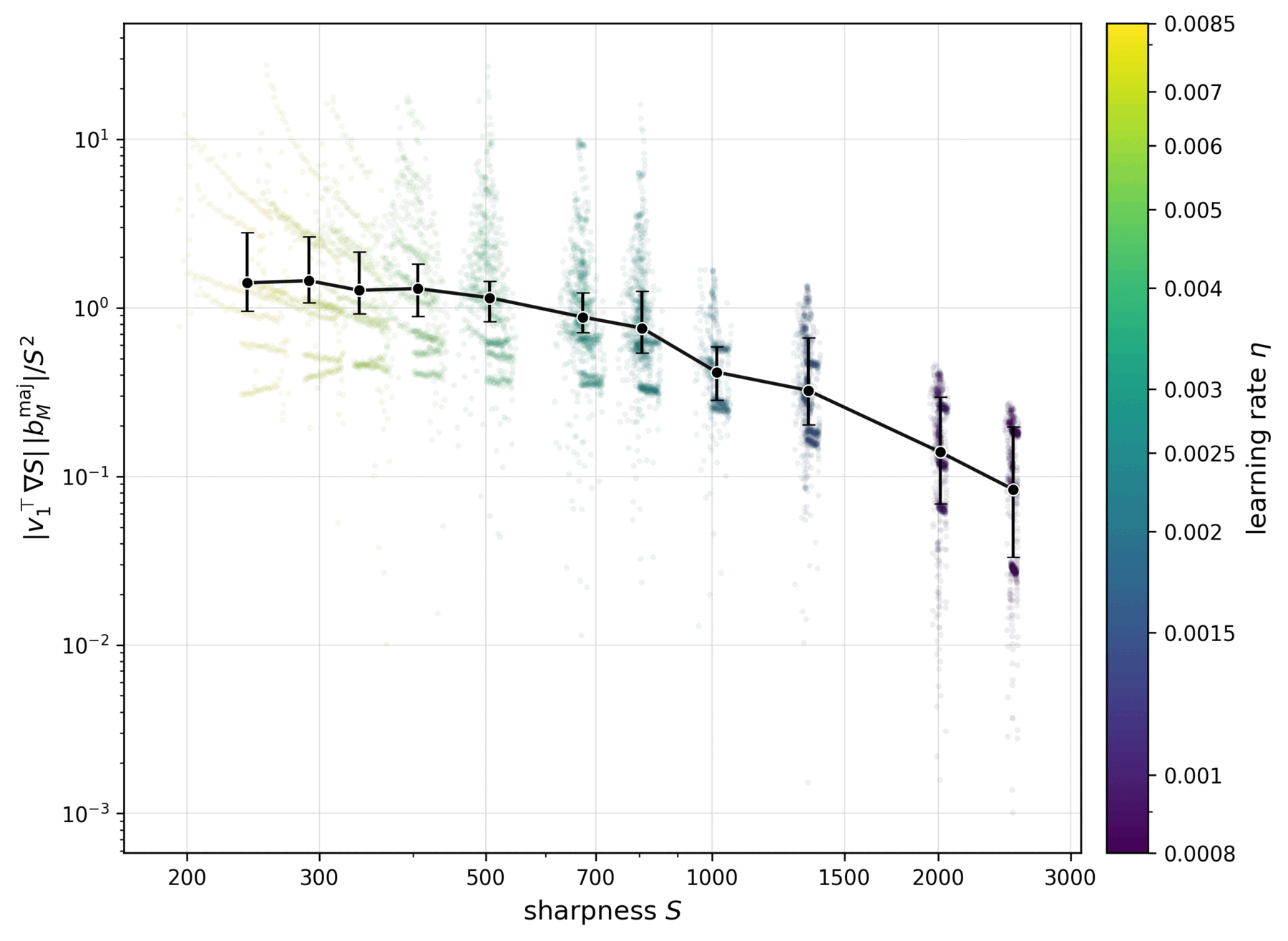}
    \caption*{\tiny{$\alpha_2+\sigma<2$}}
    \label{fig:img2}
  \end{minipage}
\end{figure}

Regarding $\sigma$ and $\gamma$,  we recall that they are linked to the directional derivatives of $\nabla S$ and $v$ along stable directions. In practice, because of computational constraints, we relied on proxy quantities to estimate $|\nabla^2 S|$ and $|\nabla v|$; these proxies are evidently larger than the target quantities we aim to monitor. Further information on these proxies is provided in the Appendix, see \autoref{ssec:expDet}.

In the second plot, we replace $|v(x_k)\cdot \nabla L(x_k)|\,|M(x_k)\nabla S(x_k)|^{3/2} S^2(x_k)$, where $x_k$ denotes the $k$-th GD iterate for a fixed learning rate and initialization seed, with $|M(x_k)\nabla S(x_k)|^{3/2} S^2(x_k)\,\sup_j |v(x_j)\cdot \nabla L(x_j)|$. The same substitution is applied in all plots associated with a $\gamma$ constraint. This is done to enhance readability. Indeed, within a given run, $|v\cdot \nabla L|$ may oscillate spanning several orders of magnitude, as shown by the following plots:

\begin{figure}[h]
  
  \begin{minipage}{0.75\textwidth}
    \centering
    \includegraphics[width=\linewidth]{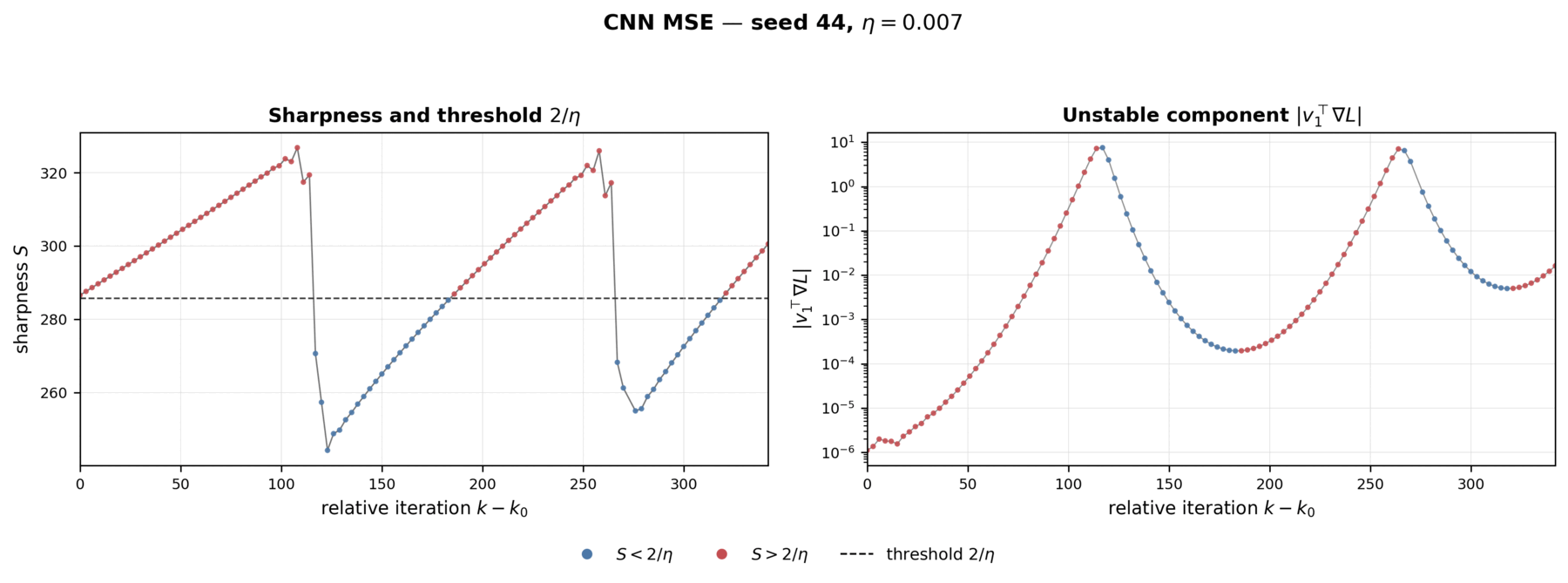}
    
    \label{fig:img2}
  \end{minipage}
\end{figure}

\begin{figure}[h]
  \begin{minipage}{0.75\textwidth}
    \centering
    \includegraphics[width=\linewidth]{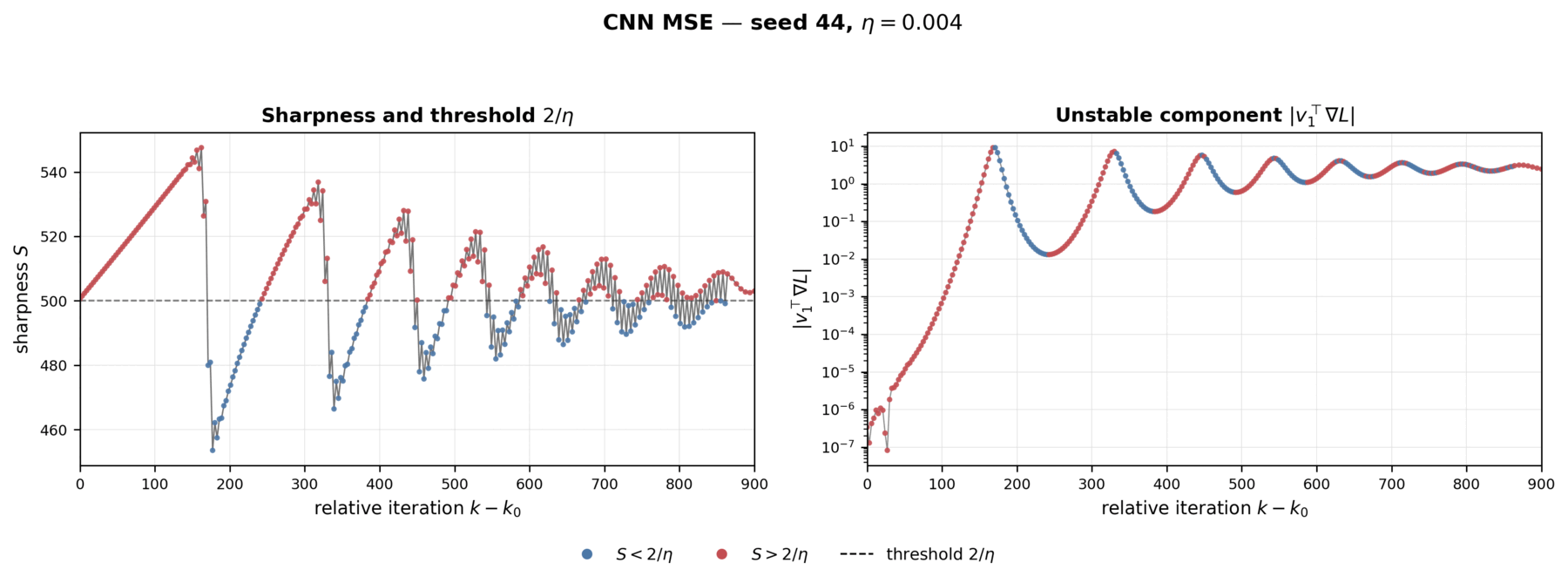}
    
    \label{fig:img1}
  \end{minipage}
\end{figure}

Moreover, we report results supporting \autoref{ass:ProgSharp} and \eqref{alpha1lower}.

\begin{figure}[h]
  \begin{minipage}{0.35\textwidth}
    \centering
    \includegraphics[width=\linewidth]{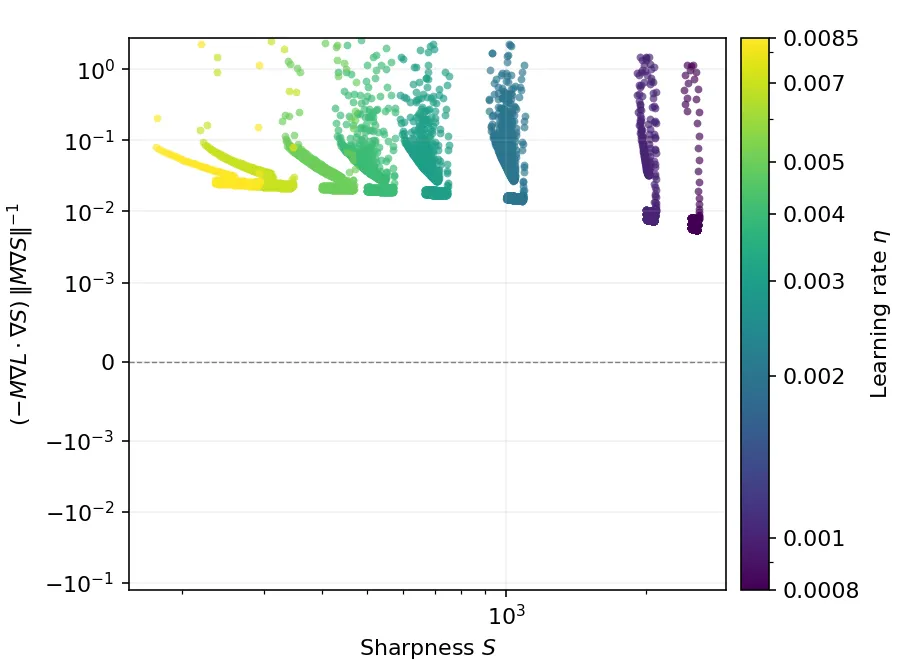}
    \caption*{\tiny{\autoref{ass:ProgSharp}}}
    \label{fig:img2}
  \end{minipage}
  \begin{minipage}{0.35\textwidth}
    \centering
    \includegraphics[width=\linewidth]{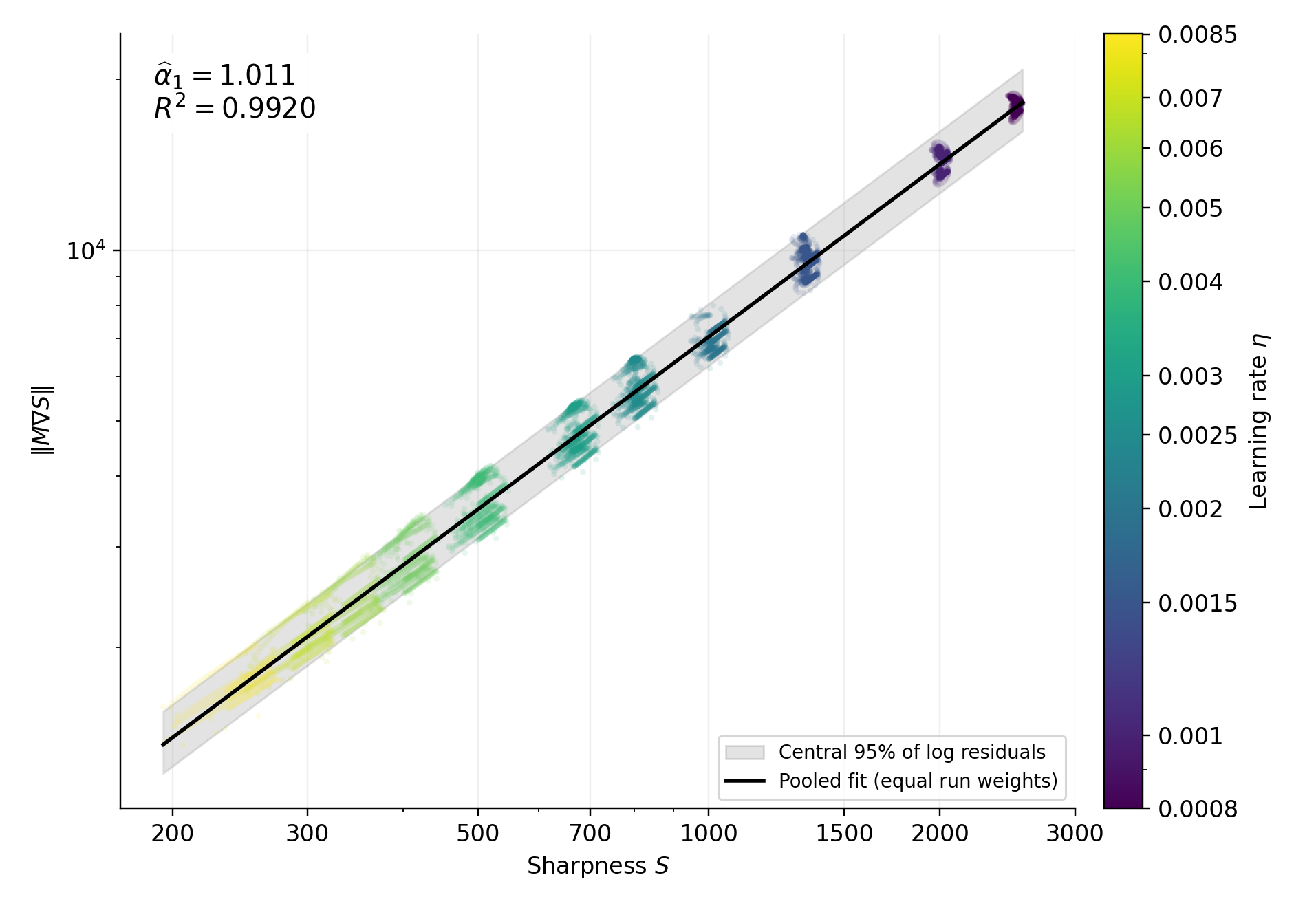}
    \caption*{\tiny{$|M\nabla S|\approx S^{\alpha_1}$}}
    \label{fig:img2}
  \end{minipage}
\end{figure}
Indeed, the first plot shows that the progressive sharpnening presents the same magnitude of $\|M\nabla S\|$ during the EoS regime. Instead,
The second plot displays a linear fit of $\log (M\nabla S)$ w.r.t. $\log S$, the slope is an estimate for $\alpha_1$. The high $R^2$ strongly supports $\frac{|M\nabla S|}{S^\alpha_1}\in (C_1,C_2)$, as required at \autoref{ass:scaling}.

Now, we focus on the constraints reported at \autoref{thm:averaging}.
\begin{figure}[h]
  \begin{minipage}{0.24\textwidth}
    \centering
    \includegraphics[width=\linewidth]{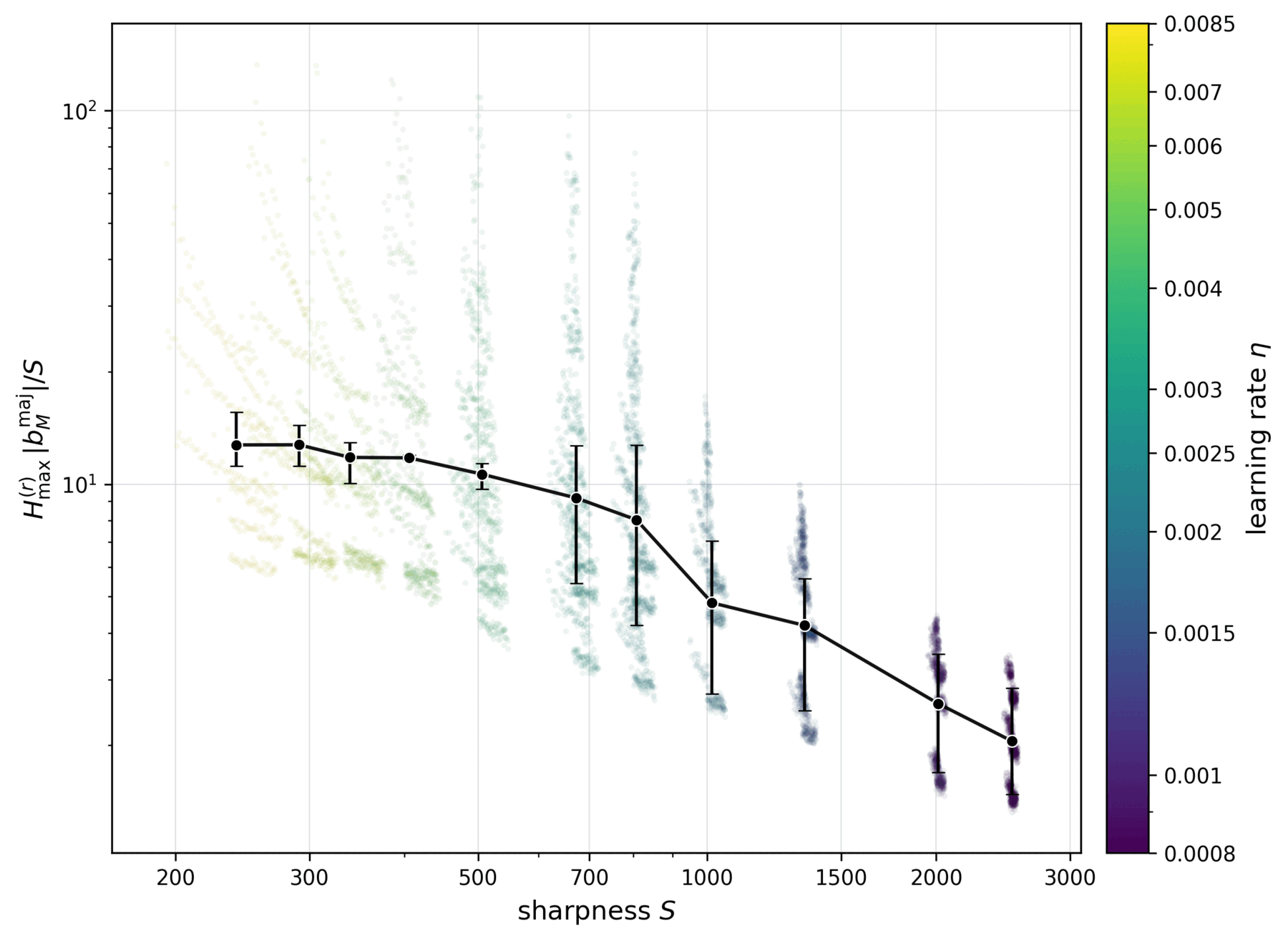}
    \caption*{\tiny{$\gamma+\sigma<1$}}
    \label{fig:img1}
  \end{minipage}
  \hfill 
  \begin{minipage}{0.24\textwidth}
    \centering
    \includegraphics[width=\linewidth]{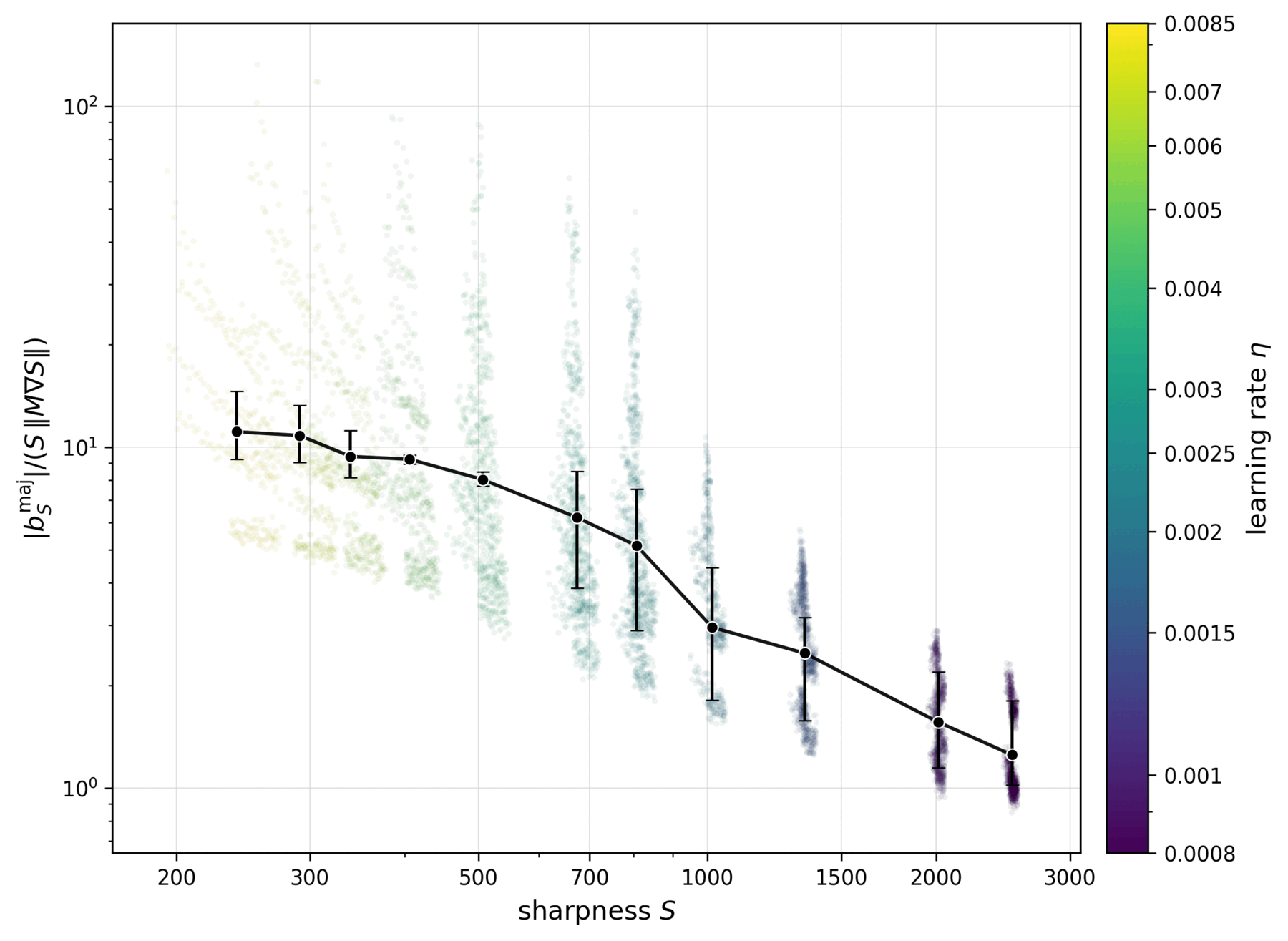}
    \caption*{\tiny{$\beta<1+\alpha_1$}}
    \label{fig:img2}
  \end{minipage}
  \hfill 
  \begin{minipage}{0.24\textwidth}
    \centering
    \includegraphics[width=\linewidth]{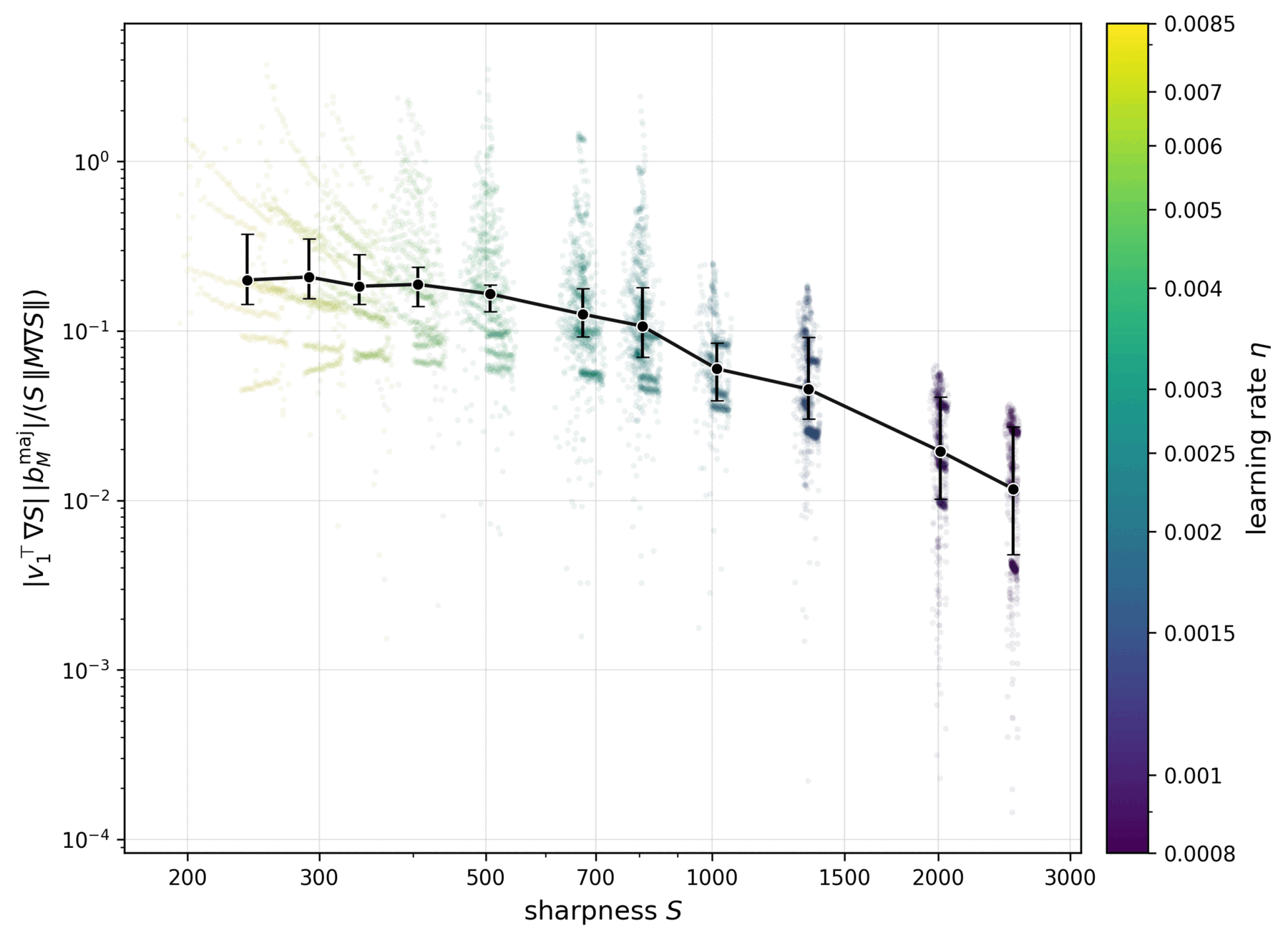}
    \caption*{\tiny{$\begin{aligned}\alpha_2+&\sigma<\\&1+\alpha_1\end{aligned}$}}
    \label{fig:img2}
  \end{minipage}
  \hfill 
  \begin{minipage}{0.24\textwidth}
    \centering
    \includegraphics[width=\linewidth]{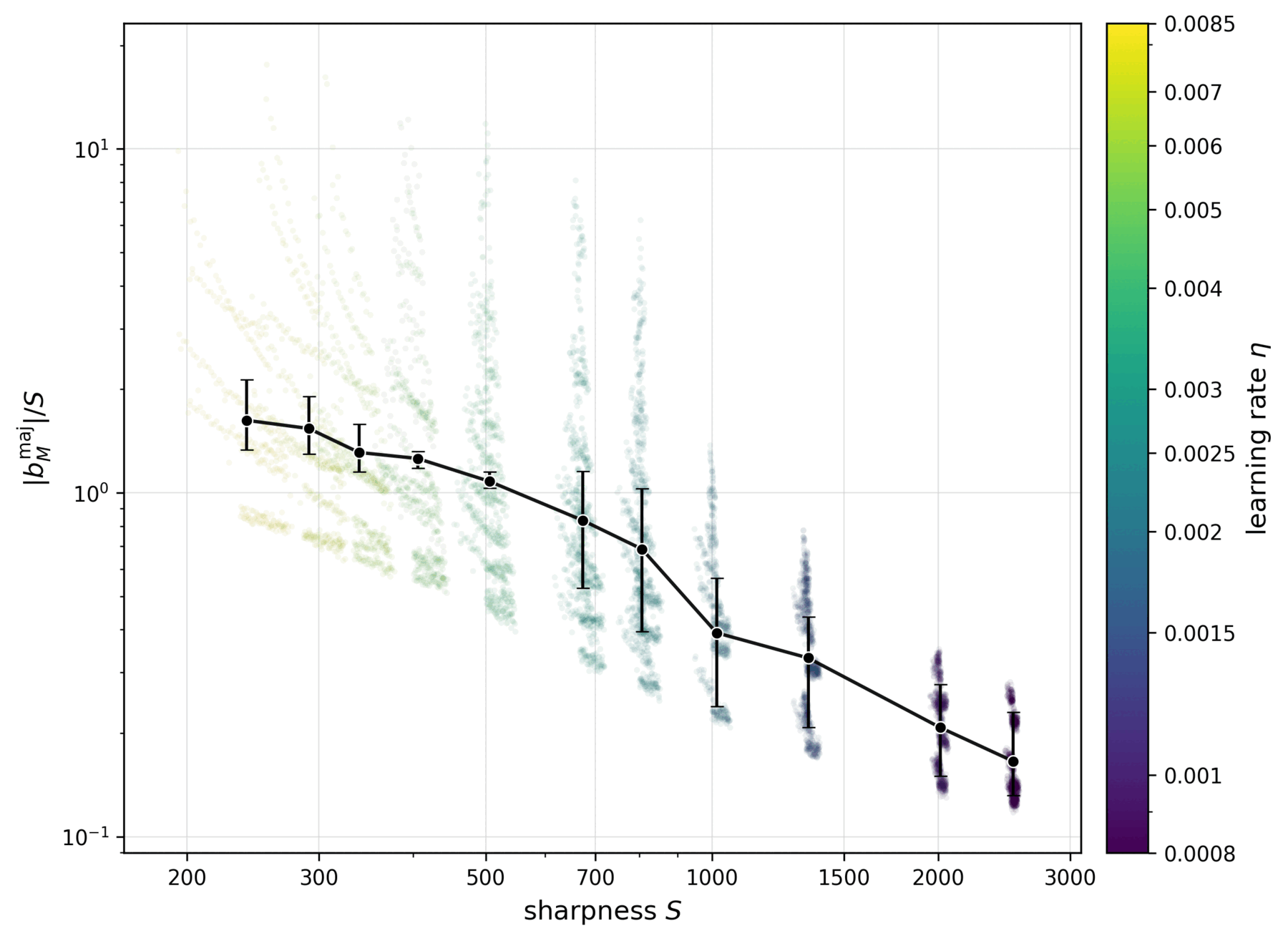}
    \caption*{\tiny{$\sigma <1$}}
    \label{fig:img2}
  \end{minipage}
\end{figure}
\newpage
At last, we report some empirical result investigating the distance between the central flow identified at \autoref{thm:averaging}, denoted by CF1 in the upcoming plots, and the GD evolution. The plots will report also CF2, the central flow derived at \cite{cohenunderstanding}.

\begin{figure}[h]
    \centering
    \includegraphics[width=0.75\linewidth]{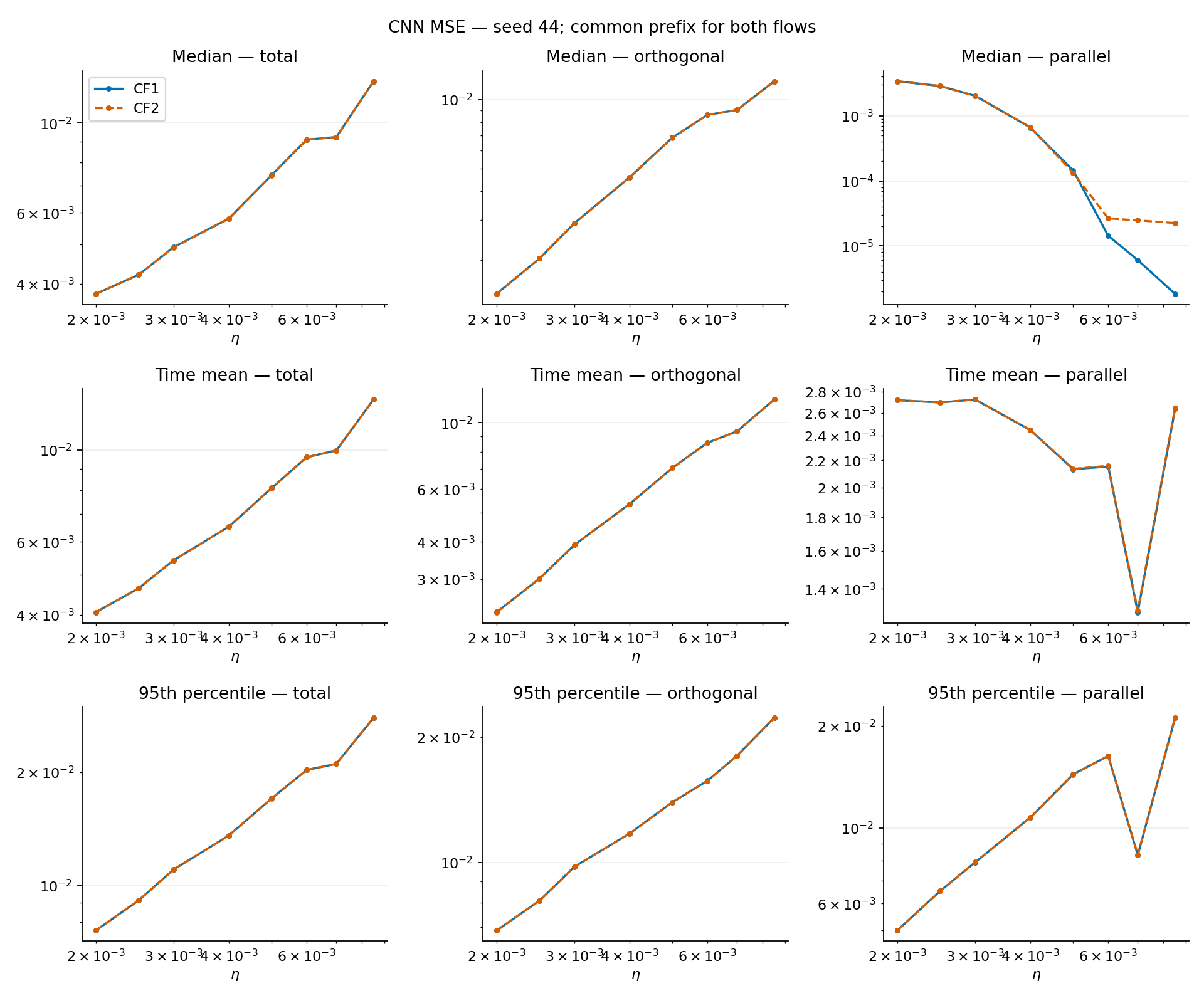}
    \caption{}
    \label{fig:centralflow}
\end{figure}
\autoref{fig:centralflow} shows that the distance between the GD trajectories and the central flows generally decreases, most clearly along the stable components shown in the second column. In contrast, the plots in the third column give a less clear picture of whether the trajectories approach one another along the unstable direction as $\eta$ tends to zero. The observed behavior varies with the metric used to measure the distance between paths, suggesting that the central flows may not capture some oscillations along the unstable directions. These observations support the theoretical result in \autoref{sec:approx} and suggest focusing on convergence along the stable components.
Additional details can be found at \autoref{ssec:expDet}.

\begin{acknowledgements}
    
\end{acknowledgements}
\begin{AI statement}
    
\end{AI statement}
\bibliography{biblio}{}
\bibliographystyle{plain}
\newpage
\section*{Appendix}\label{Appendix}
In this section we report the empirical results for ResNet MSE, ResNet CE and CNN CE. We also report all experimental choices used. 

\subsection{ResNet MSE}
\begin{figure}[h]
    \centering
    \includegraphics[width=0.5\linewidth]{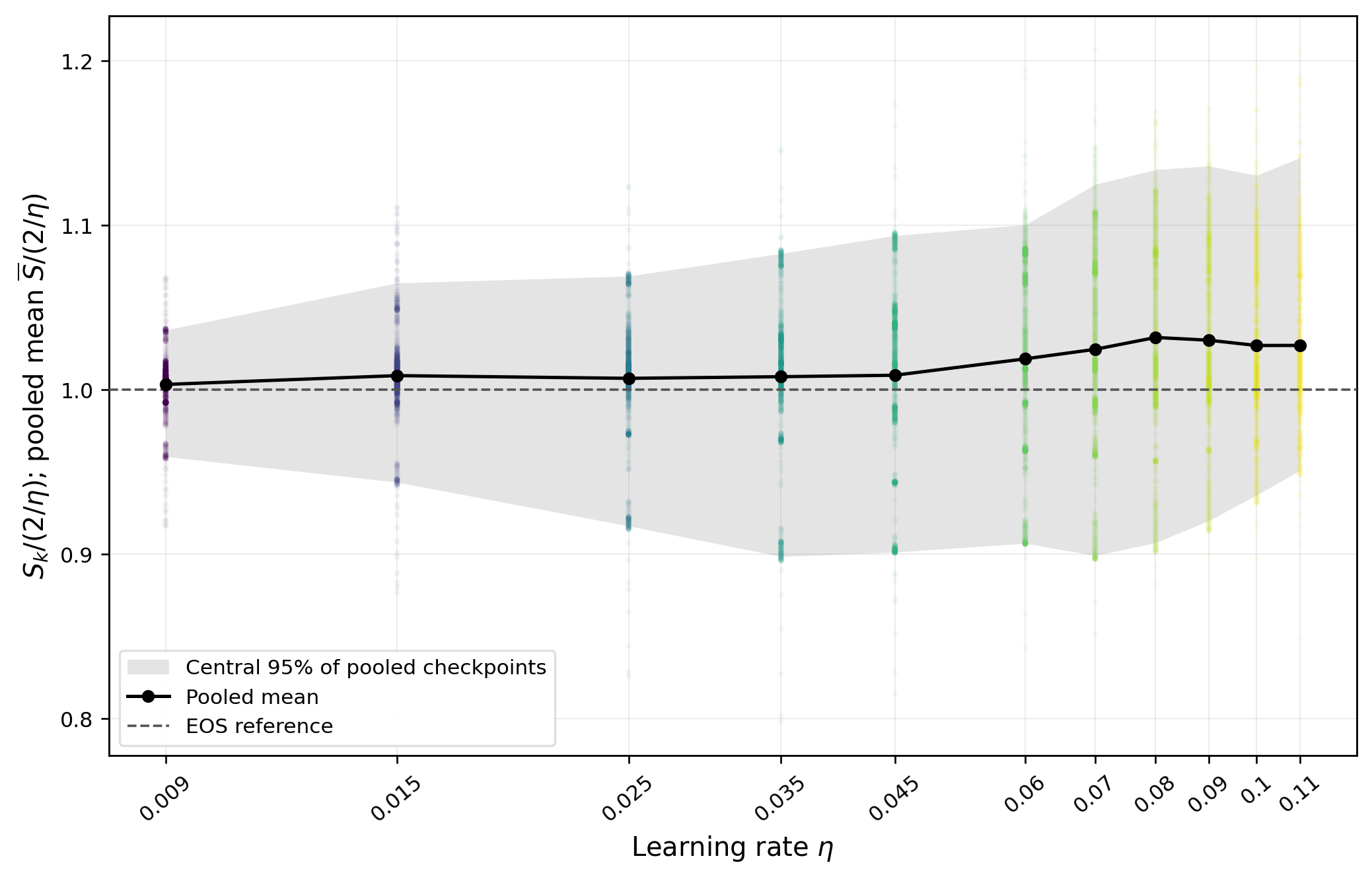}
    \caption{}
    \label{fig:sharpResMSE}
\end{figure}

Firstly, \autoref{fig:sharpResMSE} shows that the sharpness stabilization around the critical value $2/\eta$ occurs. 
Second, we investigate the conditions listed in \autoref{prop:UpperBound}. 

\begin{figure}[h]
  \begin{minipage}{0.24\textwidth}
    \centering
    \includegraphics[width=\linewidth]{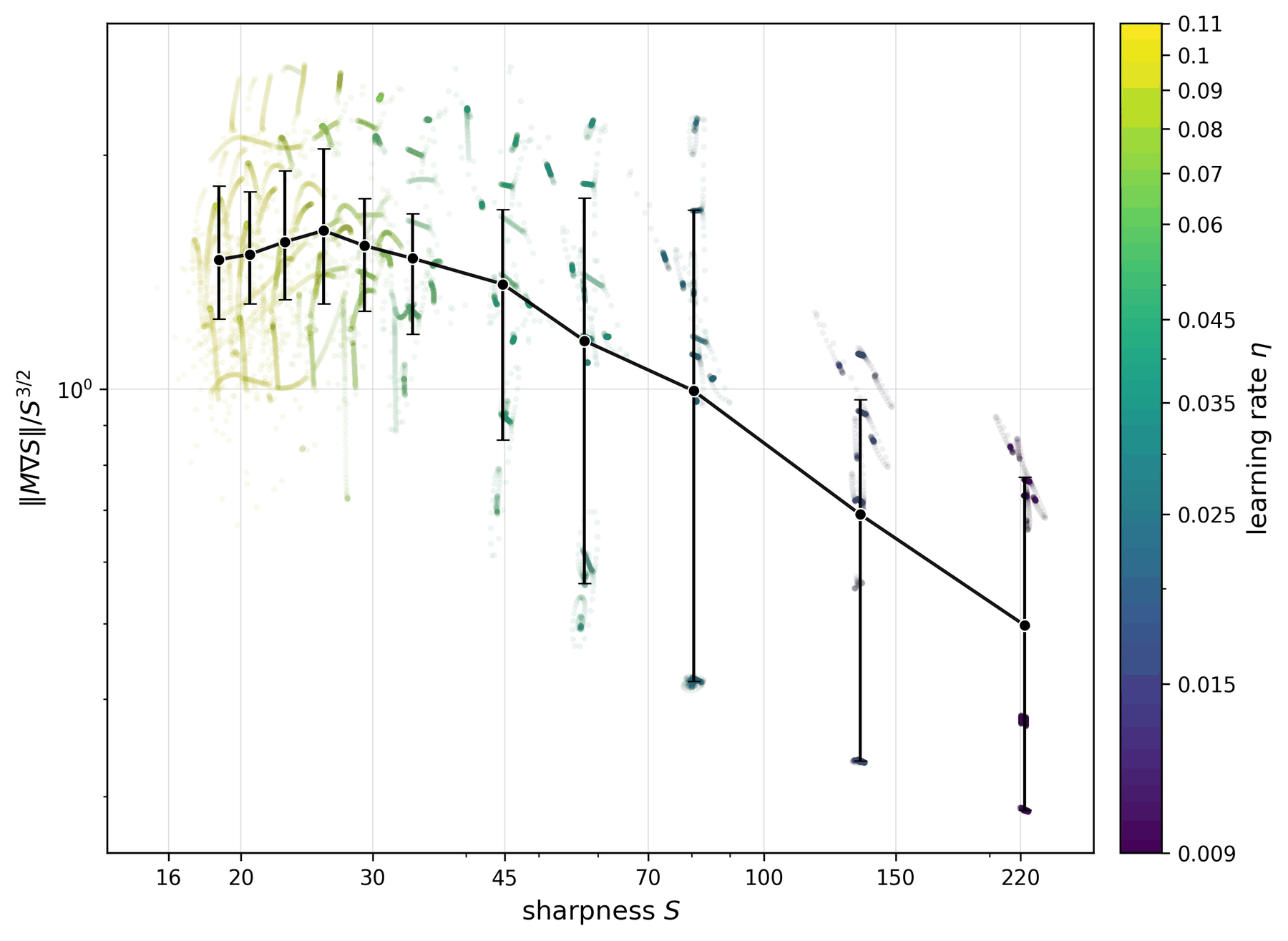}
    \caption*{\tiny{$\alpha_1<3/2$}}
    \label{fig:img1}
  \end{minipage}
  \hfill 
  \begin{minipage}{0.24\textwidth}
    \centering
    \includegraphics[width=\linewidth]{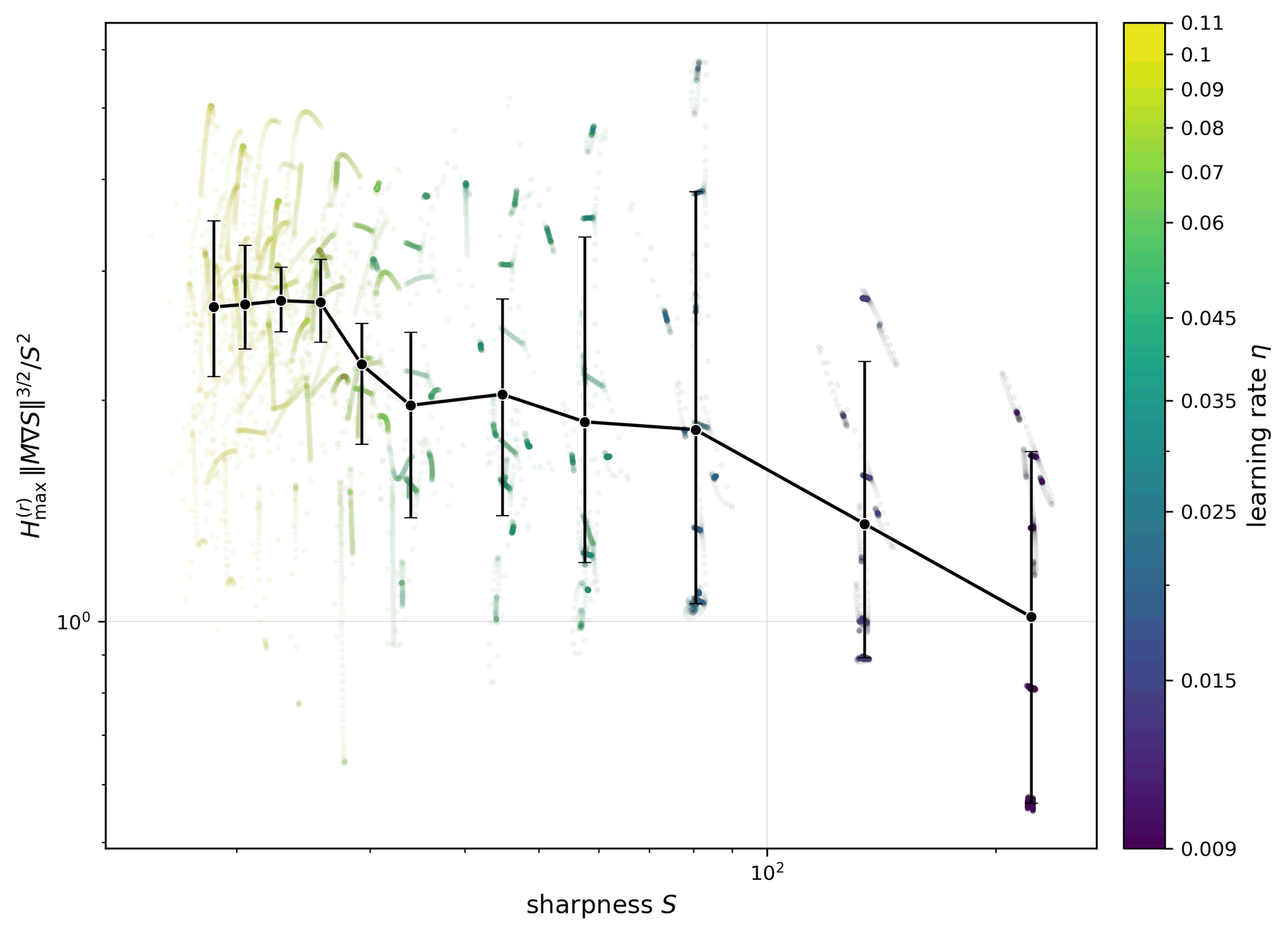}
    \caption*{\tiny{$\gamma<\frac{4-3\alpha_1}{2}$}}
    \label{fig:img2}
  \end{minipage}
  \hfill 
  \begin{minipage}{0.24\textwidth}
    \centering
    \includegraphics[width=\linewidth]{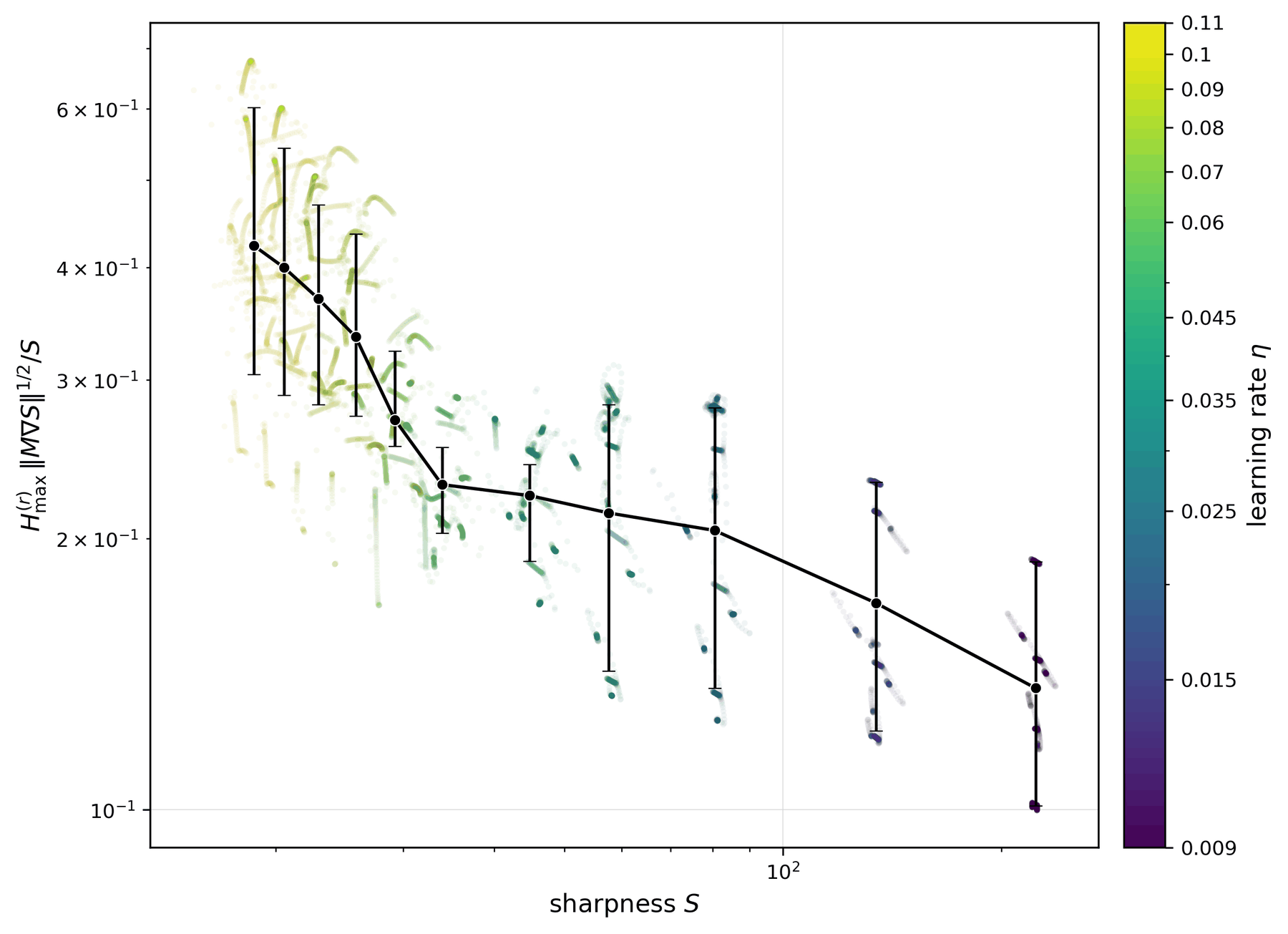}
    \caption*{\tiny{$\gamma<\frac{2-\alpha_1}{2}$}}
    \label{fig:img2}
  \end{minipage}
  \hfill 
  \begin{minipage}{0.24\textwidth}
    \centering
    \includegraphics[width=\linewidth]{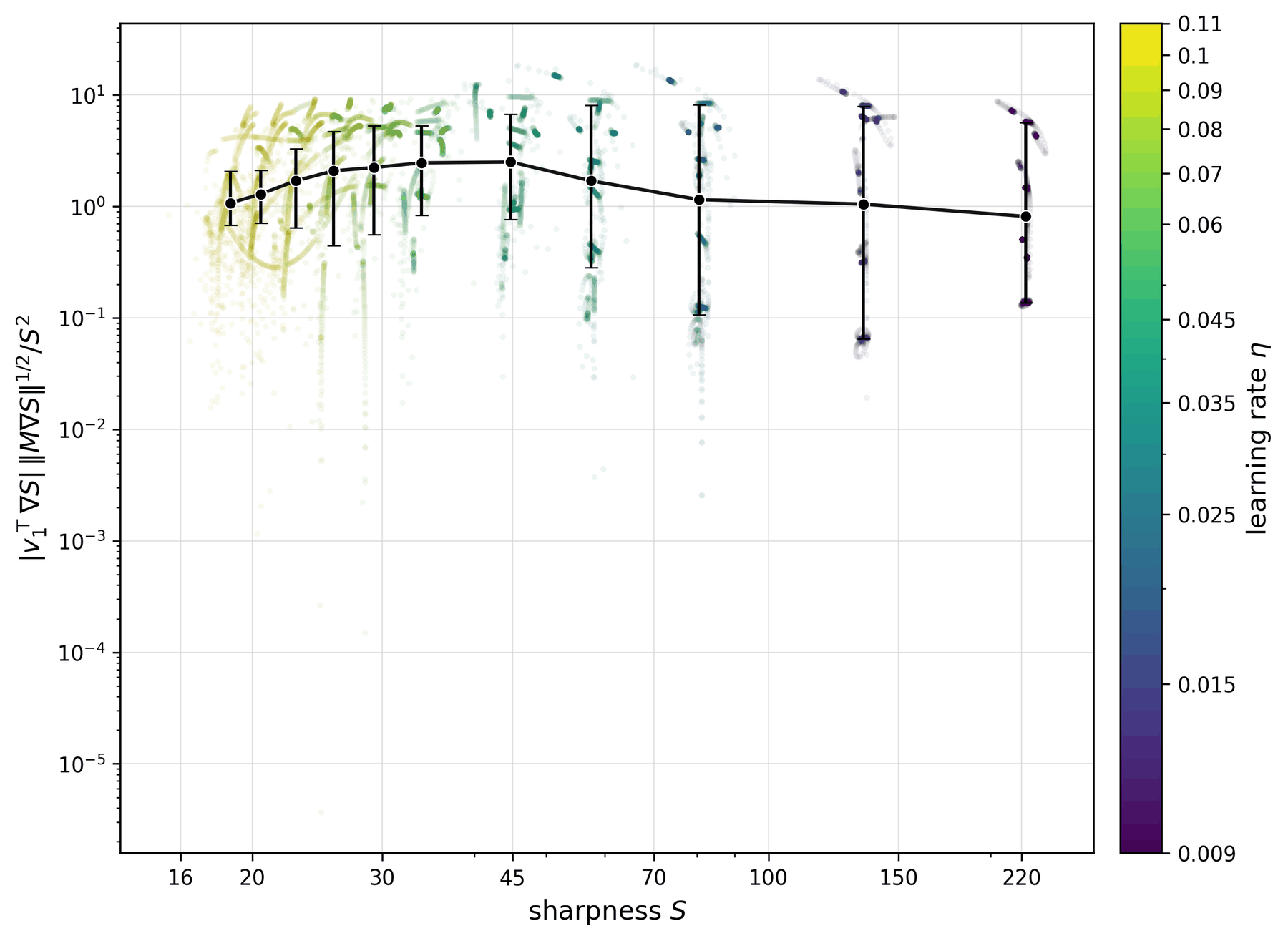}
    \caption*{\tiny{$\alpha_2< \frac{4-\alpha_1}{2}$}}
    \label{fig:img2}
  \end{minipage}
\end{figure}

\begin{figure}[h]
  \begin{minipage}{0.24\textwidth}
    \centering
    \includegraphics[width=\linewidth]{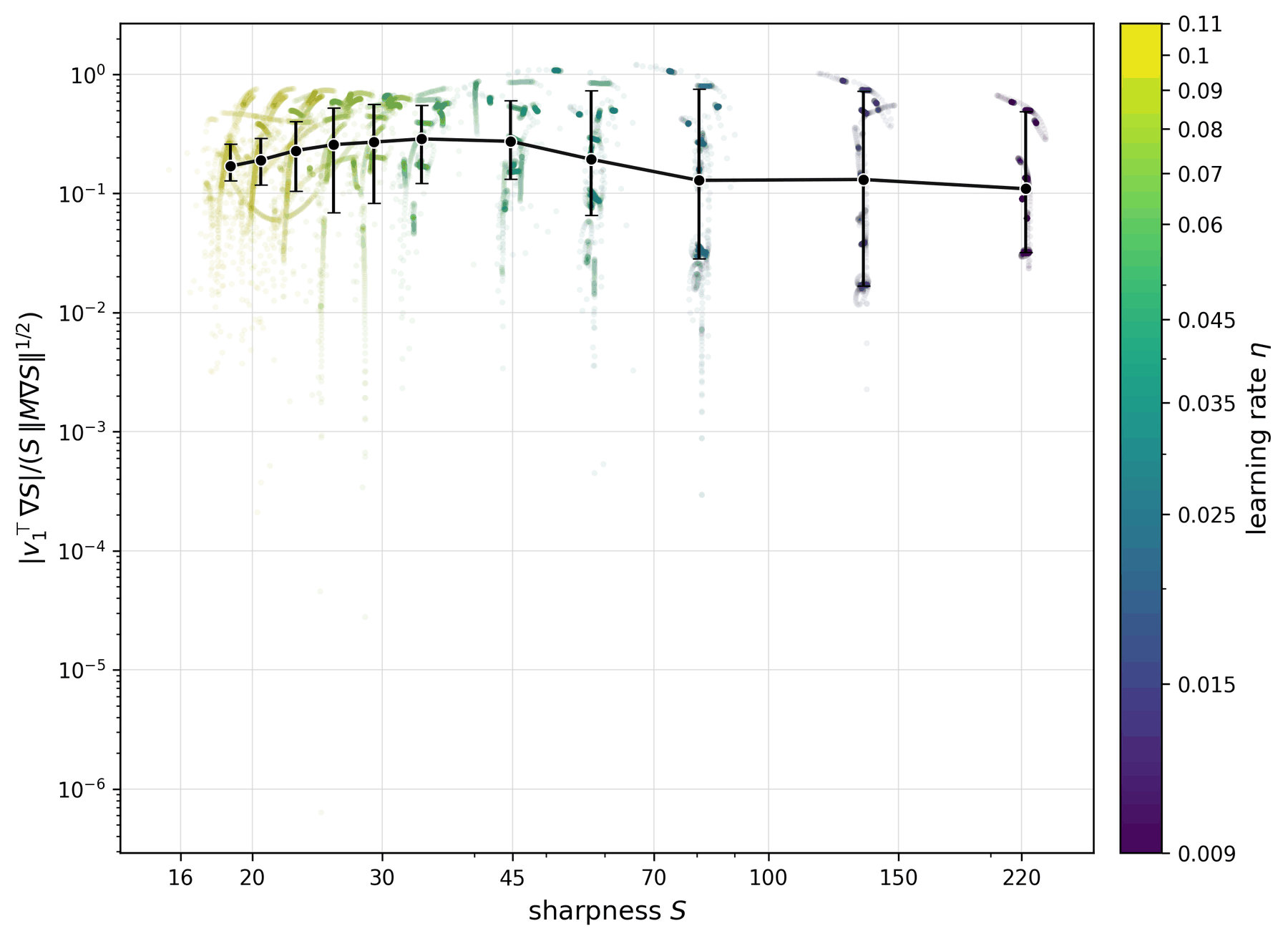}
    \caption*{\tiny{$\alpha_2<\frac{2+\alpha_1}{2}$}}
    \label{fig:img1}
  \end{minipage}
  \hfill 
  \begin{minipage}{0.24\textwidth}
    \centering
    \includegraphics[width=\linewidth]{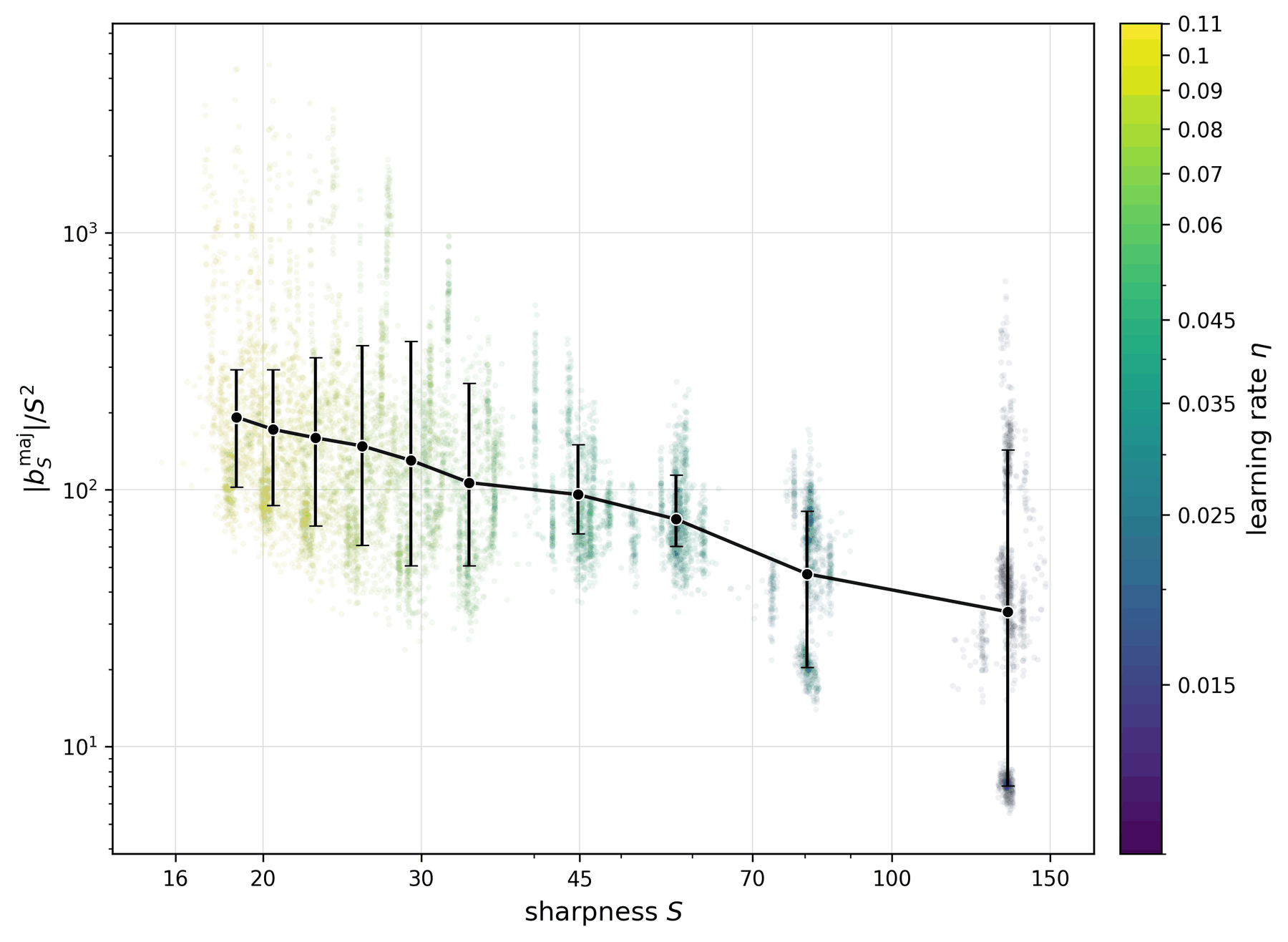}
    \caption*{\tiny{$\beta<2$}}
    \label{fig:img2}
  \end{minipage}
  \hfill 
  \begin{minipage}{0.24\textwidth}
    \centering
    \includegraphics[width=\linewidth]{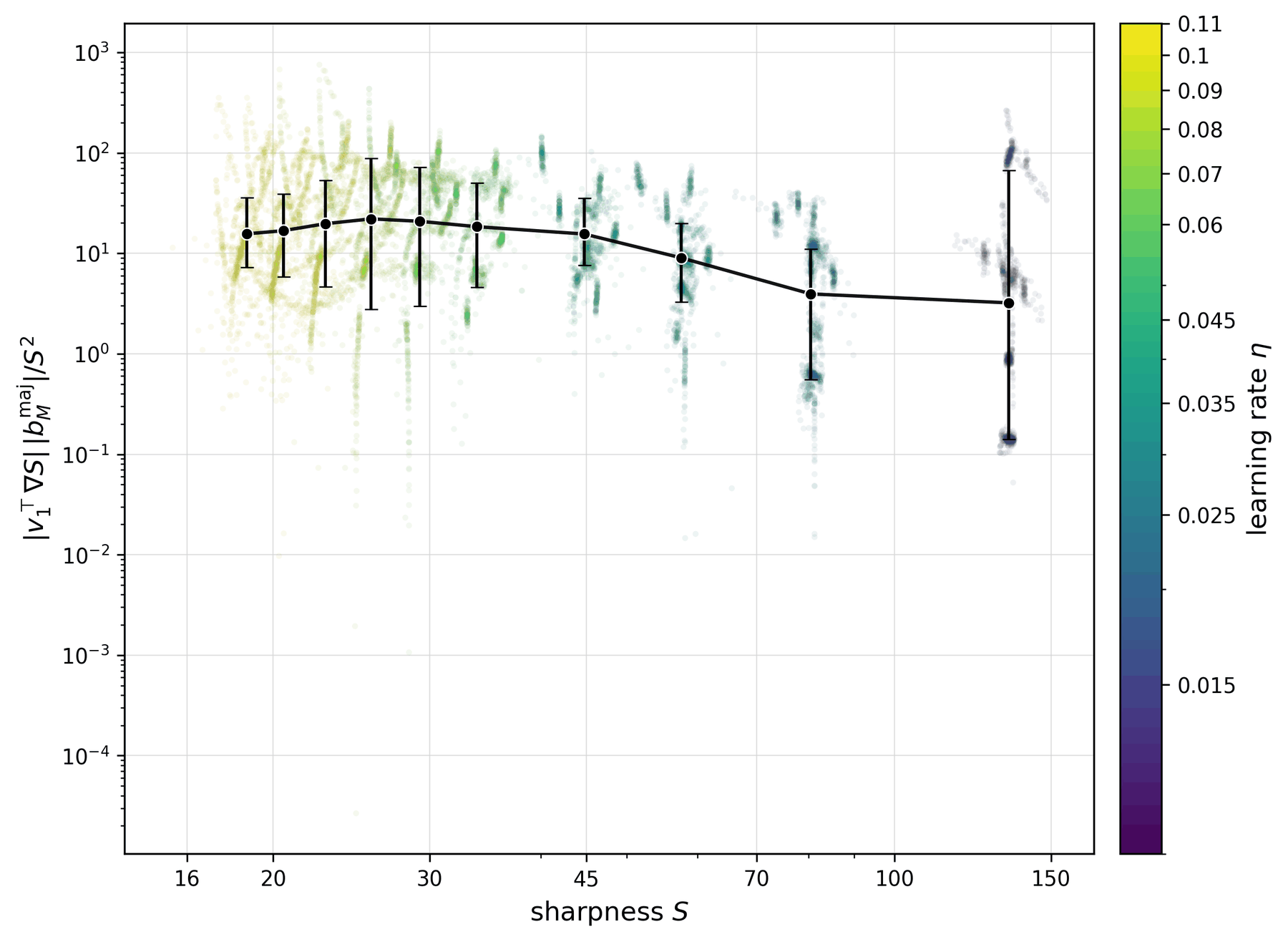}
    \caption*{\tiny{$\alpha_2+\sigma<2$}}
    \label{fig:img2}
  \end{minipage}
  \hfill 
  \begin{minipage}{0.24\textwidth}
    \centering
    \includegraphics[width=\linewidth]{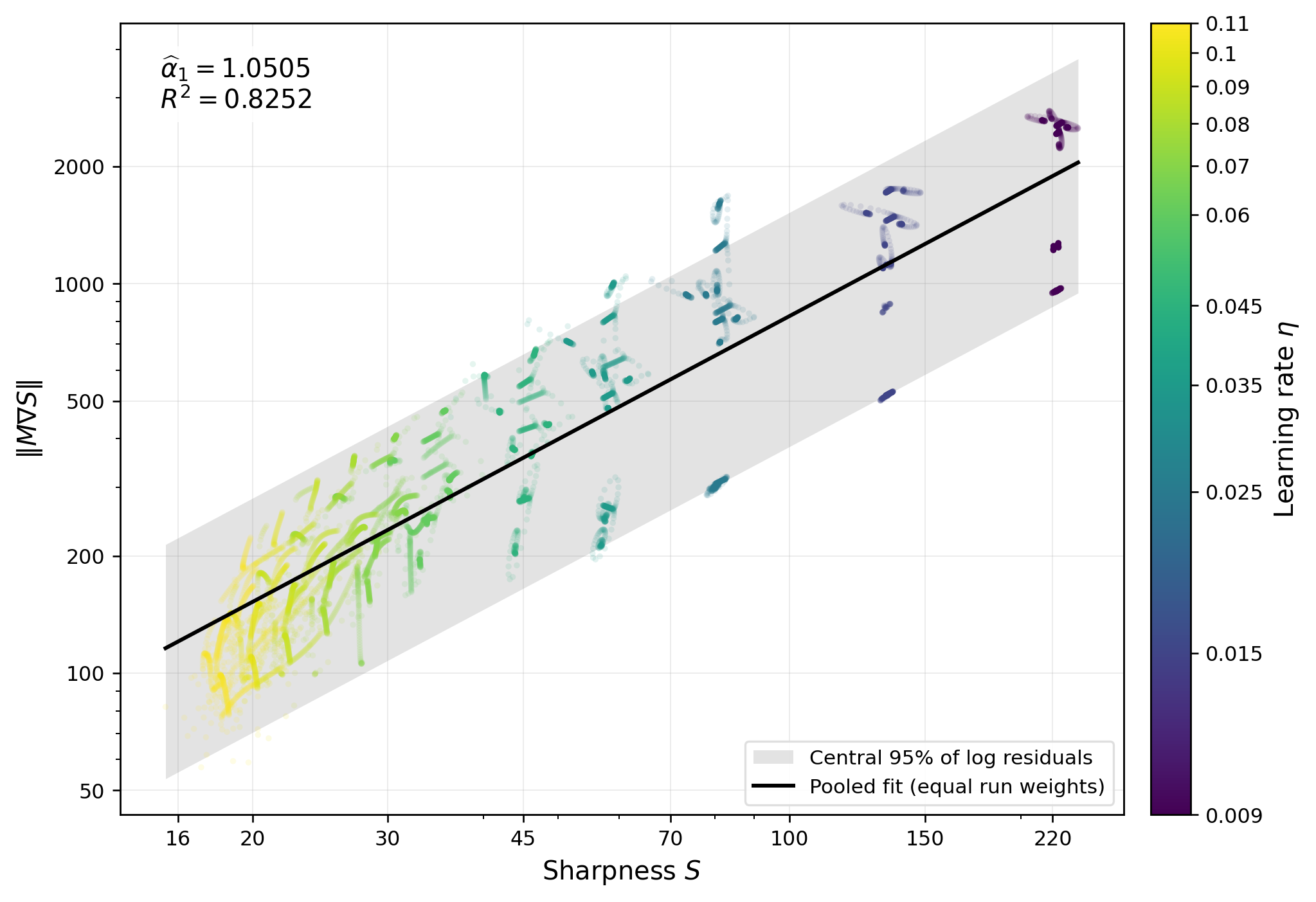}
    \caption*{\tiny{$|M\nabla S|\approx S^{\alpha_1}$}}
    \label{fig:img2}
  \end{minipage}
\end{figure}

Now, we focus on the constraints reported at \autoref{thm:averaging}.
\begin{figure}[h]
  \begin{minipage}{0.24\textwidth}
    \centering
    \includegraphics[width=\linewidth]{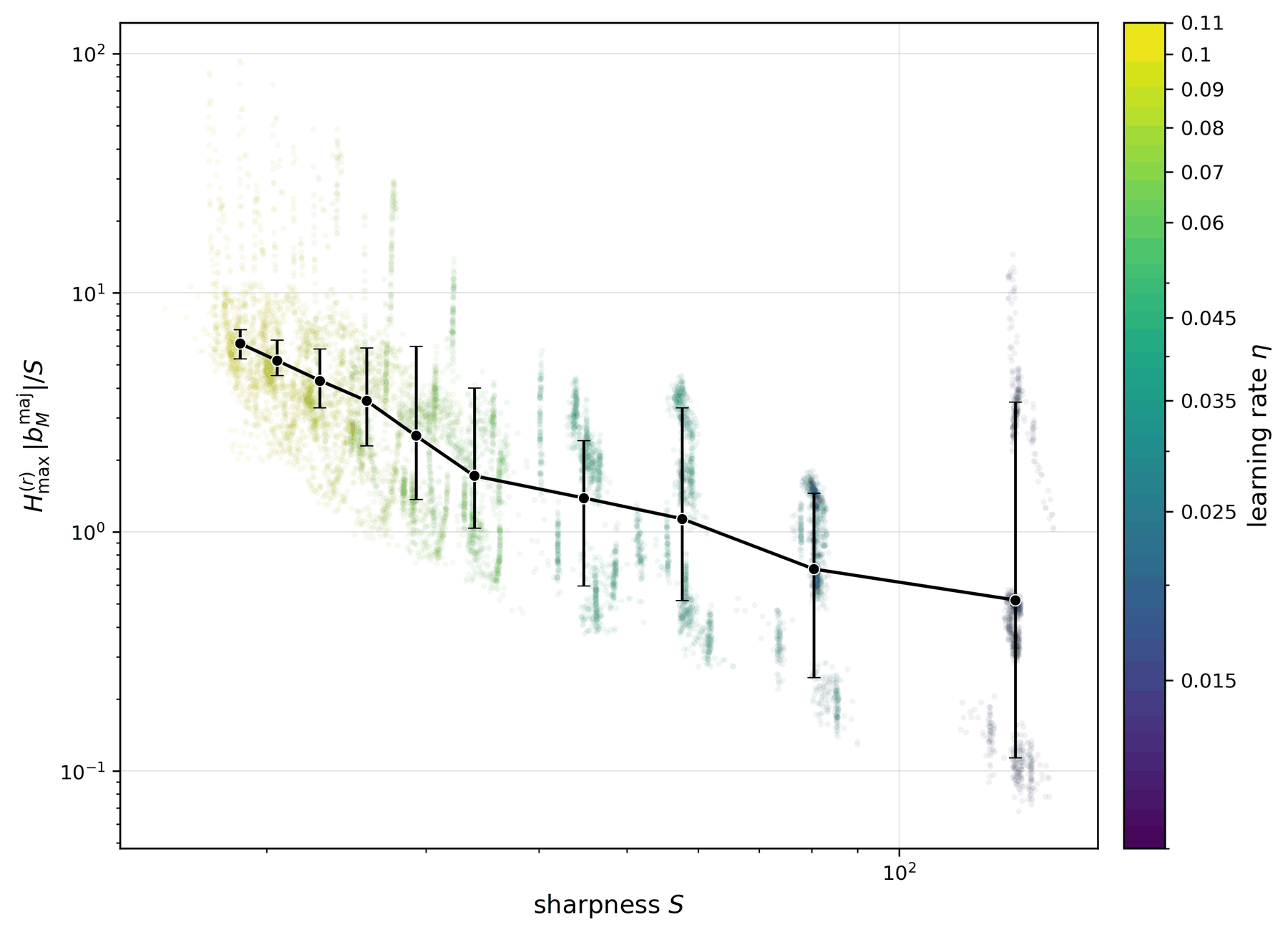}
    \caption*{\tiny{$\gamma+\sigma<1$}}
    \label{fig:img1}
  \end{minipage}
  \hfill 
  \begin{minipage}{0.24\textwidth}
    \centering
    \includegraphics[width=\linewidth]{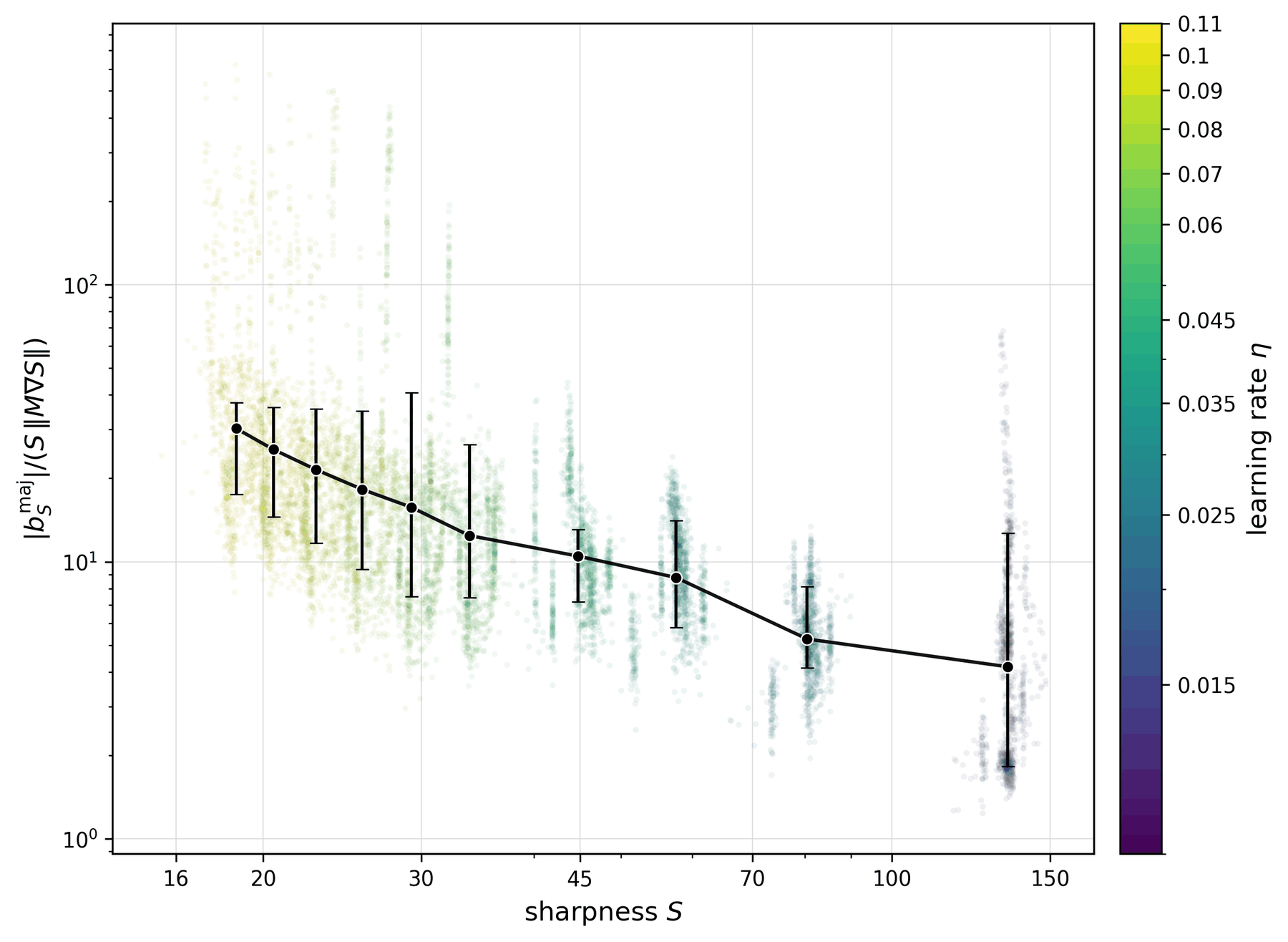}
    \caption*{\tiny{$\beta<1+\alpha_1$}}
    \label{fig:img2}
  \end{minipage}
  \hfill 
  \begin{minipage}{0.24\textwidth}
    \centering
    \includegraphics[width=\linewidth]{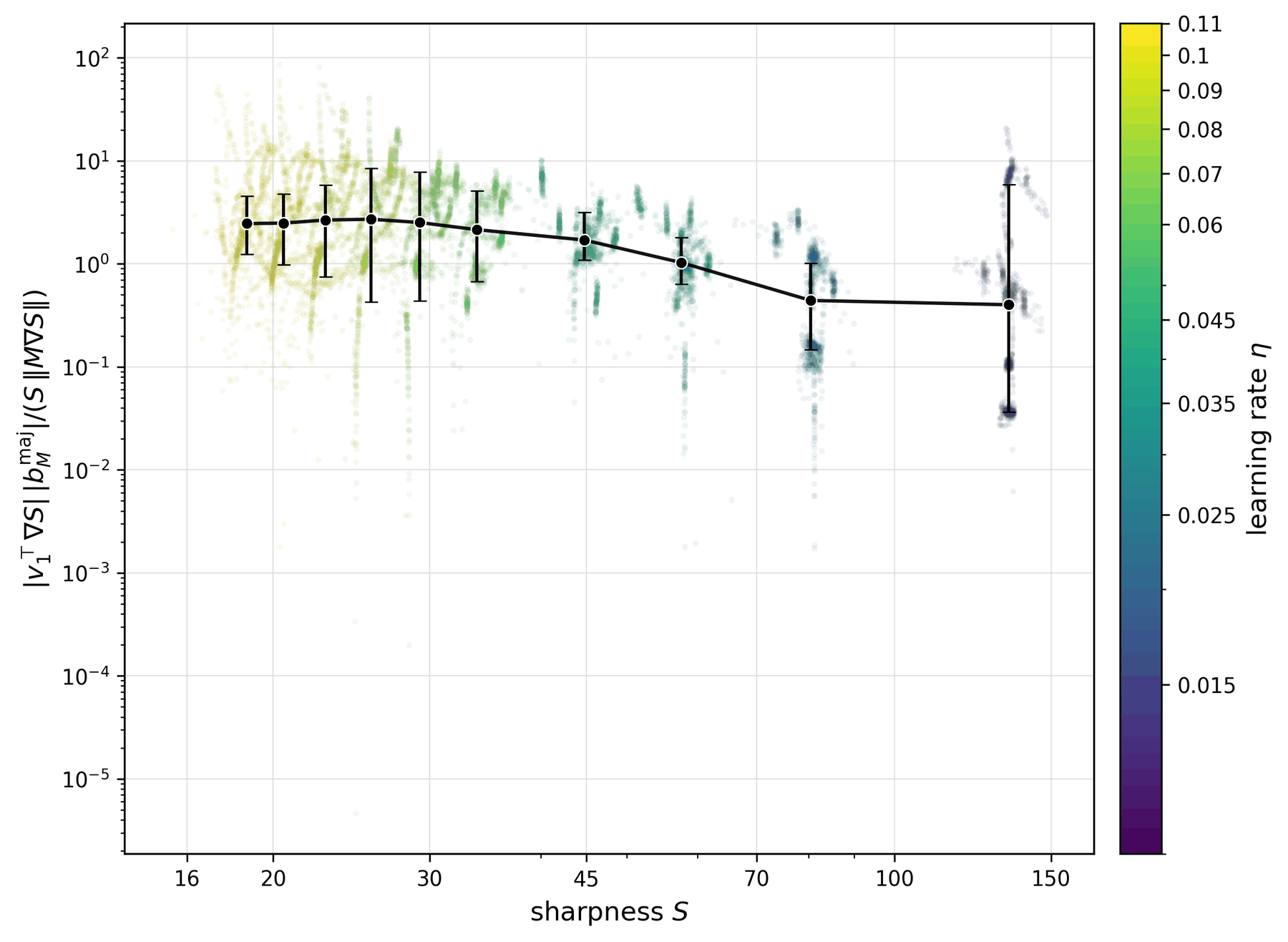}
    \caption*{\tiny{$\begin{aligned}\alpha_2+&\sigma<\\&1+\alpha_1\end{aligned}$}}
    \label{fig:img2}
  \end{minipage}
  \hfill 
  \begin{minipage}{0.24\textwidth}
    \centering
    \includegraphics[width=\linewidth]{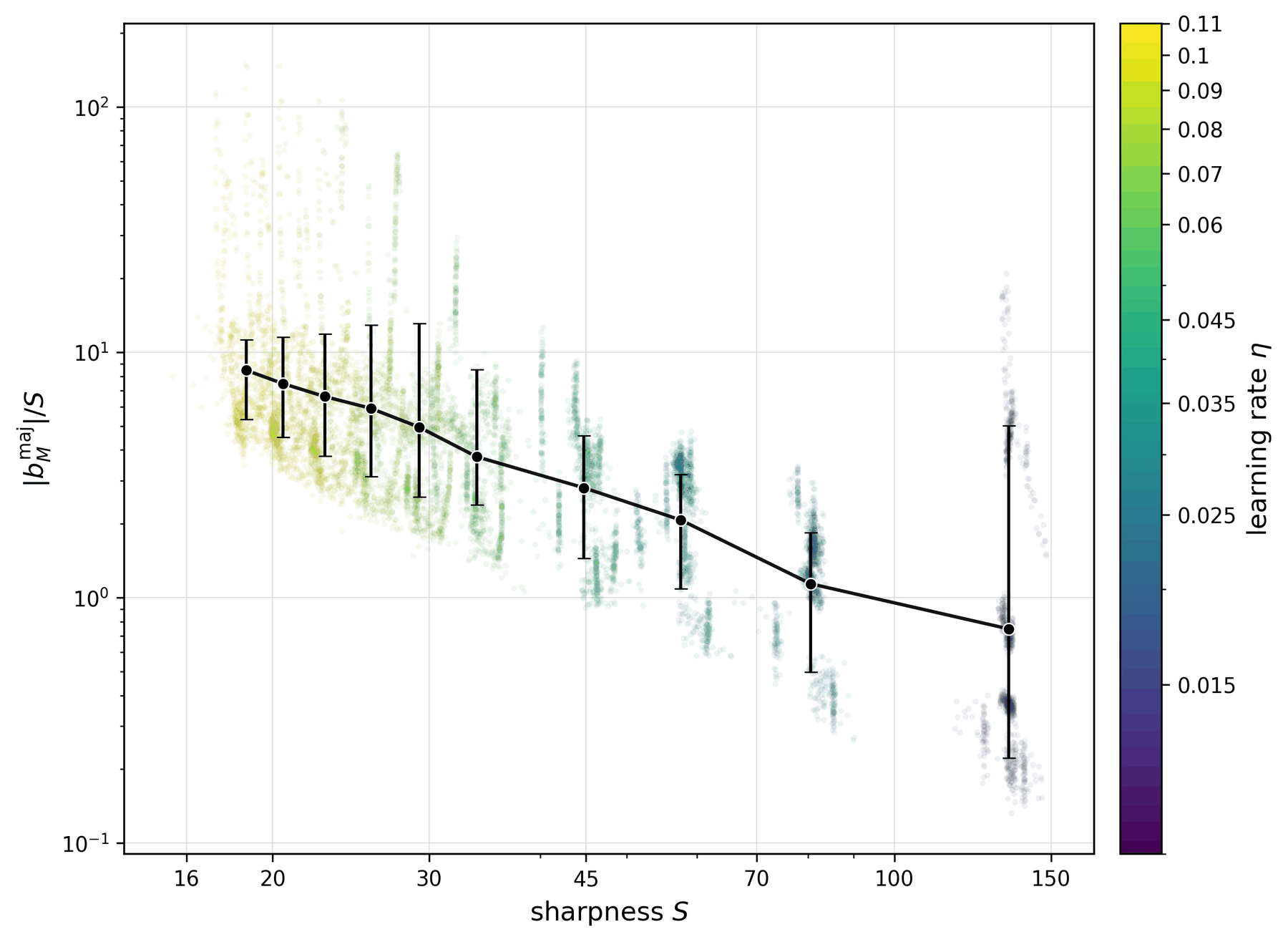}
    \caption*{\tiny{$\sigma <1$}}
    \label{fig:img2}
  \end{minipage}
\end{figure}
\newpage
At last, we report some empirical result investigating the distance between the central flow identified at \autoref{thm:averaging}, denoted by CF1 in the upcoming plots, and the GD evolution. The plots will report also CF2, the central flow derived at \cite{cohenunderstanding}.

\begin{figure}[h]
    \centering
    \includegraphics[width=0.75\linewidth]{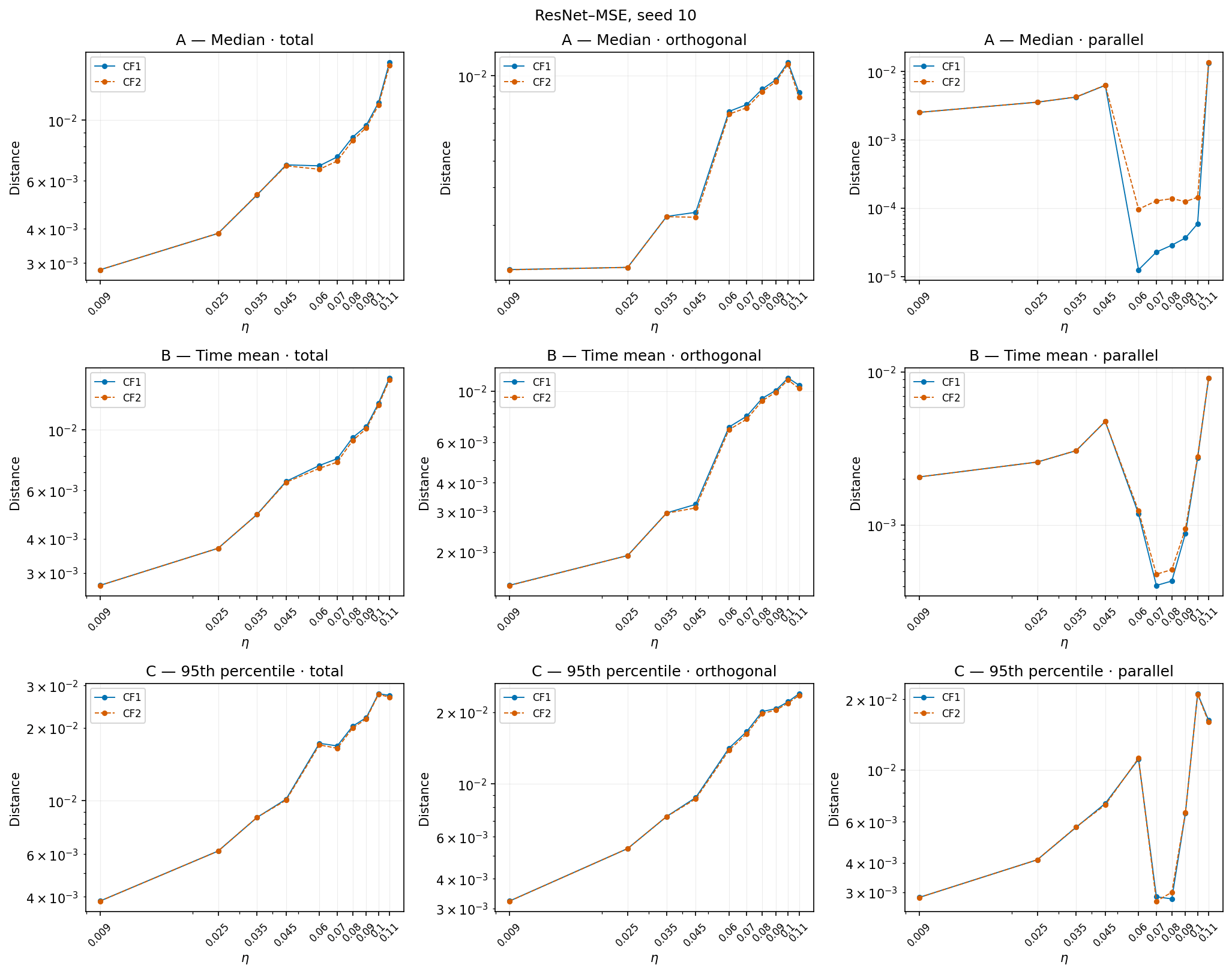}
    \caption{}
    \label{fig:centralflowResMSE}
\end{figure}
\subsection{ResNet CE}
\begin{figure}[h]
    \centering
    \includegraphics[width=0.5\linewidth]{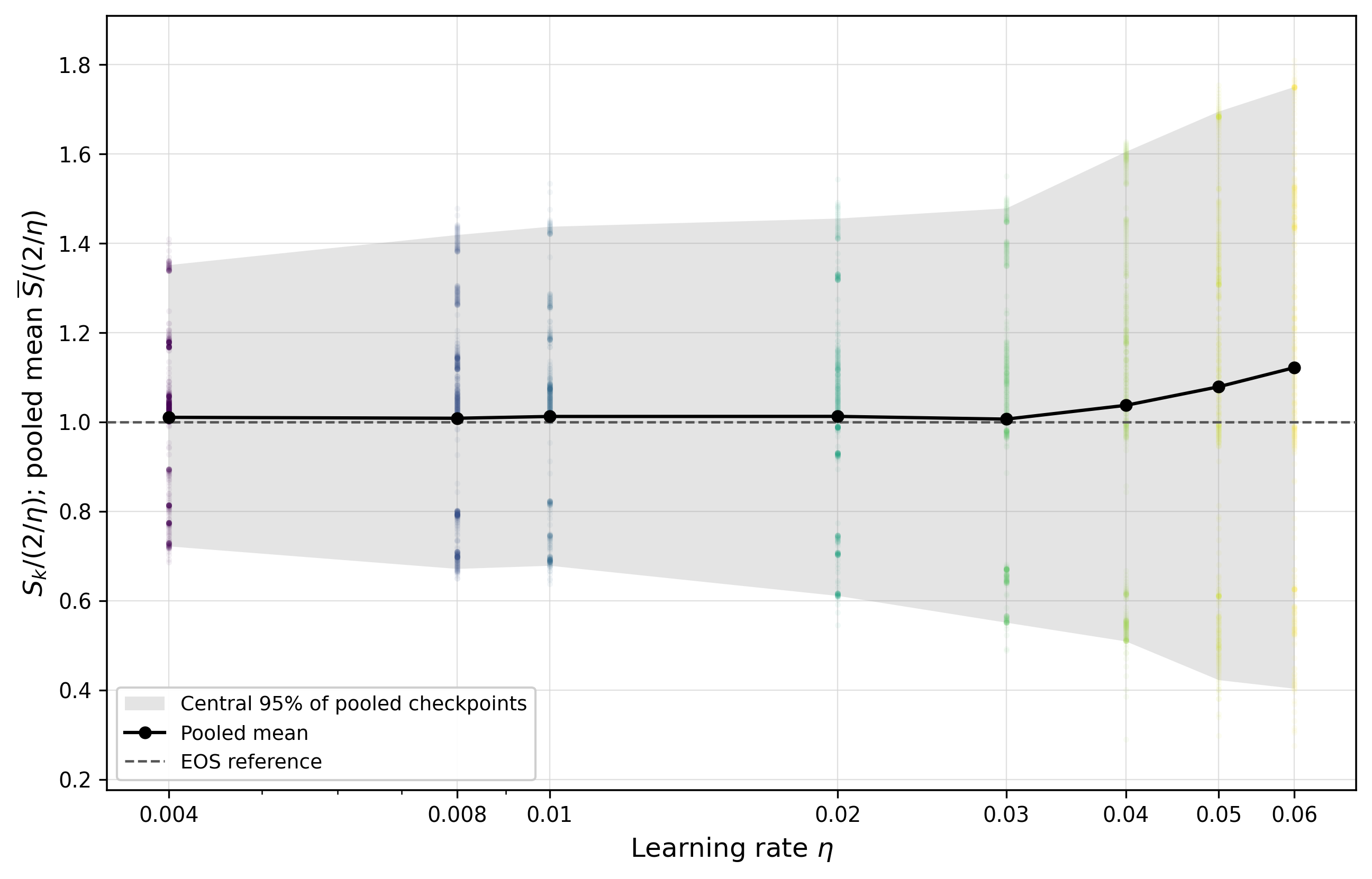}
    \caption{}
    \label{fig:sharpResCE}
\end{figure}

Firstly, \autoref{fig:sharpResCE} shows that the sharpness stabilization around the critical value $2/\eta$ occurs. 
Second, we investigate the conditions listed in \autoref{prop:UpperBound}. 

\begin{figure}[h]
  \begin{minipage}{0.24\textwidth}
    \centering
    \includegraphics[width=\linewidth]{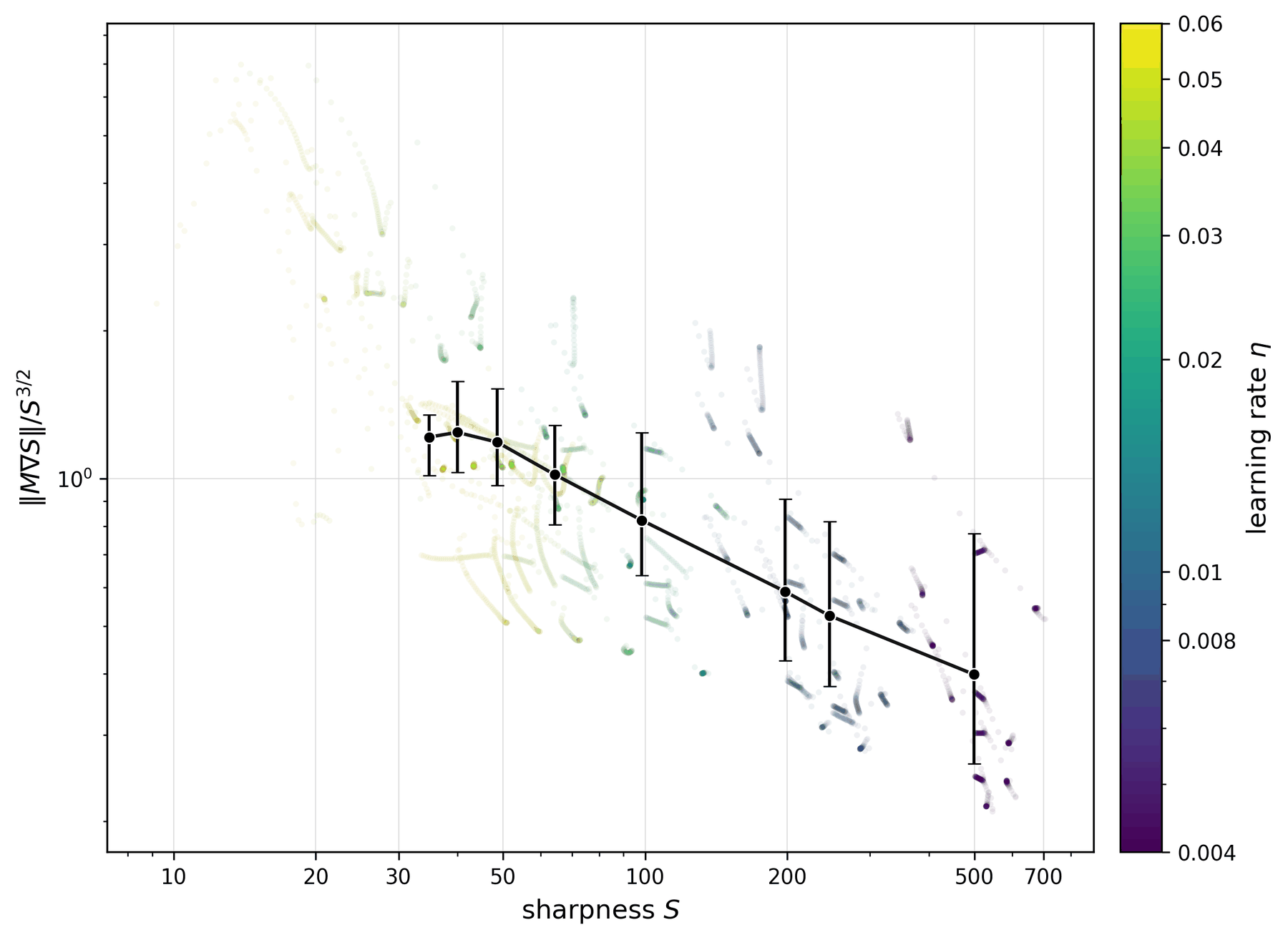}
    \caption*{\tiny{$\alpha_1<3/2$}}
    \label{fig:img1}
  \end{minipage}
  \hfill 
  \begin{minipage}{0.24\textwidth}
    \centering
    \includegraphics[width=\linewidth]{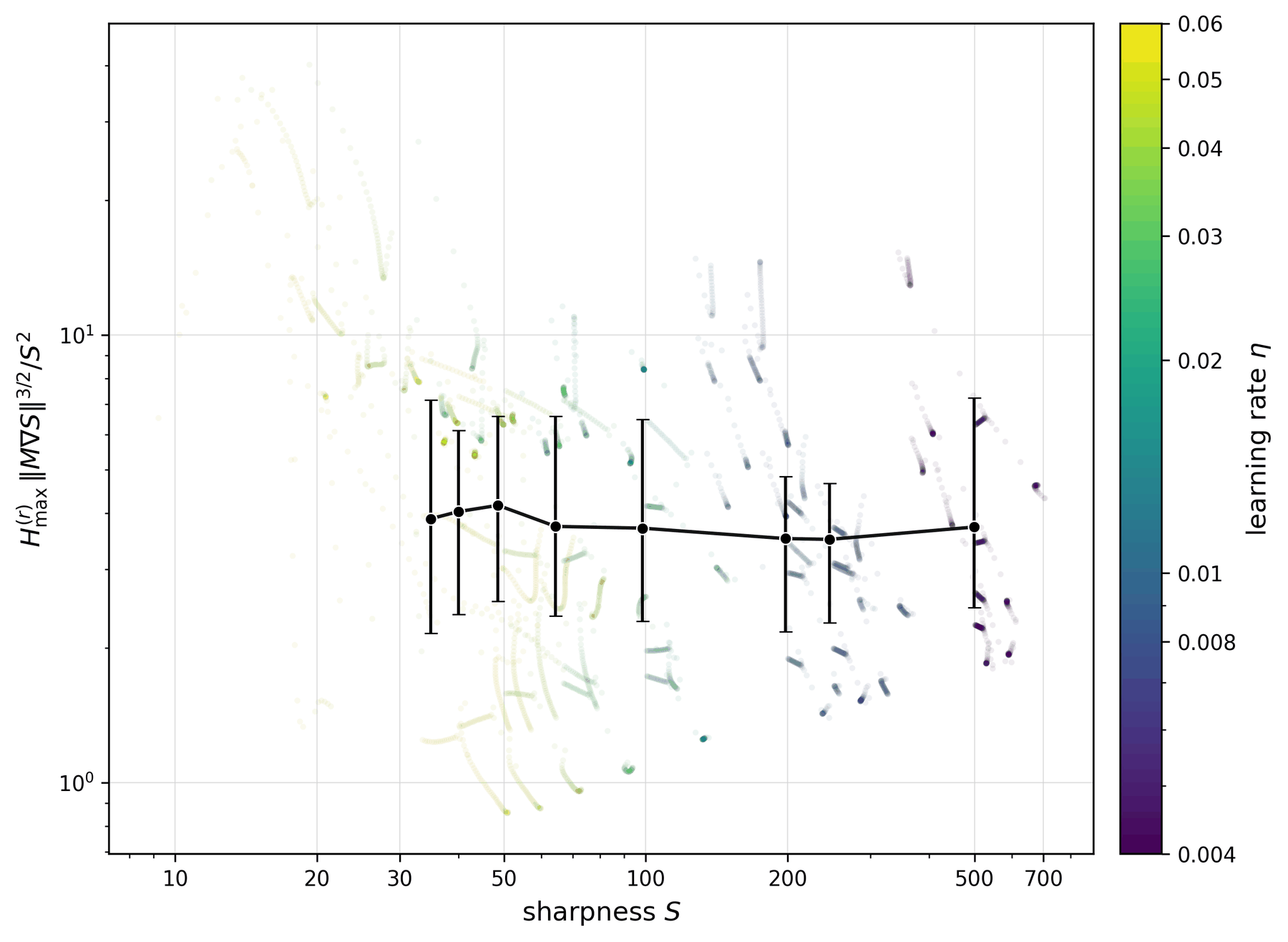}
    \caption*{\tiny{$\gamma<\frac{4-3\alpha_1}{2}$}}
    \label{fig:img2}
  \end{minipage}
  \hfill 
  \begin{minipage}{0.24\textwidth}
    \centering
    \includegraphics[width=\linewidth]{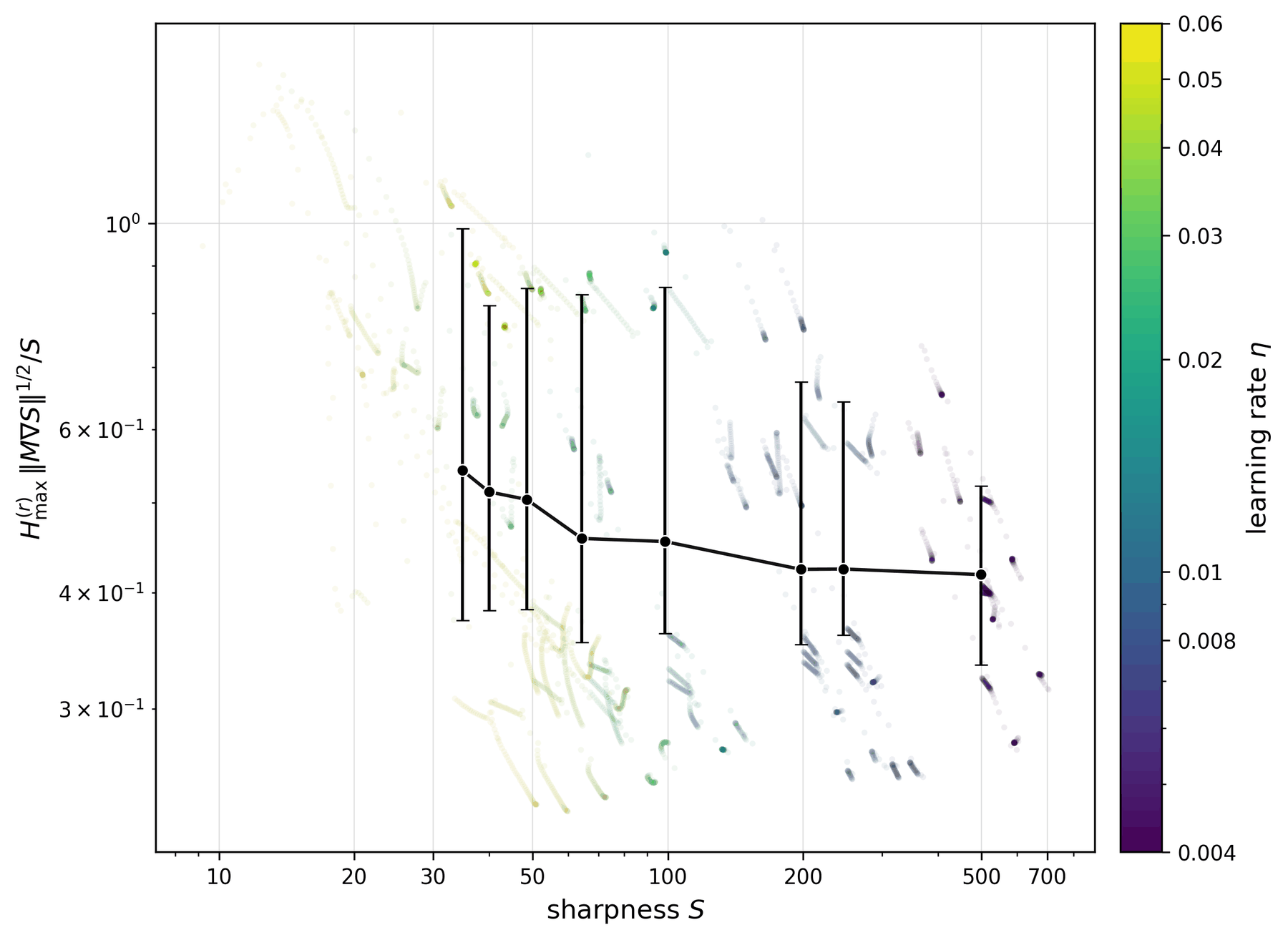}
    \caption*{\tiny{$\gamma<\frac{2-\alpha_1}{2}$}}
    \label{fig:img2}
  \end{minipage}
  \hfill 
  \begin{minipage}{0.24\textwidth}
    \centering
    \includegraphics[width=\linewidth]{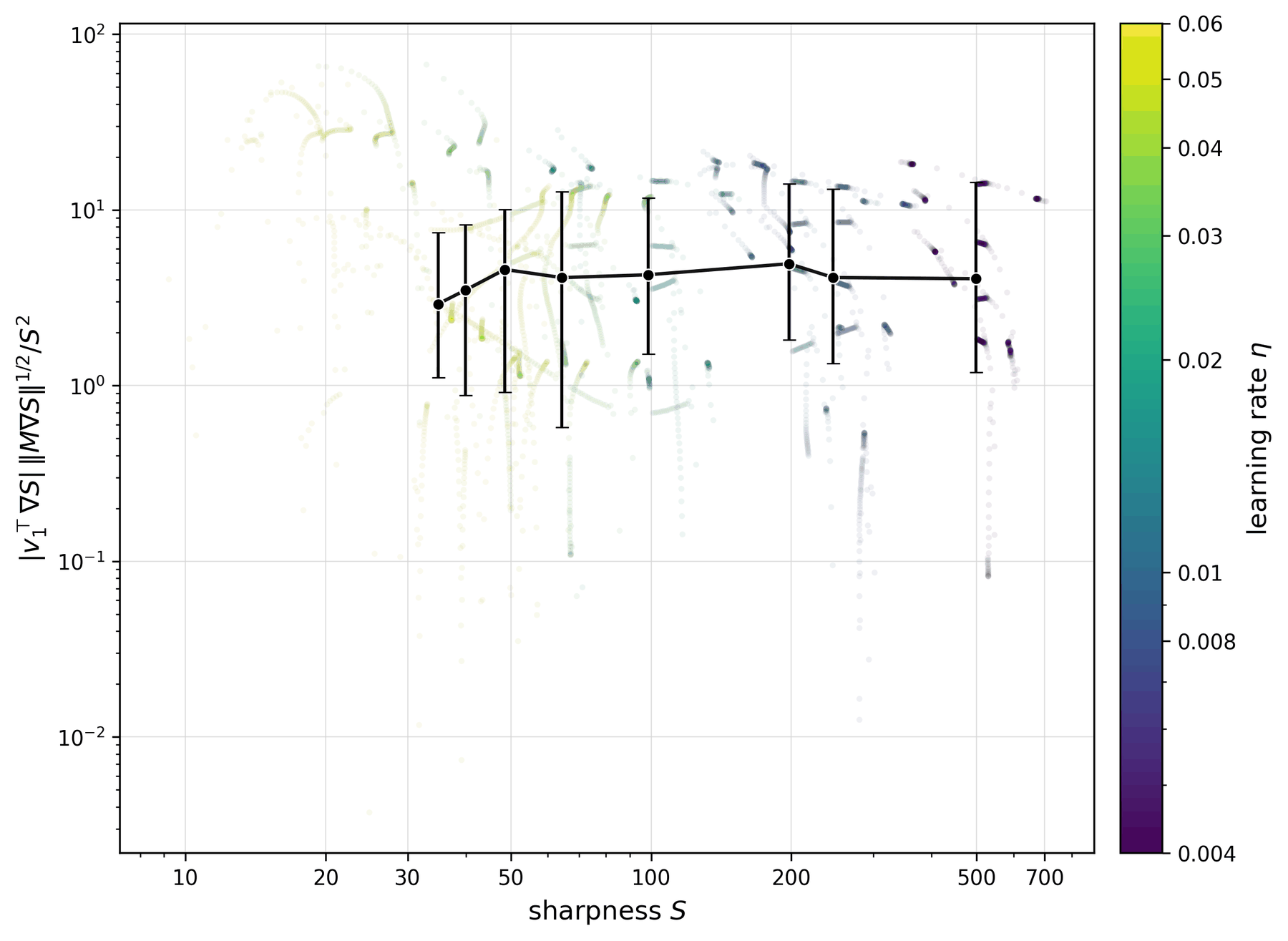}
    \caption*{\tiny{$\alpha_2< \frac{4-\alpha_1}{2}$}}
    \label{fig:img2}
  \end{minipage}
\end{figure}

\begin{figure}[h]
  \begin{minipage}{0.24\textwidth}
    \centering
    \includegraphics[width=\linewidth]{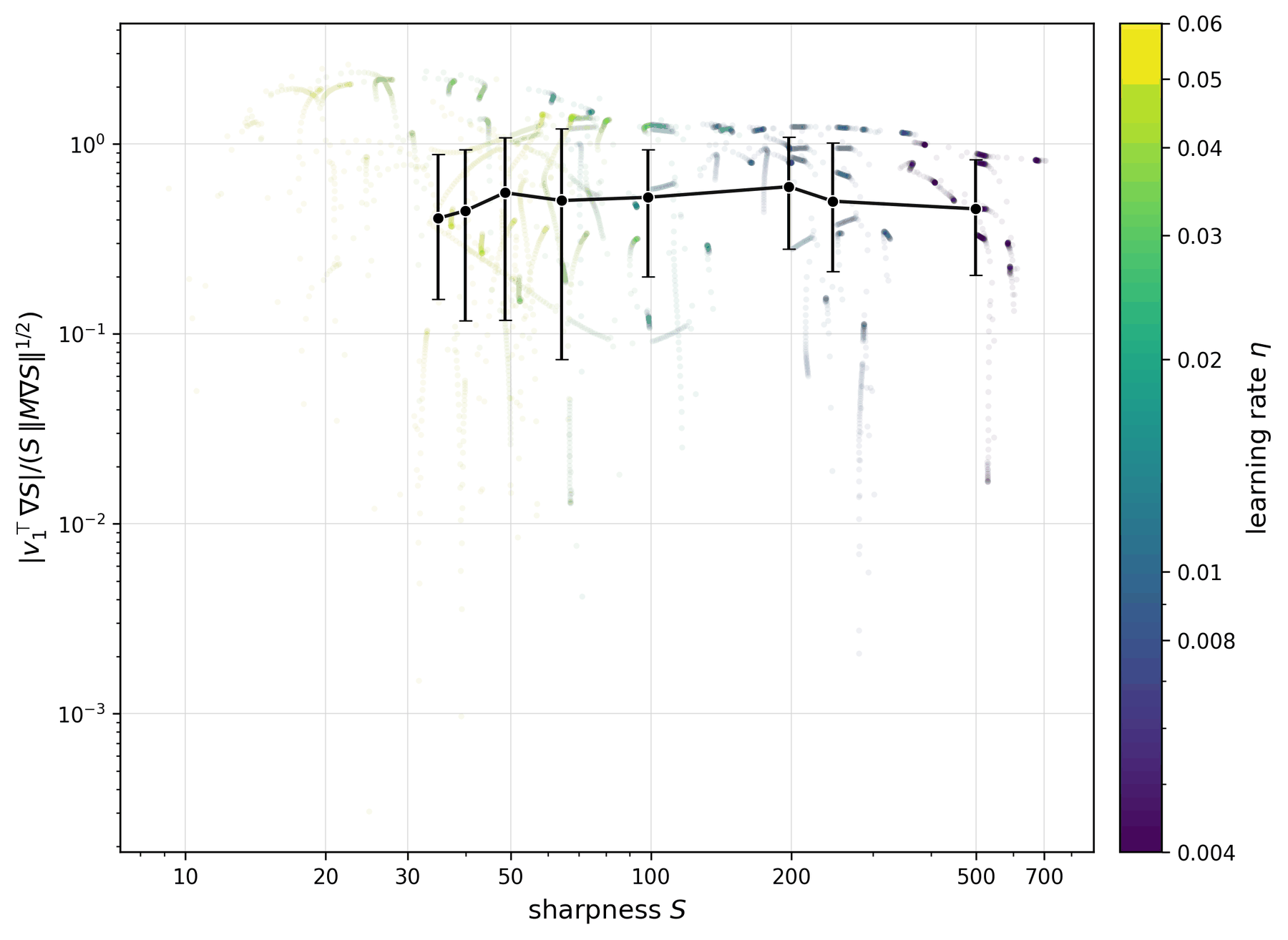}
    \caption*{\tiny{$\alpha_2<\frac{2+\alpha_1}{2}$}}
    \label{fig:img1}
  \end{minipage}
  \hfill 
  \begin{minipage}{0.24\textwidth}
    \centering
    \includegraphics[width=\linewidth]{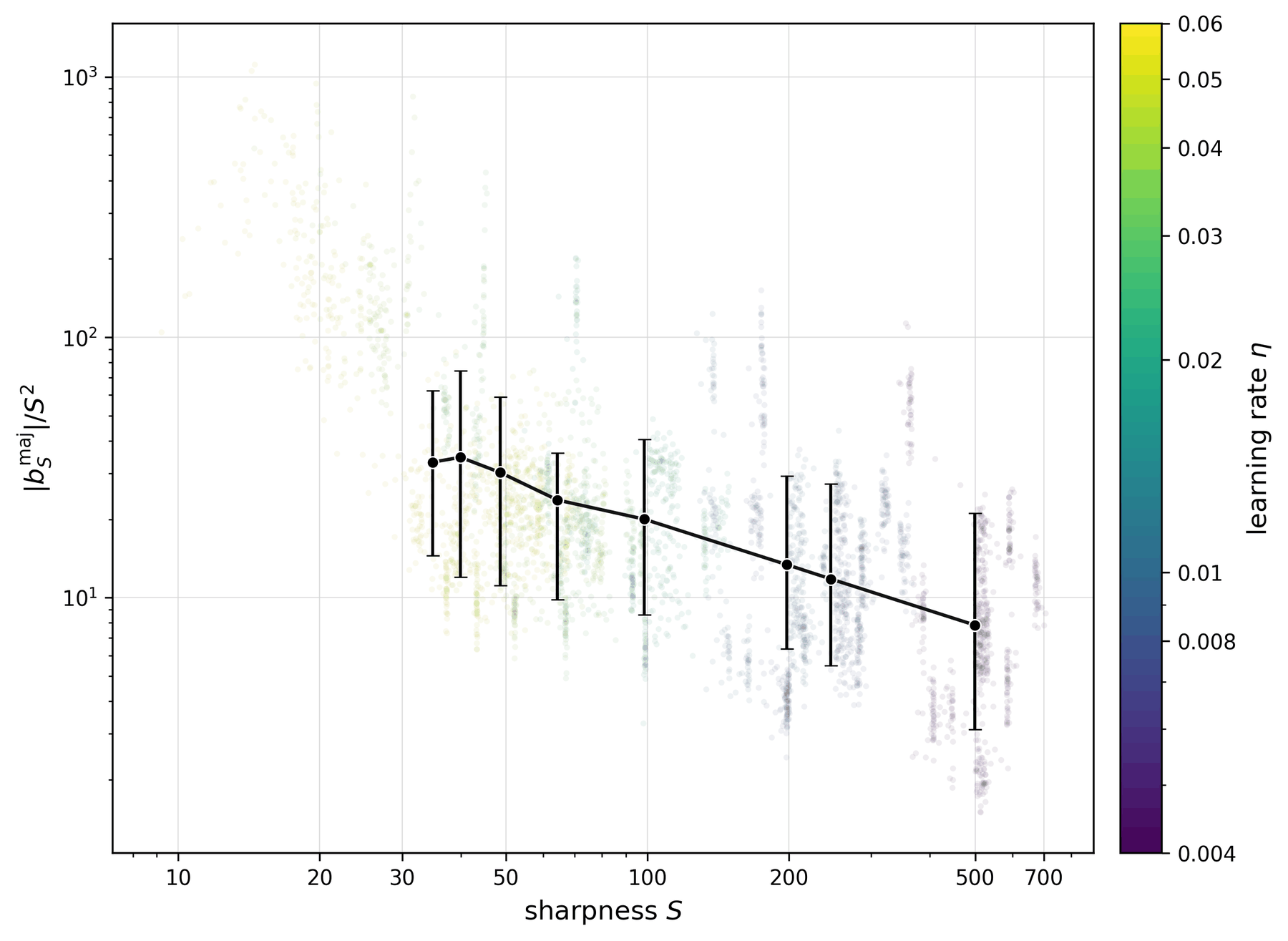}
    \caption*{\tiny{$\beta<2$}}
    \label{fig:img2}
  \end{minipage}
  \hfill 
  \begin{minipage}{0.24\textwidth}
    \centering
    \includegraphics[width=\linewidth]{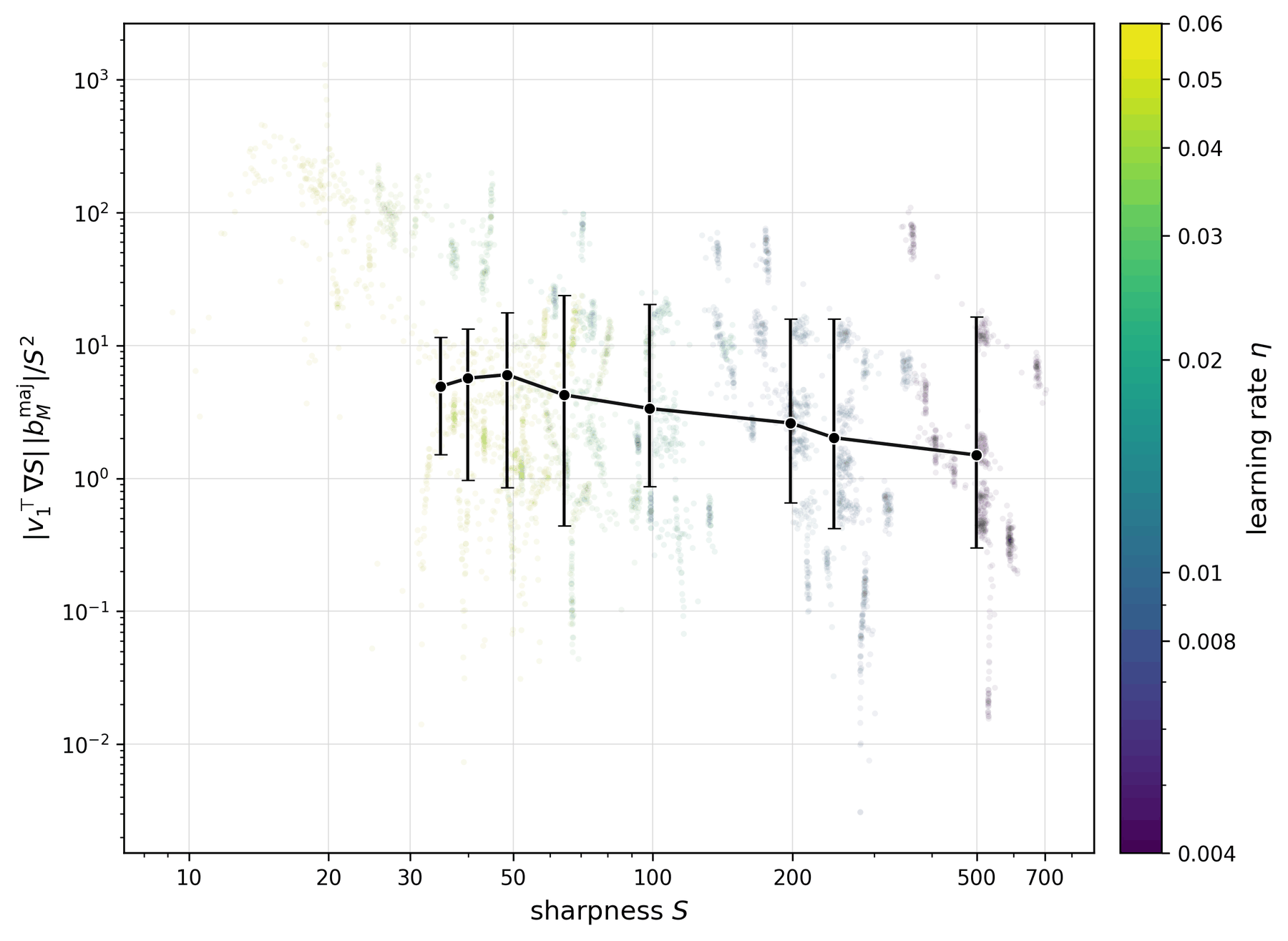}
    \caption*{\tiny{$\alpha_2+\sigma<2$}}
    \label{fig:img2}
  \end{minipage}
  \hfill 
  \begin{minipage}{0.24\textwidth}
    \centering
    \includegraphics[width=\linewidth]{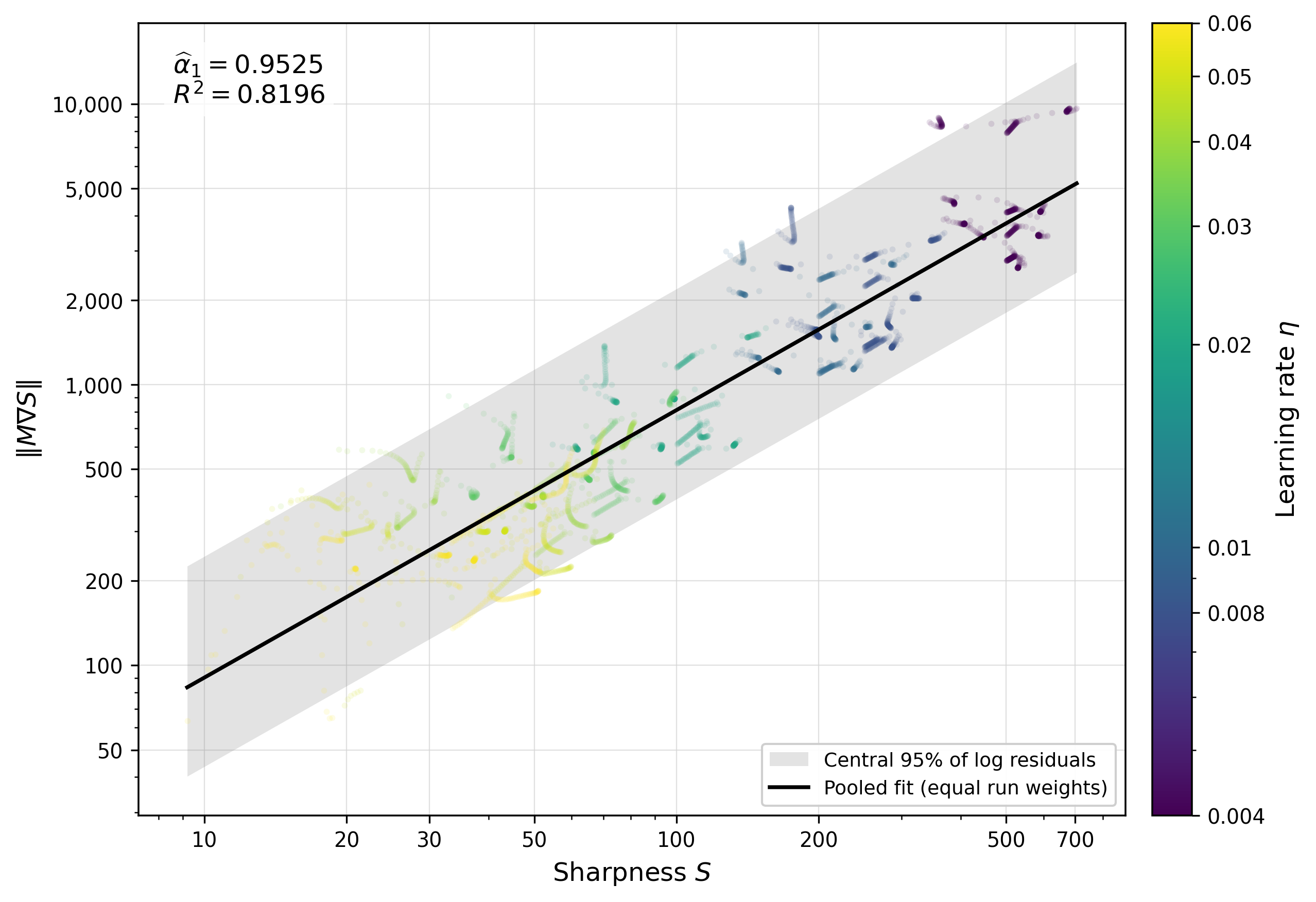}
    \caption*{\tiny{$|M\nabla S|\approx S^{\alpha_1}$}}
    \label{fig:img2}
  \end{minipage}
\end{figure}

\begin{figure}[h]
    \centering
    \includegraphics[width=0.75\linewidth]{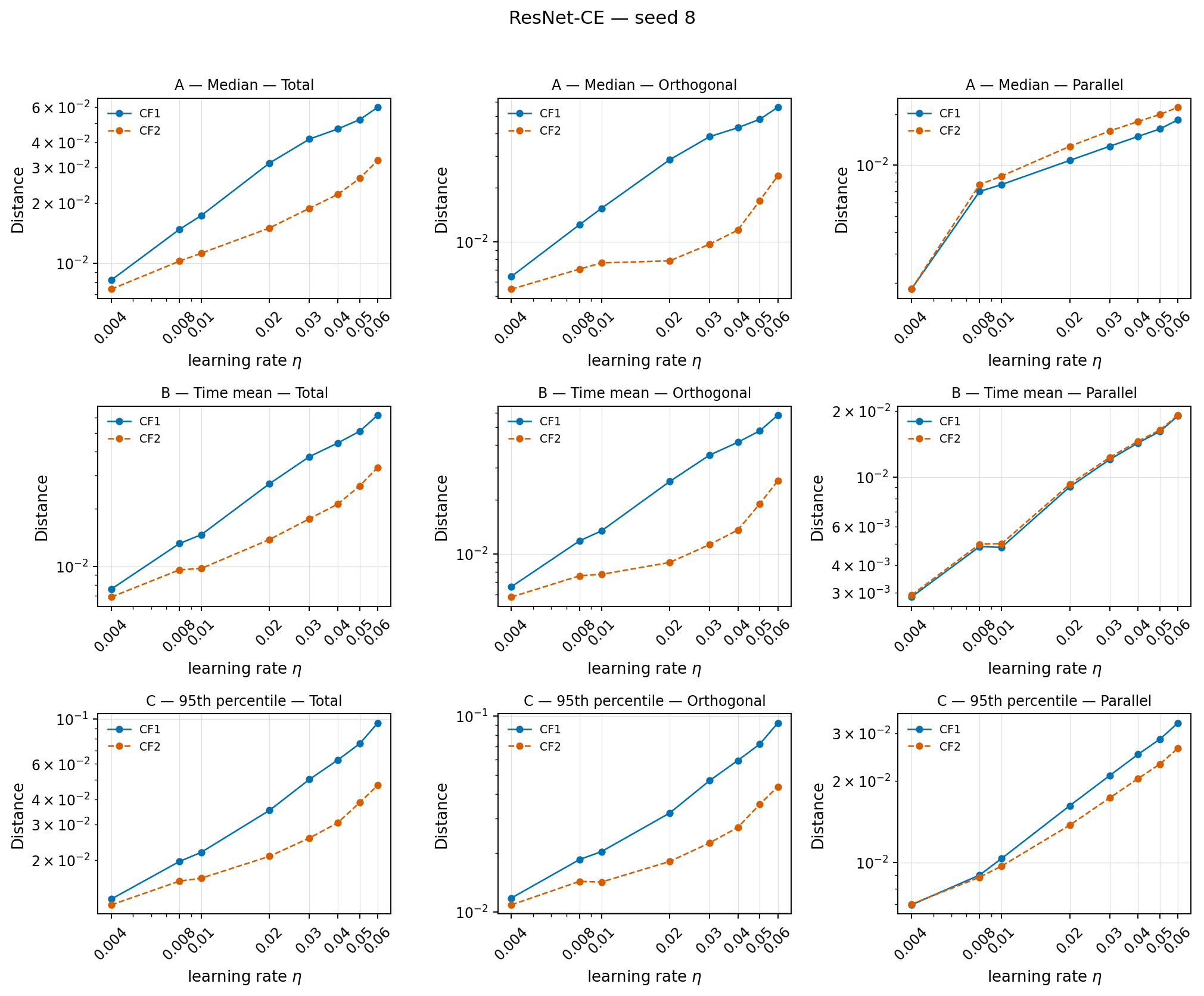}
    \caption{}
    \label{fig:centralflowResCE}
\end{figure}

Then, we focus on the constraints reported at \autoref{thm:averaging}.
\begin{figure}[h]
  \begin{minipage}{0.24\textwidth}
    \centering
    \includegraphics[width=\linewidth]{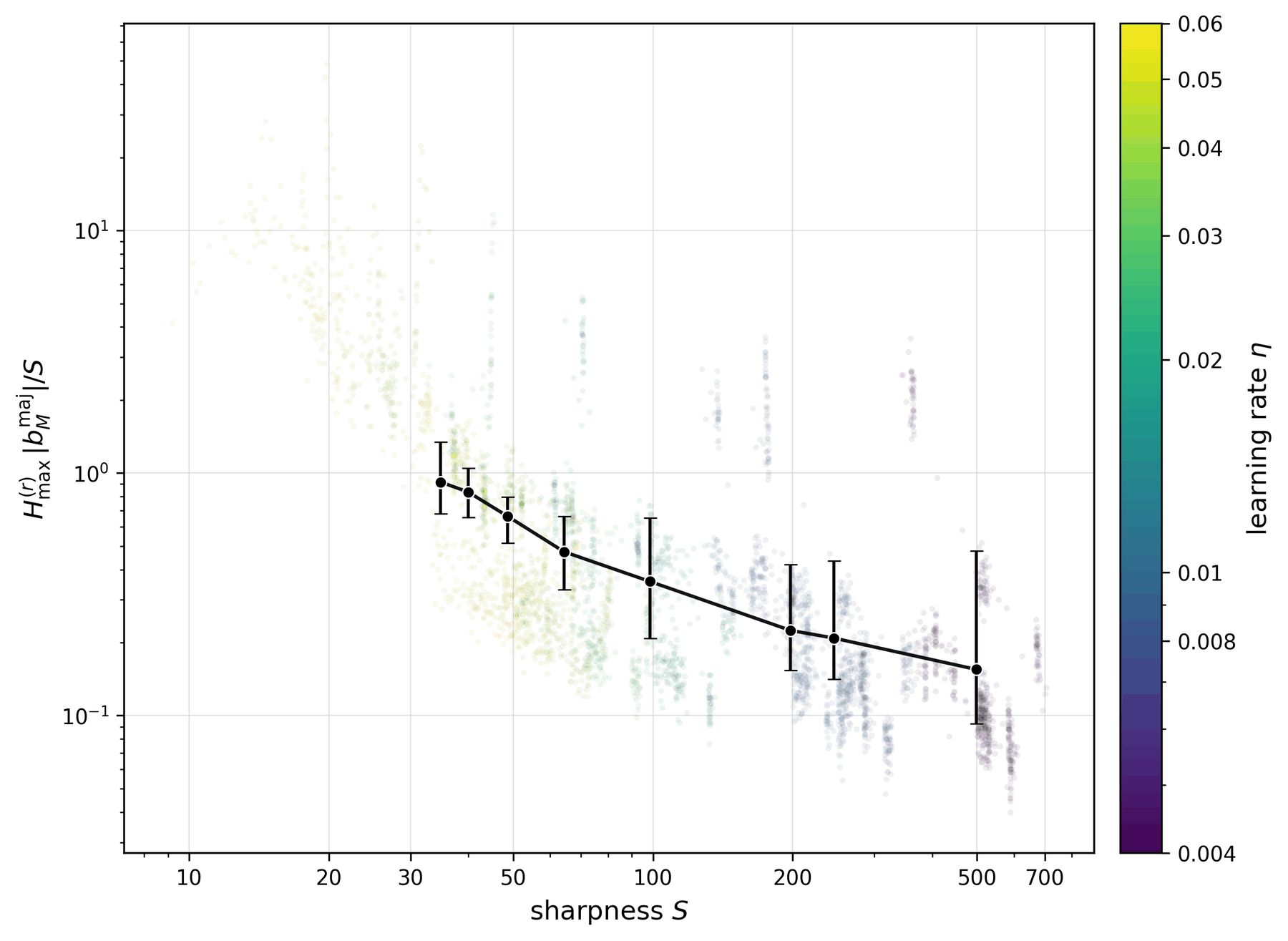}
    \caption*{\tiny{$\gamma+\sigma<1$}}
    \label{fig:img1}
  \end{minipage}
  \hfill 
  \begin{minipage}{0.24\textwidth}
    \centering
    \includegraphics[width=\linewidth]{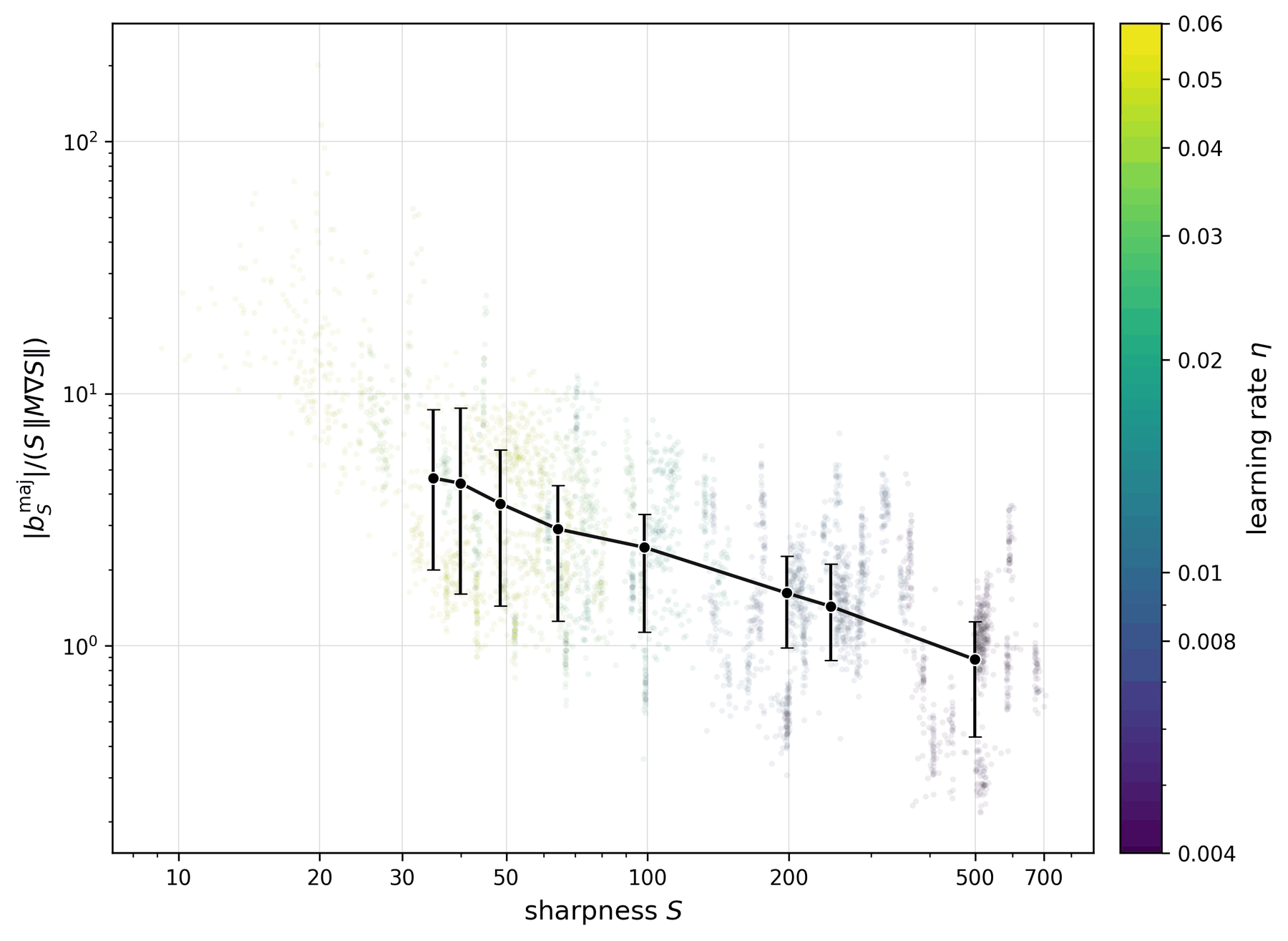}
    \caption*{\tiny{$\beta<1+\alpha_1$}}
    \label{fig:img2}
  \end{minipage}
  \hfill 
  \begin{minipage}{0.24\textwidth}
    \centering
    \includegraphics[width=\linewidth]{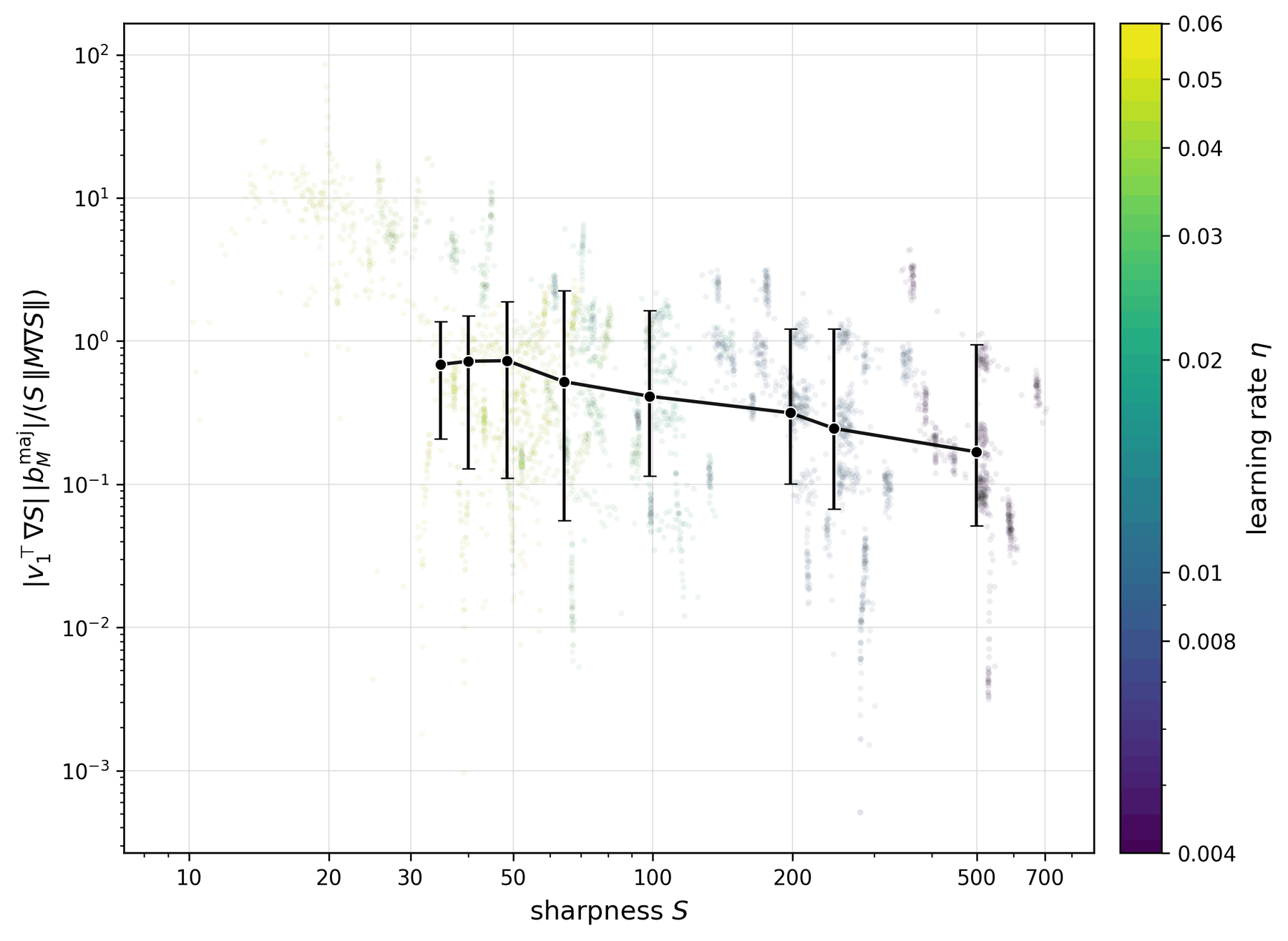}
    \caption*{\tiny{$\begin{aligned}\alpha_2+&\sigma<\\&1+\alpha_1\end{aligned}$}}
    \label{fig:img2}
  \end{minipage}
  \hfill 
  \begin{minipage}{0.24\textwidth}
    \centering
    \includegraphics[width=\linewidth]{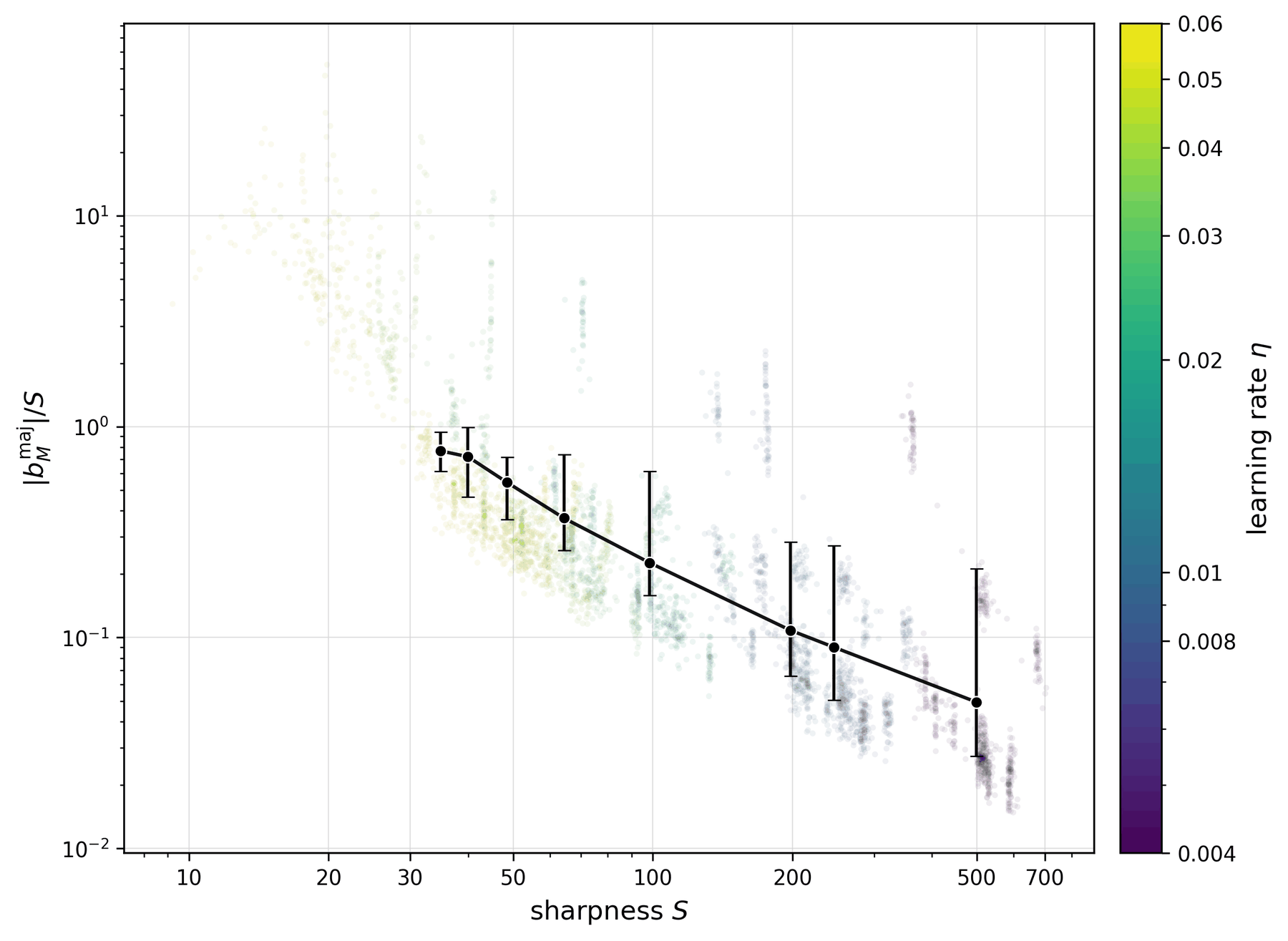}
    \caption*{\tiny{$\sigma <1$}}
    \label{fig:img2}
  \end{minipage}
\end{figure}
\newpage
At last, we report some empirical result, see \autoref{fig:centralflowResCE}, investigating the distance between the central flow identified at \autoref{thm:averaging}, denoted by CF1 in the upcoming plots, and the GD evolution. The plots will report also CF2, the central flow derived at \cite{cohenunderstanding}.

\subsection{CNN CE}
\begin{figure}[h]
    \centering
    \includegraphics[width=0.5\linewidth]{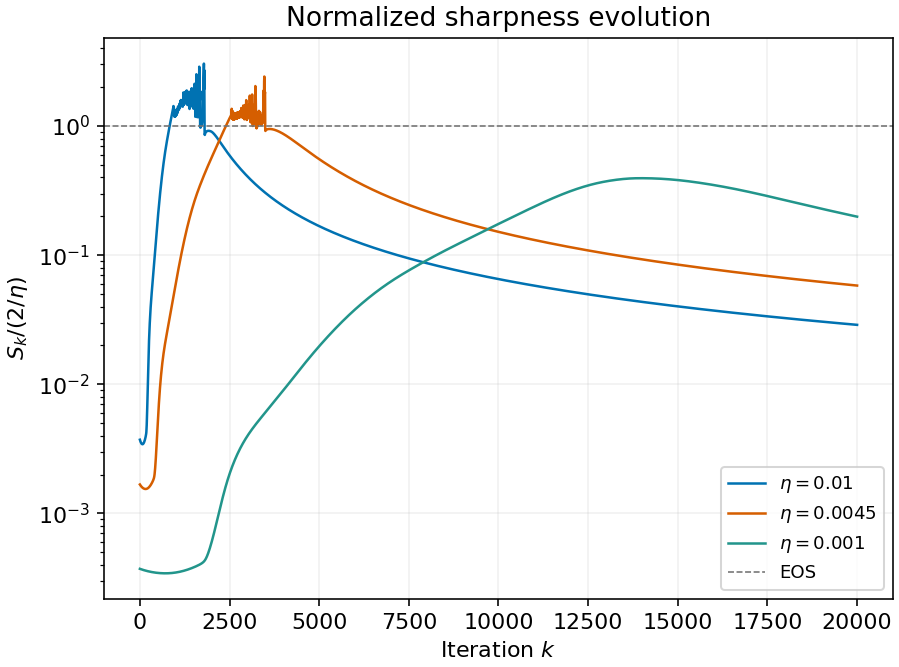}
    \caption{}
    \label{fig:sharpCE}
\end{figure}

Here, we show that changing the final metric while keeping the architecture fixed can lead to qualitatively different behavior. In particular, our empirical results indicate that EOS does not emerge consistently over macroscopic training times or across learning rates for the CNN CE. As \autoref{fig:sharpCE} shows, smaller learning rates never reach the EOS threshold, whereas larger learning rates may reach it only briefly. 

\begin{figure}[h]
\begin{minipage}{0.3\textwidth}
    \centering
    \includegraphics[width=\linewidth]{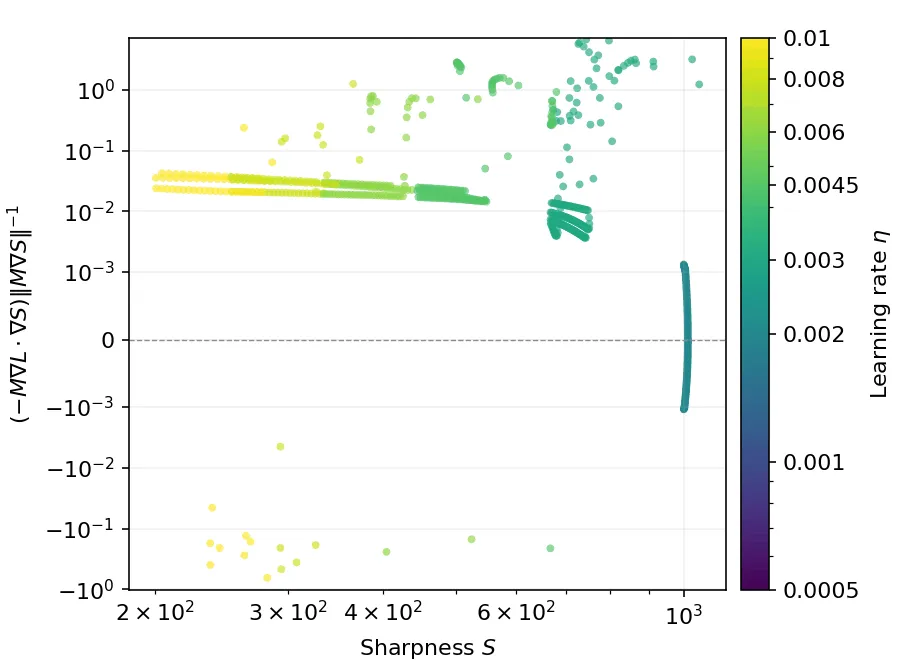}
    \caption*{\tiny{PS evol}}
  \end{minipage}
  \hfill
    \begin{minipage}{0.3\textwidth}
    \centering
    \includegraphics[width=\linewidth]{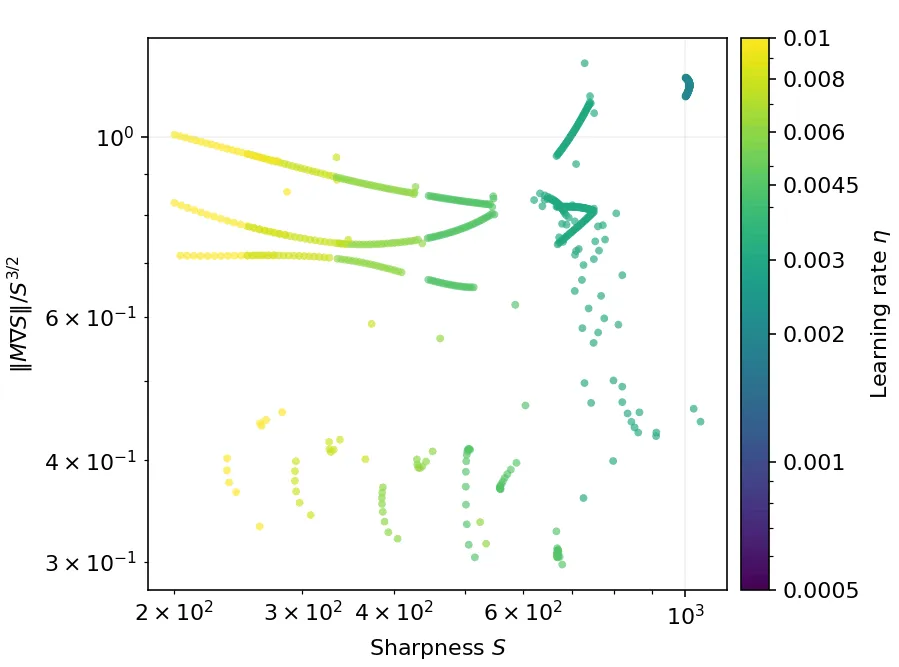}
    \caption*{\tiny{$\alpha_1<\frac32$}}
  \end{minipage}
  \hfill 
  \begin{minipage}{0.3\textwidth}
    \centering
    \includegraphics[width=\linewidth]{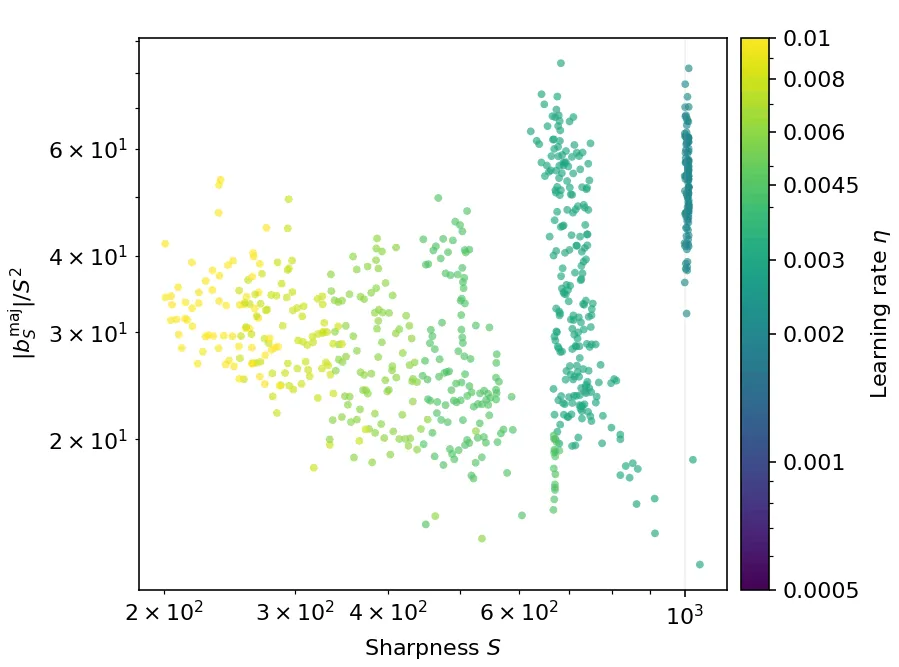}
    \caption*{\tiny{$\beta <2$}}
  \end{minipage}
\caption{}
\label{fig:plotscnnce}
\end{figure}

Although the EOS regime has not been identified at every learning rate tested, we can still test some of the assumptions introduced in \autoref{sec:TwoScaleSystem} at large learning rates for which sharpness exceeds the critical value over a period of time. In the upcoming plots  \autoref{fig:plotscnnce}, we evaluate \autoref{ass:ProgSharp} for CNN CE, as well as the constraints $\alpha_1<3/2$ and $\beta<2$. These hypothesis were strongly supported in the CNN MSE setting. The following plots suggest that a strong validation does not appear for the CE setting in the EoS regime.

\subsection{Experimental details}\label{ssec:expDet}

We provide a few additional details about the architectures. The CNN uses two convolutional layers with $3\times 3$ kernels, one from 3 to 32 channels and the second from 32 to 64 channels. They present GELU as the activation function, followed by $2\times 2$ average pooling. A standard MLP layer then maps the 4096-dimensional input to a 128-dimensional representation using a GELU activation. Finally, a linear layer maps to a 10-dimensional output vector.

Instead, the ResNet architecture presents first a convolutional layer from 3 to 6 channels with zero padding and GELU as the activation function. The network then has three stages of three residual blocks each, with 6, 12, and 24 channels, respectively. Each block contains two \(3\times3\) convolutions, each followed by GroupNorm with 6 groups. A GELU activation follows the first GroupNorm. The output of the residual branch is scaled by \(1/3\) before being added to the shortcut output.
The first block of the second and third stages halves the spatial resolution and doubles the number of channels. In these two blocks, the shortcut uses a \(1\times1\) convolution with stride 2 followed by GroupNorm. All other blocks use identity shortcuts. The network ends with \(4\times4\) average pooling and a linear layer with 10 outputs.

We now specify how we identify the EoS regime and, therefore, the GD iterates on which we compute the various observables and constraints. Given an architecture, a seed for initializing the weights, and a learning rate, we take into consideration the GD iterates $x_k$ such that $k\in [k_0, k_1)$, where $k_0=\min \{k:\, S(x_k)\geq 2/\eta\}$ and $k_1=\min \{k\geq k_0: \, \lambda_2(\nabla^2L(x_k))\geq 2/\eta\},$ where $\lambda_2$ denotes the second-largest eigenvalue.  Then, an iterate $x_k$ with $k\in [k_0,k_1)$ is considered admissible whether the following condition holds:
\begin{enumerate}
    \item the first two eigenvalues $(\lambda_i)_{i=1}^2$ and eigenvectors $(v_i)_{i=1}^2$, computed with LOBPCG method, satisfy  
    \[\max_{i=1,2} \frac{r_i}{\max(1,|\lambda_i|)}\le 10^{-4},\quad \frac{\max(r_1,r_2)}{\lambda_1-\lambda_2}\le 10^{-3},\quad \frac{\lambda_1-\lambda_2}{\lambda_1}>10^{-2} ,\]
    where $r_i=\|\nabla^2Lv_i-\lambda_iv_i\|.$\\
    \item the projected gradient is not close to $0$, namely
    \[\|M\nabla S\|\geq 10^{-4}.\]
    \item the progressive sharpening is actually positive, i.e. 
    \[(M\nabla S\cdot \nabla L)<0.\]
    This constraint was not applied for CNN CE experiments and for testing \autoref{ass:ProgSharp} on the CNN MSE model.
\end{enumerate}

We now describe how $b^{maj}_S$ and $b^{maj}_M$ are used to estimate $\|\nabla^2S\|$ and $\|\nabla M\|$. For any $u,w,z\in \R^d$, differentiating $\nabla S=\nabla^3L(v,v)$ and $\nabla^2Lv=Sv$ gives
\[\begin{aligned}
\nabla^2S(u,w)&=v^T\nabla^4L(u,w)v+\nabla v^T(w)\nabla^3L(u)v+v^T\nabla^3L(u)\nabla v(w),\\
(SI-\nabla^2L)\nabla v(z)&=M\nabla^3L(z)v.
\end{aligned}\]
These identities yield the bounds
\[\|\nabla^2S\|_F\lesssim \|Q\|_F+\frac{\|G\|_F^2}{S-\lambda_2}=:b^{maj}_S,\qquad
\|\nabla M\|_F\lesssim \frac{\|G\|_F}{S-\lambda_2}=:b^{maj}_M,\]
where $Q(\cdot,\cdot)=v^T\nabla^4L(\cdot,\cdot)v$ and $G(\cdot)=M\nabla^3L(\cdot)v$.
Given ten Redemacher's vectors $\{z_i\}_{i=1}^{10}$, we estimate the Frobenius norms of $Q$ and $G$ by approximating $\|A\|_F$ by $\sqrt{\frac{1}{10}\sum_{i=1}^{10}\|Az_i\|_2^2}$, where $A\in \{G,Q\}.$

Finally, we describe how the central flow simulations are performed. CF1, defined by \eqref{eq:averaged}, and CF2, defined by $\dot{x}_t=-\nabla L(x_t)+\frac{\nabla L\cdot \nabla S(x_t)}{|\nabla S(x_t)|^2}\nabla S(x_t)$, are integrated using Euler’s method with a time step of $\eta/2$ and compared with GD run at learning rate $\eta$. The first column of \autoref{fig:centralflow} shows the full discrepancy $|x^{GD}_k-x_{k\eta}^{CF_i}|_2$. The second and third columns show the norms of its projected components, $\left|\left[I-v^{\otimes 2}(x_{k\eta}^{CF_i})\right](x^{GD}_k-x_{k\eta}^{CF_i})\right|_2$ and $\left|v^{\otimes 2}(x_{k\eta}^{CF_i})(x^{GD}_k-x_{k\eta}^{CF_i})\right|_2$, respectively. For each fixed value of $\eta$, the first row reports the median distance across iterates, the second reports the mean, and the third reports the 95th percentile.
\end{document}